%% file: main.tex
\documentclass[11pt]{article}
\usepackage[letterpaper,margin=0.94in,headheight=14pt]{geometry}
\usepackage[T1]{fontenc}
\usepackage{lmodern,microtype,amsmath,amssymb,amsfonts,amsthm,mathtools,bm,booktabs,tabularx,array,graphicx,xcolor,tikz,pgfplots,hyperref,fancyhdr,enumitem}
\usetikzlibrary{arrows.meta,positioning,calc,fit}
\usepackage{placeins,needspace}
\pgfplotsset{compat=1.17}
\makeatletter
\renewcommand\section{\@startsection{section}{1}{\z@}{-2.7ex \@plus -0.7ex \@minus -.2ex}{1.7ex \@plus .2ex}{\normalfont\Large\bfseries}}
\renewcommand\subsection{\@startsection{subsection}{2}{\z@}{-2.25ex\@plus -.65ex \@minus -.2ex}{1.1ex \@plus .2ex}{\normalfont\large\bfseries}}
\makeatother
\definecolor{ink}{HTML}{172B3A}\definecolor{blue}{HTML}{3979C5}\definecolor{teal}{HTML}{15977B}\definecolor{rust}{HTML}{C18A43}\definecolor{pale}{HTML}{EAF0F4}
\hypersetup{colorlinks=true,linkcolor=blue,citecolor=teal,urlcolor=blue,pdftitle={The Causal Geometry of Intelligence},pdfauthor={Mojtaba Soltanalian}}
\allowdisplaybreaks[2]
\newtheorem{theorem}{Theorem}
\newtheorem{transferprinciple}[theorem]{Proposition}
\newtheorem{jointcriterion}[theorem]{Theorem}
\newtheorem{proposition}[theorem]{Proposition}\newtheorem{corollary}[theorem]{Corollary}\theoremstyle{definition}\theoremstyle{remark}
\newcommand{\EE}{\mathbb E}\newcommand{\PP}{\mathbb P}\newcommand{\RR}{\mathbb R}\newcommand{\TV}{\operatorname{TV}}\newcommand{\KL}{D_{\mathrm{KL}}}\newcommand{\norm}[1]{\left\lVert#1\right\rVert}

\title{\vspace{-1.4em}\textbf{The Causal Geometry of Intelligence}}
\author{Mojtaba Soltanalian\\[2pt]\small University of Illinois Chicago}
\date{December 18, 2026}

\newcommand{\CGIemblem}{%
  \tikz[baseline=(seal.base)]{\node[draw=black,line width=.55pt,
    minimum size=10.5mm,inner sep=0pt,outer sep=0pt] (seal)
    {\fontsize{21}{21}\selectfont$\boldsymbol{\Gamma}$};}%
}
\makeatletter
\renewcommand{\@maketitle}{%
  \newpage\null\vskip .4em%
  \begin{center}%
    \let\footnote\thanks
    {\LARGE\@title\par}%
    \vskip 5pt%
    \CGIemblem\par
    \vskip 2pt%
    {\large\lineskip .5em\begin{tabular}[t]{c}\@author\end{tabular}\par}%
    \vskip .55em%
    {\large\@date}%
  \end{center}\par\vspace*{-9pt}}
\makeatother

\let\CGIabstract\abstract
\renewcommand{\abstract}{\CGIabstract\setlength{\baselineskip}{11.65pt}}

\hypersetup{filecolor=blue,pdfnewwindow=true,pdfsubject={Main text and references}}
\makeatletter
\newcommand{\CGIcompanion}[2]{\hyper@linkfile{#2}{CGI_Appendices.pdf}{#1}}
\expandafter\def\csname r@app:contents\endcsname{{5.3}{76}{}{section*.95}{CGI_Appendices.pdf}}
\expandafter\def\csname r@app:convergence340\endcsname{{A1}{77}{}{appendix.A1}{CGI_Appendices.pdf}}
\expandafter\def\csname r@app:decision-geometry324\endcsname{{A2}{78}{}{appendix.A2}{CGI_Appendices.pdf}}
\expandafter\def\csname r@app:interaction324\endcsname{{A3}{79}{}{appendix.A3}{CGI_Appendices.pdf}}
\expandafter\def\csname r@eq:bank-stage324\endcsname{{84}{80}{}{equation.84}{CGI_Appendices.pdf}}
\expandafter\def\csname r@app:cross-realization324\endcsname{{A4}{82}{}{appendix.A4}{CGI_Appendices.pdf}}
\expandafter\def\csname r@eq:maintenance-premium324\endcsname{{85}{83}{}{equation.85}{CGI_Appendices.pdf}}
\expandafter\def\csname r@eq:profile-derivative324\endcsname{{86}{84}{}{equation.86}{CGI_Appendices.pdf}}
\expandafter\def\csname r@app:vote331\endcsname{{A5}{84}{}{appendix.A5}{CGI_Appendices.pdf}}
\expandafter\def\csname r@eq:vote331\endcsname{{87}{84}{}{equation.87}{CGI_Appendices.pdf}}
\expandafter\def\csname r@eq:hold331\endcsname{{88}{84}{}{equation.88}{CGI_Appendices.pdf}}
\expandafter\def\csname r@eq:three-price333\endcsname{{89}{86}{}{equation.89}{CGI_Appendices.pdf}}
\expandafter\def\csname r@app:reconstruction333\endcsname{{A6}{87}{}{appendix.A6}{CGI_Appendices.pdf}}
\expandafter\def\csname r@app:commit327\endcsname{{A7}{88}{}{appendix.A7}{CGI_Appendices.pdf}}
\expandafter\def\csname r@app:late-budget\endcsname{{A7}{93}{}{section*.118}{CGI_Appendices.pdf}}
\expandafter\def\csname r@app:preparation\endcsname{{A7}{94}{}{section*.121}{CGI_Appendices.pdf}}
\expandafter\def\csname r@app:ask\endcsname{{A7}{95}{}{section*.124}{CGI_Appendices.pdf}}
\expandafter\def\csname r@app:writegap\endcsname{{A7}{96}{}{section*.127}{CGI_Appendices.pdf}}
\expandafter\def\csname r@app:cycles\endcsname{{A7}{97}{}{section*.129}{CGI_Appendices.pdf}}
\expandafter\def\csname r@app:controls372\endcsname{{A7}{97}{}{section*.131}{CGI_Appendices.pdf}}
\expandafter\def\csname r@app:boundary328\endcsname{{A8}{97}{}{appendix.A8}{CGI_Appendices.pdf}}
\expandafter\def\csname r@eq:uniform-det-bits328\endcsname{{90}{98}{}{equation.90}{CGI_Appendices.pdf}}
\expandafter\def\csname r@app:learner-measurement\endcsname{{A8.1}{100}{}{subsection.A8.1}{CGI_Appendices.pdf}}
\expandafter\def\csname r@app:detector327\endcsname{{A9}{102}{}{appendix.A9}{CGI_Appendices.pdf}}
\expandafter\def\csname r@app:fields327\endcsname{{A9.1}{103}{}{subsection.A9.1}{CGI_Appendices.pdf}}
\expandafter\def\csname r@app:precision-transition335\endcsname{{A10}{104}{}{appendix.A10}{CGI_Appendices.pdf}}
\expandafter\def\csname r@app:temporal-memory335\endcsname{{A11}{106}{}{appendix.A11}{CGI_Appendices.pdf}}
\expandafter\def\csname r@s:algebra\endcsname{{A13}{107}{}{appendix.A13}{CGI_Appendices.pdf}}
\expandafter\def\csname r@th:main\endcsname{{35}{108}{}{theorem.35}{CGI_Appendices.pdf}}
\expandafter\def\csname r@eq:rank\endcsname{{91}{108}{}{equation.91}{CGI_Appendices.pdf}}
\expandafter\def\csname r@eq:full\endcsname{{92}{108}{}{equation.92}{CGI_Appendices.pdf}}
\expandafter\def\csname r@eq:local\endcsname{{93}{108}{}{equation.93}{CGI_Appendices.pdf}}
\expandafter\def\csname r@eq:int\endcsname{{94}{108}{}{equation.94}{CGI_Appendices.pdf}}
\expandafter\def\csname r@core:frozen\endcsname{{A14}{109}{}{appendix.A14}{CGI_Appendices.pdf}}
\expandafter\def\csname r@core:frozenprice\endcsname{{36}{109}{}{theorem.36}{CGI_Appendices.pdf}}
\expandafter\def\csname r@sec:service\endcsname{{A15}{111}{}{appendix.A15}{CGI_Appendices.pdf}}
\expandafter\def\csname r@eq:world\endcsname{{95}{111}{}{equation.95}{CGI_Appendices.pdf}}
\expandafter\def\csname r@prop:rigid\endcsname{{37}{111}{}{theorem.37}{CGI_Appendices.pdf}}
\expandafter\def\csname r@lem:packing\endcsname{{38}{111}{}{theorem.38}{CGI_Appendices.pdf}}
\expandafter\def\csname r@th:timed\endcsname{{39}{112}{}{theorem.39}{CGI_Appendices.pdf}}
\expandafter\def\csname r@eq:boundary\endcsname{{96}{112}{}{equation.96}{CGI_Appendices.pdf}}
\expandafter\def\csname r@cor:joint\endcsname{{40}{113}{}{theorem.40}{CGI_Appendices.pdf}}
\expandafter\def\csname r@sec:form\endcsname{{A16}{114}{}{appendix.A16}{CGI_Appendices.pdf}}
\expandafter\def\csname r@th:form\endcsname{{41}{114}{}{theorem.41}{CGI_Appendices.pdf}}
\expandafter\def\csname r@eq:ledger\endcsname{{97}{115}{}{equation.97}{CGI_Appendices.pdf}}
\expandafter\def\csname r@sec:joint\endcsname{{A17}{115}{}{appendix.A17}{CGI_Appendices.pdf}}
\expandafter\def\csname r@th:lifetime\endcsname{{42}{116}{}{theorem.42}{CGI_Appendices.pdf}}
\expandafter\def\csname r@sec:port\endcsname{{A18}{117}{}{appendix.A18}{CGI_Appendices.pdf}}
\expandafter\def\csname r@thm:port\endcsname{{43}{117}{}{theorem.43}{CGI_Appendices.pdf}}
\expandafter\def\csname r@prop:port-scaling\endcsname{{44}{118}{}{theorem.44}{CGI_Appendices.pdf}}
\expandafter\def\csname r@app:reciprocal-full\endcsname{{A19}{119}{}{appendix.A19}{CGI_Appendices.pdf}}
\expandafter\def\csname r@sec:reverse-access\endcsname{{A19.1}{119}{}{subsection.A19.1}{CGI_Appendices.pdf}}
\expandafter\def\csname r@eq:common-window-laws\endcsname{{98}{119}{}{equation.98}{CGI_Appendices.pdf}}
\expandafter\def\csname r@th:reverse-access\endcsname{{45}{120}{}{theorem.45}{CGI_Appendices.pdf}}
\expandafter\def\csname r@eq:common-window-work\endcsname{{99}{120}{}{equation.99}{CGI_Appendices.pdf}}
\expandafter\def\csname r@eq:window-loss-split\endcsname{{100}{120}{}{equation.100}{CGI_Appendices.pdf}}
\expandafter\def\csname r@th:causal-work\endcsname{{46}{120}{}{theorem.46}{CGI_Appendices.pdf}}
\expandafter\def\csname r@eq:window-signed-work\endcsname{{101}{120}{}{equation.101}{CGI_Appendices.pdf}}
\expandafter\def\csname r@eq:causal-flow-work\endcsname{{102}{120}{}{equation.102}{CGI_Appendices.pdf}}
\expandafter\def\csname r@eq:causal-flow-dual\endcsname{{103}{120}{}{equation.103}{CGI_Appendices.pdf}}
\expandafter\def\csname r@eq:reverse-work\endcsname{{104}{121}{}{equation.104}{CGI_Appendices.pdf}}
\expandafter\def\csname r@eq:reverse-gamma\endcsname{{105}{121}{}{equation.105}{CGI_Appendices.pdf}}
\expandafter\def\csname r@eq:cyclic-return-gap\endcsname{{106}{121}{}{equation.106}{CGI_Appendices.pdf}}
\expandafter\def\csname r@fig:matched-entropy\endcsname{{16}{122}{}{figure.16}{CGI_Appendices.pdf}}
\expandafter\def\csname r@th:joint-cycle\endcsname{{47}{123}{}{theorem.47}{CGI_Appendices.pdf}}
\expandafter\def\csname r@eq:joint-cycle\endcsname{{107}{123}{}{equation.107}{CGI_Appendices.pdf}}
\expandafter\def\csname r@th:common-history\endcsname{{48}{124}{}{theorem.48}{CGI_Appendices.pdf}}
\expandafter\def\csname r@eq:common-history\endcsname{{108}{124}{}{equation.108}{CGI_Appendices.pdf}}
\expandafter\def\csname r@app:reverse-access\endcsname{{A20}{125}{}{appendix.A20}{CGI_Appendices.pdf}}
\expandafter\def\csname r@eq:reverse-flows\endcsname{{109}{125}{}{equation.109}{CGI_Appendices.pdf}}
\expandafter\def\csname r@eq:reverse-convex\endcsname{{110}{126}{}{equation.110}{CGI_Appendices.pdf}}
\expandafter\def\csname r@sec:common-attainment\endcsname{{A21.1}{128}{}{subsection.A21.1}{CGI_Appendices.pdf}}
\expandafter\def\csname r@eq:common-attainment-dual\endcsname{{111}{128}{}{equation.111}{CGI_Appendices.pdf}}
\expandafter\def\csname r@eq:common-attainment-stability\endcsname{{112}{128}{}{equation.112}{CGI_Appendices.pdf}}
\expandafter\def\csname r@app:common-attainment\endcsname{{A22}{129}{}{appendix.A22}{CGI_Appendices.pdf}}
\expandafter\def\csname r@sec:marked-acquisition\endcsname{{A23}{131}{}{appendix.A23}{CGI_Appendices.pdf}}
\expandafter\def\csname r@gx:eq:cell\endcsname{{113}{132}{}{equation.113}{CGI_Appendices.pdf}}
\expandafter\def\csname r@gx:eq:tilt\endcsname{{114}{132}{}{equation.114}{CGI_Appendices.pdf}}
\expandafter\def\csname r@gx:sec:hard\endcsname{{A23}{132}{}{section*.163}{CGI_Appendices.pdf}}
\expandafter\def\csname r@gx:eq:half\endcsname{{115}{132}{}{equation.115}{CGI_Appendices.pdf}}
\expandafter\def\csname r@gx:th:hard\endcsname{{49}{132}{}{theorem.49}{CGI_Appendices.pdf}}
\expandafter\def\csname r@gx:eq:br\endcsname{{116}{132}{}{equation.116}{CGI_Appendices.pdf}}
\expandafter\def\csname r@gx:sec:tangent\endcsname{{A23}{133}{}{section*.164}{CGI_Appendices.pdf}}
\expandafter\def\csname r@gx:th:tangent\endcsname{{50}{133}{}{theorem.50}{CGI_Appendices.pdf}}
\expandafter\def\csname r@gx:eq:tangent\endcsname{{117}{133}{}{equation.117}{CGI_Appendices.pdf}}
\expandafter\def\csname r@gx:prop:load\endcsname{{51}{133}{}{theorem.51}{CGI_Appendices.pdf}}
\expandafter\def\csname r@app:marked-acquisition\endcsname{{A24}{134}{}{appendix.A24}{CGI_Appendices.pdf}}
\expandafter\def\csname r@gx:eq:real\endcsname{{118}{135}{}{equation.118}{CGI_Appendices.pdf}}
\expandafter\def\csname r@app:architectural-converses\endcsname{{A25}{136}{}{appendix.A25}{CGI_Appendices.pdf}}
\expandafter\def\csname r@eq:noisy-executable-304\endcsname{{119}{138}{}{equation.119}{CGI_Appendices.pdf}}
\expandafter\def\csname r@app:fresh-304\endcsname{{A26}{138}{}{appendix.A26}{CGI_Appendices.pdf}}
\expandafter\def\csname r@eq:fresh-stored-304\endcsname{{120}{138}{}{equation.120}{CGI_Appendices.pdf}}
\expandafter\def\csname r@app:continuation-304\endcsname{{A27}{139}{}{appendix.A27}{CGI_Appendices.pdf}}
\expandafter\def\csname r@eq:probe-score-304\endcsname{{121}{140}{}{equation.121}{CGI_Appendices.pdf}}
\expandafter\def\csname r@switch:section\endcsname{{A28}{141}{}{appendix.A28}{CGI_Appendices.pdf}}
\expandafter\def\csname r@switch:law\endcsname{{52}{141}{}{theorem.52}{CGI_Appendices.pdf}}
\expandafter\def\csname r@th:switch-306\endcsname{{52}{141}{}{theorem.52}{CGI_Appendices.pdf}}
\expandafter\def\csname r@switch:rate\endcsname{{122}{141}{}{equation.122}{CGI_Appendices.pdf}}
\expandafter\def\csname r@switch:stop\endcsname{{123}{142}{}{equation.123}{CGI_Appendices.pdf}}
\expandafter\def\csname r@switch:fixed\endcsname{{124}{142}{}{equation.124}{CGI_Appendices.pdf}}
\expandafter\def\csname r@switch:identity\endcsname{{125}{143}{}{equation.125}{CGI_Appendices.pdf}}
\expandafter\def\csname r@switch:digits\endcsname{{A28}{143}{}{section*.175}{CGI_Appendices.pdf}}
\expandafter\def\csname r@app:adaptive-cal320\endcsname{{A29}{143}{}{section*.177}{CGI_Appendices.pdf}}
\expandafter\def\csname r@app:five-304\endcsname{{A30}{144}{}{appendix.A30}{CGI_Appendices.pdf}}
\expandafter\def\csname r@eq:local-cut-loss-304\endcsname{{126}{144}{}{equation.126}{CGI_Appendices.pdf}}
\expandafter\def\csname r@eq:five-world-certified-304\endcsname{{127}{145}{}{equation.127}{CGI_Appendices.pdf}}
\expandafter\def\csname r@app:five-world-exact-304\endcsname{{A30}{145}{}{section*.178}{CGI_Appendices.pdf}}
\expandafter\def\csname r@app:support306\endcsname{{A31}{146}{}{appendix.A31}{CGI_Appendices.pdf}}
\expandafter\def\csname r@eq:support306\endcsname{{128}{146}{}{equation.128}{CGI_Appendices.pdf}}
\expandafter\def\csname r@app:recursive-attainment\endcsname{{A32}{147}{}{appendix.A32}{CGI_Appendices.pdf}}
\expandafter\def\csname r@app:dependency-attainment\endcsname{{A32.1}{147}{}{subsection.A32.1}{CGI_Appendices.pdf}}
\expandafter\def\csname r@app:compiler-model\endcsname{{A33}{149}{}{appendix.A33}{CGI_Appendices.pdf}}
\expandafter\def\csname r@eq:compiler-rd\endcsname{{129}{149}{}{equation.129}{CGI_Appendices.pdf}}
\expandafter\def\csname r@eq:native-gate\endcsname{{130}{150}{}{equation.130}{CGI_Appendices.pdf}}
\expandafter\def\csname r@eq:compiler-upper\endcsname{{131}{150}{}{equation.131}{CGI_Appendices.pdf}}
\expandafter\def\csname r@eq:compiler-resources\endcsname{{132}{150}{}{equation.132}{CGI_Appendices.pdf}}
\expandafter\def\csname r@eq:compiler-converse\endcsname{{133}{151}{}{equation.133}{CGI_Appendices.pdf}}
\expandafter\def\csname r@eq:compiler-ratio\endcsname{{134}{151}{}{equation.134}{CGI_Appendices.pdf}}
\expandafter\def\csname r@sec:unknown-attainment\endcsname{{A33.3}{151}{}{subsection.A33.3}{CGI_Appendices.pdf}}
\expandafter\def\csname r@th:unknown-attainment\endcsname{{53}{152}{}{theorem.53}{CGI_Appendices.pdf}}
\expandafter\def\csname r@eq:unknown-attainment\endcsname{{135}{152}{}{equation.135}{CGI_Appendices.pdf}}
\expandafter\def\csname r@app:compiler\endcsname{{A33.4}{153}{}{subsection.A33.4}{CGI_Appendices.pdf}}
\expandafter\def\csname r@lem:gate\endcsname{{54}{153}{}{theorem.54}{CGI_Appendices.pdf}}
\expandafter\def\csname r@eq:gate-error\endcsname{{136}{153}{}{equation.136}{CGI_Appendices.pdf}}
\expandafter\def\csname r@eq:gate-work\endcsname{{137}{153}{}{equation.137}{CGI_Appendices.pdf}}
\expandafter\def\csname r@eq:gate-pair\endcsname{{138}{153}{}{equation.138}{CGI_Appendices.pdf}}
\expandafter\def\csname r@lem:refresh\endcsname{{55}{154}{}{theorem.55}{CGI_Appendices.pdf}}
\expandafter\def\csname r@eq:refresh-tv\endcsname{{139}{154}{}{equation.139}{CGI_Appendices.pdf}}
\expandafter\def\csname r@eq:refresh-energy\endcsname{{140}{154}{}{equation.140}{CGI_Appendices.pdf}}
\expandafter\def\csname r@eq:greedy-rate307\endcsname{{141}{155}{}{equation.141}{CGI_Appendices.pdf}}
\expandafter\def\csname r@eq:compiler-overhead\endcsname{{142}{156}{}{equation.142}{CGI_Appendices.pdf}}
\expandafter\def\csname r@wa-proof\endcsname{{A34}{157}{}{appendix.A34}{CGI_Appendices.pdf}}
\expandafter\def\csname r@wa-adaptive-proof\endcsname{{A34.1}{157}{}{subsection.A34.1}{CGI_Appendices.pdf}}
\expandafter\def\csname r@app:causal-calculus\endcsname{{A35}{158}{}{appendix.A35}{CGI_Appendices.pdf}}
\expandafter\def\csname r@app:forest-physical307\endcsname{{A36}{159}{}{appendix.A36}{CGI_Appendices.pdf}}
\expandafter\def\csname r@exec:bank\endcsname{{A37}{161}{}{appendix.A37}{CGI_Appendices.pdf}}
\expandafter\def\csname r@exec:tests\endcsname{{143}{161}{}{equation.143}{CGI_Appendices.pdf}}
\expandafter\def\csname r@exec:finite\endcsname{{144}{161}{}{equation.144}{CGI_Appendices.pdf}}
\expandafter\def\csname r@exec:rate\endcsname{{56}{162}{}{theorem.56}{CGI_Appendices.pdf}}
\expandafter\def\csname r@exec:radius\endcsname{{145}{162}{}{equation.145}{CGI_Appendices.pdf}}
\expandafter\def\csname r@sec:many\endcsname{{A38}{163}{}{appendix.A38}{CGI_Appendices.pdf}}
\expandafter\def\csname r@th:fresh-service\endcsname{{57}{163}{}{theorem.57}{CGI_Appendices.pdf}}
\expandafter\def\csname r@eq:many\endcsname{{146}{163}{}{equation.146}{CGI_Appendices.pdf}}
\expandafter\def\csname r@exec:general-reuse\endcsname{{A38.1}{165}{}{subsection.A38.1}{CGI_Appendices.pdf}}
\expandafter\def\csname r@exec:general-law\endcsname{{58}{165}{}{theorem.58}{CGI_Appendices.pdf}}
\expandafter\def\csname r@exec:pair-counts\endcsname{{147}{165}{}{equation.147}{CGI_Appendices.pdf}}
\expandafter\def\csname r@exec:likelihood-tail\endcsname{{148}{166}{}{equation.148}{CGI_Appendices.pdf}}
\expandafter\def\csname r@app:plan-work308\endcsname{{A39}{167}{}{appendix.A39}{CGI_Appendices.pdf}}
\expandafter\def\csname r@th:effective-plan308\endcsname{{59}{168}{}{theorem.59}{CGI_Appendices.pdf}}
\expandafter\def\csname r@app:physical-plans308\endcsname{{A39.3}{170}{}{subsection.A39.3}{CGI_Appendices.pdf}}
\expandafter\def\csname r@cor:paid-radius308\endcsname{{60}{172}{}{theorem.60}{CGI_Appendices.pdf}}
\expandafter\def\csname r@app:moment315\endcsname{{A39.4}{173}{}{subsection.A39.4}{CGI_Appendices.pdf}}
\expandafter\def\csname r@eq:shell315\endcsname{{149}{173}{}{equation.149}{CGI_Appendices.pdf}}
\expandafter\def\csname r@eq:histogram315\endcsname{{150}{174}{}{equation.150}{CGI_Appendices.pdf}}
\expandafter\def\csname r@app:calibration315\endcsname{{A39.5}{175}{}{subsection.A39.5}{CGI_Appendices.pdf}}
\expandafter\def\csname r@eq:pilot315\endcsname{{151}{175}{}{equation.151}{CGI_Appendices.pdf}}
\expandafter\def\csname r@eq:cheby315\endcsname{{152}{176}{}{equation.152}{CGI_Appendices.pdf}}
\expandafter\def\csname r@app:power319\endcsname{{A39.6}{177}{}{subsection.A39.6}{CGI_Appendices.pdf}}
\expandafter\def\csname r@eq:field319\endcsname{{153}{178}{}{equation.153}{CGI_Appendices.pdf}}
\expandafter\def\csname r@th:reject319\endcsname{{61}{179}{}{theorem.61}{CGI_Appendices.pdf}}
\expandafter\def\csname r@eq:reject319\endcsname{{154}{179}{}{equation.154}{CGI_Appendices.pdf}}
\expandafter\def\csname r@app:pool319\endcsname{{A39.7}{179}{}{subsection.A39.7}{CGI_Appendices.pdf}}
\expandafter\def\csname r@eq:odd319\endcsname{{155}{179}{}{equation.155}{CGI_Appendices.pdf}}
\expandafter\def\csname r@eq:pool-stop319\endcsname{{156}{182}{}{equation.156}{CGI_Appendices.pdf}}
\expandafter\def\csname r@app:panel319\endcsname{{A39.8}{184}{}{subsection.A39.8}{CGI_Appendices.pdf}}
\expandafter\def\csname r@app:reserve319\endcsname{{A39.9}{188}{}{subsection.A39.9}{CGI_Appendices.pdf}}
\expandafter\def\csname r@eq:positive319\endcsname{{158}{188}{}{equation.158}{CGI_Appendices.pdf}}
\expandafter\def\csname r@eq:prefix319\endcsname{{159}{191}{}{equation.159}{CGI_Appendices.pdf}}
\expandafter\def\csname r@eq:allocation319\endcsname{{160}{191}{}{equation.160}{CGI_Appendices.pdf}}
\expandafter\def\csname r@app:communication350\endcsname{{A40}{192}{}{appendix.A40}{CGI_Appendices.pdf}}
\expandafter\def\csname r@app:scaling\endcsname{{A41}{192}{}{appendix.A41}{CGI_Appendices.pdf}}
\expandafter\def\csname r@th:scaling\endcsname{{62}{193}{}{theorem.62}{CGI_Appendices.pdf}}
\expandafter\def\csname r@prop:scadd\endcsname{{63}{196}{}{theorem.63}{CGI_Appendices.pdf}}
\expandafter\def\csname r@app:label372\endcsname{{A42}{198}{}{appendix.A42}{CGI_Appendices.pdf}}
\expandafter\def\csname r@app:lab374-1\endcsname{{A42.1}{198}{}{subsection.A42.1}{CGI_Appendices.pdf}}
\expandafter\def\csname r@eq:cmF1\endcsname{{161}{198}{}{equation.161}{CGI_Appendices.pdf}}
\expandafter\def\csname r@eq:cmR1\endcsname{{162}{199}{}{equation.162}{CGI_Appendices.pdf}}
\expandafter\def\csname r@eq:cmR2\endcsname{{163}{199}{}{equation.163}{CGI_Appendices.pdf}}
\expandafter\def\csname r@eq:cmR3\endcsname{{164}{200}{}{equation.164}{CGI_Appendices.pdf}}
\expandafter\def\csname r@eq:cmR4\endcsname{{165}{200}{}{equation.165}{CGI_Appendices.pdf}}
\expandafter\def\csname r@eq:cmR5\endcsname{{166}{200}{}{equation.166}{CGI_Appendices.pdf}}
\expandafter\def\csname r@eq:cmR6\endcsname{{167}{201}{}{equation.167}{CGI_Appendices.pdf}}
\expandafter\def\csname r@eq:cmR7\endcsname{{168}{201}{}{equation.168}{CGI_Appendices.pdf}}
\expandafter\def\csname r@app:lab374-2\endcsname{{A42.2}{203}{}{subsection.A42.2}{CGI_Appendices.pdf}}
\expandafter\def\csname r@app:pilotbias379\endcsname{{A42.2}{205}{}{section*.233}{CGI_Appendices.pdf}}
\expandafter\def\csname r@app:lab374-3\endcsname{{A42.3}{207}{}{subsection.A42.3}{CGI_Appendices.pdf}}
\expandafter\def\csname r@eq:cmQ1\endcsname{{169}{207}{}{equation.169}{CGI_Appendices.pdf}}
\expandafter\def\csname r@eq:cmQ2\endcsname{{170}{208}{}{equation.170}{CGI_Appendices.pdf}}
\expandafter\def\csname r@eq:cmQ3\endcsname{{171}{208}{}{equation.171}{CGI_Appendices.pdf}}
\expandafter\def\csname r@eq:cmQ4\endcsname{{172}{208}{}{equation.172}{CGI_Appendices.pdf}}
\expandafter\def\csname r@eq:cmQ5\endcsname{{173}{208}{}{equation.173}{CGI_Appendices.pdf}}
\expandafter\def\csname r@eq:cmQ6\endcsname{{174}{208}{}{equation.174}{CGI_Appendices.pdf}}
\expandafter\def\csname r@eq:cmQ7\endcsname{{175}{209}{}{equation.175}{CGI_Appendices.pdf}}
\expandafter\def\csname r@eq:cmQ8\endcsname{{176}{209}{}{equation.176}{CGI_Appendices.pdf}}
\expandafter\def\csname r@app:lab374-4\endcsname{{A42.4}{211}{}{subsection.A42.4}{CGI_Appendices.pdf}}
\expandafter\def\csname r@eq:cmS1\endcsname{{177}{212}{}{equation.177}{CGI_Appendices.pdf}}
\expandafter\def\csname r@eq:cmS2\endcsname{{178}{212}{}{equation.178}{CGI_Appendices.pdf}}
\expandafter\def\csname r@eq:cmS3\endcsname{{179}{212}{}{equation.179}{CGI_Appendices.pdf}}
\expandafter\def\csname r@eq:cmS4\endcsname{{180}{213}{}{equation.180}{CGI_Appendices.pdf}}
\expandafter\def\csname r@eq:cmS5\endcsname{{181}{214}{}{equation.181}{CGI_Appendices.pdf}}
\expandafter\def\csname r@eq:cmS6\endcsname{{182}{214}{}{equation.182}{CGI_Appendices.pdf}}
\expandafter\def\csname r@app:lab374-5\endcsname{{A42.5}{215}{}{subsection.A42.5}{CGI_Appendices.pdf}}
\expandafter\def\csname r@eq:cmU1\endcsname{{183}{215}{}{equation.183}{CGI_Appendices.pdf}}
\expandafter\def\csname r@eq:cmU2\endcsname{{184}{215}{}{equation.184}{CGI_Appendices.pdf}}
\expandafter\def\csname r@eq:cmU4\endcsname{{185}{217}{}{equation.185}{CGI_Appendices.pdf}}
\expandafter\def\csname r@eq:cmU5\endcsname{{186}{217}{}{equation.186}{CGI_Appendices.pdf}}
\expandafter\def\csname r@eq:cmU6\endcsname{{187}{217}{}{equation.187}{CGI_Appendices.pdf}}
\expandafter\def\csname r@app:width372\endcsname{{A43}{218}{}{appendix.A43}{CGI_Appendices.pdf}}
\expandafter\def\csname r@eq:cutwidth\endcsname{{188}{219}{}{equation.188}{CGI_Appendices.pdf}}
\expandafter\def\csname r@app:order372\endcsname{{A44}{221}{}{appendix.A44}{CGI_Appendices.pdf}}
\expandafter\def\csname r@eq:ordered\endcsname{{189}{223}{}{equation.189}{CGI_Appendices.pdf}}
\expandafter\def\csname r@app:delay373\endcsname{{A44.7}{226}{}{subsection.A44.7}{CGI_Appendices.pdf}}
\expandafter\def\csname r@app:limits381\endcsname{{A45}{228}{}{appendix.A45}{CGI_Appendices.pdf}}
\expandafter\def\csname r@app:paritycalibration\endcsname{{A45.1}{228}{}{subsection.A45.1}{CGI_Appendices.pdf}}
\expandafter\def\csname r@app:forecast381\endcsname{{A45.2}{229}{}{subsection.A45.2}{CGI_Appendices.pdf}}
\expandafter\def\csname r@th:forecast381\endcsname{{64}{229}{}{theorem.64}{CGI_Appendices.pdf}}
\expandafter\def\csname r@app:mixture381\endcsname{{A45.3}{230}{}{subsection.A45.3}{CGI_Appendices.pdf}}
\expandafter\def\csname r@th:mix381\endcsname{{65}{230}{}{theorem.65}{CGI_Appendices.pdf}}
\makeatother
\begin{document}%
\makeatletter\def\hyper@linkfile#1#2#3{#1}\makeatother%
\maketitle\thispagestyle{plain}
\begin{abstract}
Intelligence is a remarkable physical phenomenon: one part of the universe can acquire a representation of another and use it to anticipate and influence events beyond its immediate experience. We derive fundamental laws governing the nature, capabilities and evolution of intelligence from the causal structure of reality and the physical means available to it. Classical information-theoretic quantities alone are insufficient to characterize intelligence and its fundamental requirements, which depend on the geometry of causal relationships and the consequences they jointly make possible. We determine fundamental limits on the capabilities attainable with given resources and, conversely, on the evidence, memory, computation, time and physical work required to achieve prescribed capabilities. We establish when a single learner can approach the minimum memory and work requirements while attaining the optimal exponent of computational growth. We develop a constructive mechanism for this purpose based on the successive formation of intelligence, each discovery guiding the next. Acquired knowledge can make previously uninformative observations informative, replace repeated discovery by execution and, in certain systems, transform exponential learning requirements into linear ones. These results reveal how intelligence can change the laws governing its own development. In turn, the knowledge that intelligence will need tomorrow can determine how it must learn today. The classical limits of communication and scaling laws of learning, including the conditions under which intelligence can change these laws, emerge as particular consequences of the theory.
\end{abstract}
\vspace{-3pt}
{\centering\small
\hypersetup{linkcolor=blue!72!ink}%
\hyperref[tab:principal]{\strut\textit{Twenty-four insights from the theory}\enspace\textperiodcentered\enspace page~\pageref*{tab:principal}}\par}
\vspace{-3pt}

\section{Intelligence and Its Possible Futures}
One part of the universe can acquire a representation of another.

\phantomsection\label{ins:persistence}Consider the law of reflection. A finite series of measurements can support a model that predicts the angle of reflection for a continuum of incident angles. To reason with the law is to accept that a relationship established in some circumstances will continue to hold in others. The measurements can justify that assumption and further experiments can test it. The law supplies the connection between observed and unobserved cases. Generalization is a bet on the persistence of structure.

Scientific inference relies on the existence of relationships that persist across observations. The preference for parsimonious explanations reflects this premise. Locality, symmetry, conservation and shared causes can make a single relationship govern many phenomena. Yet a law easy to state may be difficult to discover or to use~\cite{mitchell,pearl}. Can a relationship persist through every observation and still elude discovery? Consider the following experiments.

\phantomsection\label{ins:calibration}\noindent\textbf{Experiment~1.}\enspace{}Suppose a sensor reports the product of a fixed sign and a fresh binary target, each equally likely to be $+1$ or $-1$. The targets are independent of one another and of the sign. Reverse the sign of the sensor and every target together. Each reading remains the same. With either sign, every unlabelled sequence of $n$ readings has probability $2^{-n}$. The observer could collect readings indefinitely and remain as uncertain about the sign as at the outset. A single reading of a known target resolves the ambiguity. Learning the sign does not predict any future target. It makes each subsequent report informative about its target.

\Needspace{5\baselineskip}
\begingroup
\setlength{\textfloatsep}{14pt plus 1pt minus 2pt}
\noindent\textbf{Experiment~2.}\enspace{}Now suppose we have five such sensors with independent signs. Choose the pair to calibrate uniformly at random before reading either sign. Two sensors then fail, their identities fixed independently of the experiment. Once the failures are announced, we must choose a surviving sensor and interpret its reading using only the calibration record. A sign may be known perfectly and yet be of no use if its address is forgotten. We must guess only when both calibrated sensors fail, an event of probability $1/10$. Each of the ten pairs admits four sign patterns. All forty records are needed to attain the minimum error of $1/20$ (Section~\ref{sec:fiveports328}).

\noindent\textbf{Experiment~3.}\enspace{}Arrange the sensors around a circle. Choose the first uniformly at random. To choose the second, move one place clockwise if the first sign is positive and two if it is negative. The two addresses reveal the first sign. It is positive precisely when the sensors are neighbors. Each pair is still equally likely. We need record only the pair and the second sign. Twenty records suffice for the same error of $1/20$. The choice of where to look next has preserved the result of an earlier observation.

\begin{figure}[!b]
\centering\includegraphics[width=.647\linewidth]{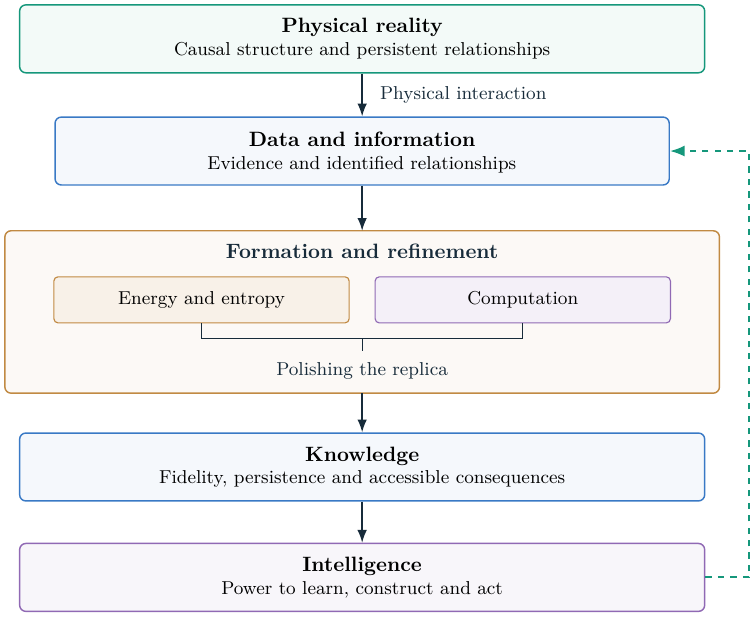}
\caption{Interaction with reality forms and refines a fallible replica. Fidelity, persistence and accessible consequences determine what can be learned and done next. Knowledge can alter the physical and computational means of subsequent acquisition.}\label{fig:cycle}
\end{figure}

Both the sensor and its calibration record belong to the world it measures. The act of forming knowledge can change which physical interactions are informative.

\phantomsection\label{ins:replica}Let us call a physical representation of selected relationships in reality a \emph{replica}. A replica may begin in a state independent of what it represents and be polished through interaction, computation and work. Its fidelity concerns the relationships it is meant to reproduce. It need not retrace the physical history of the world. A representation of a causal relationship can reproduce a consequence by a quite different physical path. A calculation can give the direction of a reflected ray without reflecting any light. Discovering the law of reflection, representing it and using it to predict the path of a ray are three different accomplishments. Each makes its own demands on the observer.

The proposal to learn reusable world models~\cite{lecun2022path} raises a question that applies as much to the observer with five sensors as to a learner building a model of its world. What knowledge must we form before we know what we shall be asked?

\FloatBarrier
\endgroup

\input{parts/insight_map_v340.tex}
\linespread{0.986}\selectfont
\setlength{\parskip}{0.16em}
\setlength{\abovedisplayskip}{7pt plus 1pt minus 1pt}
\setlength{\belowdisplayskip}{7pt plus 1pt minus 1pt}

Which relationships must a learner preserve about the world? What does it cost to discover, retain and use them? How does a discovery change the cost of the next one? These questions lead us to study the structure of intelligence, its fundamental requirements and its evolution. Proofs and further results appear in the companion volume, \CGIcompanion{Doc-Start}{\textit{Mathematical Appendices}}.

\subsection{Causal Worlds and the Convergence of Intelligence}\label{sec:causal-worlds}
Consider several observers studying the law of reflection. They need not see the same rays, possess instruments of the same precision, or describe their measurements in the same coordinates. The relationship they seek is common to their experiments. If each forms a faithful representation of it, their descriptions should agree about its consequences wherever their domains of validity overlap. The ability to arrive at common knowledge through different experiences gives intelligence a value beyond the particular system in which it was formed; much of science depends on it.

\phantomsection\label{ins:universality}Different worlds can have different causal geometries. A relationship discovered today might cease to hold before it can be used, or a cause might be inaccessible to every available observation. The possibility of intelligence and the physical requirements of forming it depend on such properties. We seek principles common to the class $\mathbb{G}_{\mathrm{adm}}$ of causal geometries satisfying the physical and statistical requirements below. A common theory can describe worlds with very different limits. Some may require a description as detailed as the world itself.

For a world $\omega$, let $\Gamma_\omega^{\rm nat}$ denote its native causal structure. At time $t$, intelligence $i$ has access to the geometry $\Gamma_t^{(i)}$ and has formed a fallible replica $\widehat\Gamma_t^{(i)}$ of selected relationships in that world. Learning can open new means of interaction within unchanged physical laws. Even when two intelligences discover the same relationship, their available instruments and the resources they require to exercise it may differ. Their knowledge is equivalent on a common family of predictions, interventions and physical tests if it reproduces the same relevant laws and consequences under matched conditions. Thus different intelligences can, when the relationships are identifiable and faithfully represented, arrive at the same knowledge without becoming the same physical system. Where successive use matters, the equivalence must survive the admitted compositions. Agreement alone cannot establish fidelity. The classical merging of opinions concerns convergence of conditional predictions under absolute-continuity hypotheses \cite{blackwelldubins1962cgi}; here the question extends to different physical means of discovering and realizing common relationships.

\input{parts/prh.tex}

\begin{figure}[!t]
\centering\includegraphics[width=\linewidth]{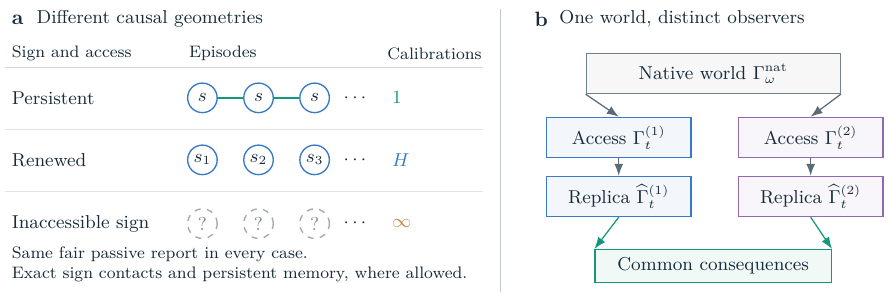}
\caption{Different worlds and different access geometries can obey the same rules. (a) Independent fair masked targets have identical passive observation laws in these three interfaces, but the physical ability to acquire the sign and its persistence determine the cost of exact service over $H$ episodes. (b) Two observers of a common world may have different legal operations and representations; agreement is tested on their shared domain, without presuming identical resources or coordinates. The diagrams show the relationships and the interactions available in each world.}\label{fig:worlds}
\end{figure}

\phantomsection\label{ins:persistent-sign}Calibration illustrates the importance of persistence and access. A sign that persists for $H$ episodes needs only one exact calibration if one bit of memory survives. A sign independently renewed at every episode needs $H$ exact calibrations. If calibration is not physically permitted and the sign is initially unknown, exact recovery from the unlabelled reports is impossible, regardless of their number. For independent fair targets the readings have the same law under a common sign as under fresh signs. Yet with a common sign two readings agree exactly when their targets agree. Comparing each later reading with the first gives $H-1$ independent relative signs. Only the overall sign remains unknown. Fresh independent signs conceal even these comparisons. Figure~\ref{fig:worlds} counts the exact calibration contacts required in each case.

\subsection{The Governing Problem}
We fix an externally testable capability specification $\mathcal B$: predictions, actions, interventions, or learning and adaptation tasks, including their conditions of use and workload. The vector $D$ specifies fidelity and reliability. Capabilities need not admit a total ordering. To compare intelligences we must hold these tests, initial knowledge, access to reality and permitted exercise resources fixed; held-out consequences assess generalization and successive tasks assess adaptation.

The \emph{causal geometry} of a learning problem describes how the available observations and actions shape a learner's present and future capabilities and their costs. Intelligence, itself part of the world, can transform that geometry. For finite controlled problems, write
\begin{equation}\label{eq:native-specification}
 \Gamma^{\rm nat}_t=(p_t,\mathsf X,\mathsf A,\mathsf P,\mathsf c,\mathsf B,\mathsf L).
\end{equation}
Here $\mathsf X$ is the set of possible physical states of the system. Write $X_t$ for its state at time $t$ and $h_t$ for the history accessible to the learner. The conditional law $p_t$ assigns probability $p_t(x)=\Pr(X_t=x\mid h_t)$ to each state $x\in\mathsf X$. The set $\mathsf A$ specifies legal controls at each accessible history; $\mathsf P$ specifies the outcome-resolved transitions, including legal reverse controls where applicable; $\mathsf c$ gives their resource charges; $\mathsf B$ prescribes initial, terminal, isolation and restoration conditions; and $\mathsf L$ specifies the fidelity tests. History-dependent laws can be represented by enlarging the state. The resource budget includes any information the learner must retain for this enlargement. We call these conditions \emph{native} because the world, apparatus and task specify them before the learner is chosen. A \emph{contact} is one permitted interaction with the world.

At step $t$, let $x_t$ be the state, $a_t$ the selected legal action and $z_t$ its native mark. The mark includes the observation $o_t$ and the resource charges, some of which may be hidden from the learner. Write $x_{0:n}=(x_0,\ldots,x_n)$ and similarly for actions and marks. Under a policy $\pi$ that selects actions according to $\pi_t(a\mid h_t)$, the joint law assigns each trajectory the probability
\begin{equation}\label{eq:native-history}
 p^\pi(x_{0:n},a_{0:n-1},z_{0:n-1})=p_0(x_0)\prod_{t=0}^{n-1}\pi_t(a_t\mid h_t)\,\mathsf P(z_t,x_{t+1}\mid x_t,a_t).
\end{equation}
The controller cannot use a hidden world label unless it is revealed through the declared interactions. Summing over hidden states and marks gives the joint response law and costs of any admitted policy. Direct enumeration is possible for a finite menu, although the cost may be prohibitive.

\paragraph{Admissible geometries.} Initial and transition laws must be normalized and nonnegative; controls must respect causal order, physical permissions and conservation constraints. Hard caps hold on every branch. An expected budget applies under the declared law and must be carried forward as a joint constraint or allocated across branches. Concatenation must match boundary conditions and account for changes of physical state. A sufficient reduction preserves the joint response and resource tests, including return and admitted compositions, without granting the controller hidden states, free transcripts or free randomness. A statistical equivalence requires a physical implementation before a learner can use it. Theorem~\ref{th:reduction}, (\ref{eq:transfer-cert}) and (\ref{eq:cone}) give calculable tests for parts of this requirement. We distinguish the size of a scientific description from the size of a surviving record and the resources to discover and realize it.

We use $\Gamma_t$ for the accessible causal geometry, represented by the native description itself or a sufficient reduction in the declared class. The learner forms and polishes a replica $\widehat\Gamma_t$ through its interactions with the world. What survives in memory is a record. What the learner can reproduce from it depends also on how it reads the record. In Experiment~3, two addresses and one sign suffice to recover both signs because the learner knows how the second sensor was chosen. The limits of a learning task can be defined before a particular architecture or training algorithm is chosen. We account separately for observations, instructions, physical work, memory and elapsed time.

\phantomsection\label{ins:successor374}Consider three independent fair bits. One observer knows $X_1$, the other $X_2$. Both seek $X_3$ exactly and can buy any parity at unit cost. Each needs one measurement. Give both the same report $X_1\oplus X_3$. The first observer can now recover $X_3$. The second must still pay one unit. A description that records only the present price of the task would assign these observers the same state. It would give the wrong price for at least one of them after the observation (Section~\ref{sec:state-evolution354}).

Let $\mathfrak R$ map a capability specification $\mathcal B$, fidelity vector $D$ and geometry $\Gamma$ to the upward region of feasible joint resource budgets $\mathcal R(\mathcal B,D;\Gamma)$. Write a budget as $\boldsymbol\beta=(W,\mathbf b)$, where $W$ is work and $\mathbf b$ collects the other resource allowances. Its inverse $\mathcal K_t$ contains the capability--fidelity pairs attainable at that budget; there need not be a natural scalar ranking. For a nested capability family indexed by $q$ at fixed tolerances, its greatest feasible index is well defined whenever the maximum exists. Let $\Phi$ be the map updating accessible geometry after a lawful action $a_t$ and observed consequence $o_t$. The following relations give the resources required for a capability, the capabilities attainable within a budget and the evolution of both:
\begin{equation}\label{eq:gamma-governing}
\boxed{\begin{gathered}
 \mathcal R_t=\mathfrak R(\mathcal B,D;\Gamma_t),\\
 W_t^*(\mathcal B,D;\mathbf b)=\inf\{W:(W,\mathbf b)\in\mathcal R_t\},\\
 \mathcal K_t(\boldsymbol\beta)=\{(\mathcal B,D):\boldsymbol\beta\in\mathcal R_t\},\\
 \Gamma_{t+1}=\Phi(\Gamma_t,a_t,o_t).
\end{gathered}}
\end{equation}
The first three lines describe one set of possibilities. We can read it from a task to its costs or from a budget to the tasks it permits. The last line tells us how those possibilities change as the learner acts.

\subsection{How to Read a Limit}

To read a limit, first specify which consequences of the learner's actions must be preserved. We can then ask which details of the world and apparatus in (\ref{eq:native-specification}) determine those consequences in (\ref{eq:gamma-governing}). The same physical system can admit different simplifications for different questions.

A lower bound applies to every learner with the stated means. A construction shows how closely one can approach it. Comparing the two requires the same task, accuracy and resource allowances on both sides. Even a short description of an optimal record can be costly to discover or to implement.

We measure entropy $H$, mutual information $I$ and relative entropy $D_{\rm KL}$ in nats unless indicated otherwise. Subscript 2 denotes bits. The binary entropy is $h_2(p)=-p\log_2p-(1-p)\log_2(1-p)$, with $0\log_20=0$.

\input{parts/convergence_main_v340.tex}

\section{The Structure of Intelligence}\label{sec:area-structure}
\subsection{The Geometry of a Continuation}
How can we tell whether two descriptions carry the same knowledge for a prescribed purpose? They may agree on observed outcomes while disagreeing about an intervention not yet performed, or about the resources needed to exercise a prediction. A \emph{continuation} specifies what may happen next, including which actions are allowed, what they reveal and which demands the record must meet. Each choice can depend only on what is accessible when it is made.

We compare the consequences attainable by one design across those futures, including its observations, costs and successor state. Changing the admissible tests can change what must be retained. For a fixed stochastic process, computational mechanics identifies histories with the same conditional future law, yielding minimal sufficient predictive states \cite{shalizi2001cgi}; predictive rate--distortion approximates these states \cite{still2010cgi}, and $\epsilon$-transducers extend the principle to input--output processes \cite{barnett2015cgi}. Here identical reports for every input can carry different physical charges, and identical present resource boundaries can lead to different successor boundaries (Section~\ref{sec:state-evolution354}).

\paragraph{Data, knowledge and the limits of passive observation.}
Suppose an observer were given the exact law of its readings. Which uncertainty would remain? In the calibration experiment the observer could know that law exactly and still be unable to tell which way the sensor was oriented. Let $\Theta$ lie in a finite family of causal worlds with a prior, $O=P_\Theta$ be its passive observation law, and $J$ be its class under a fixed set of admitted continuation tests. Conditional on $\Theta$, let $Y^n$ be independent observations from $O$. By the Markov relation $J\to O\to Y^n$ and the conditional chain rule,
\begin{equation}\label{eq:passive-structure}
 H(J\mid Y^n)=\underbrace{H(J\mid O)}_{\text{Structural ambiguity}}+\underbrace{I(J;O\mid Y^n)}_{\text{Finite-data uncertainty}}.
\end{equation}
In a finite family, the frequencies of finitely many separating events identify $O$ with vanishing error. The second term in (\ref{eq:passive-structure}) therefore tends to zero. \phantomsection\label{ins:infinite-data}The first can persist even with infinite data. Two worlds may have the same observation law and require different actions. A law that has been identified may apply to indefinitely many new observations, while the law itself may remain undetermined by any number of observations of a particular kind.

The structure gap~\cite{patelStructureGap} can also arise with finite data. Suppose two rules disagree only on inputs missing from the examples. If such inputs occur with positive probability, a further example can distinguish the rules. If they have probability zero, both rules induce the same observation law. A known symmetry may still determine the missing answers from the observed ones. Another observer may also have access to the inputs on which the rules disagree.

For several observers $i$ with finite passive-law families $O_i$, exact asymptotic identification of a shared target is possible separately if and only if $H(J\mid O_i)=0$ for each. Even when this fails for every observer, $H(J\mid O_1,\ldots,O_k)=0$ can permit collective identification if their observations are pooled through an admitted channel. This criterion determines statistical identifiability. The cost of pooling records depends on the channel.

\input{parts/common_geometry_v340.tex}

\subsection{Preserving a Continuation under Reduction}
Suppose an instrument reports only a coarse reading. Can we recover the distribution of the discarded detail from the reading by the same rule in every world? Can the apparatus carry out that rule within its budget? Let $P_j$ be the fine mark law in possible world $j$, including labels of the physically relevant effects. Let $Z=\pi(Y)$ be a retained report, and $r_j(y\mid z)$ the conditional law on its fiber. For positive weights $p_j$ of sum $s$, define the conditional reduction loss $\ell_p(z)$ by
\begin{equation}\label{eq:affinity-def}
 \ell_p(z)=-s\ln\sum_{y:\pi(y)=z}\prod_j r_j(y\mid z)^{p_j/s}.
\end{equation}
Use common positive support in the following calculation. This function is nonnegative by H\"older's inequality. It vanishes exactly when the conditional laws of all positively weighted worlds agree.

\begin{theorem}[Common reduction of a marked operation]\label{th:reduction}
For any real function $u$ on the report, define $\mathcal V_p(P,u)=\min_q[\sum_jp_j\KL(q\Vert P_j)+\EE_q u(Z)]$, where $q$ ranges over probability laws on the fine marks. Let $\bar P$ be the family of report laws, $\bar P_j=P_j\circ\pi^{-1}$; for this family the minimization is over report laws. Then
\begin{equation}\label{eq:affinity-law}
\boxed{\mathcal V_p(P,u)=\mathcal V_p(\bar P,u+\ell_p),\qquad
0\le\mathcal V_p(P,u)-\mathcal V_p(\bar P,u)\le\max_z\ell_p(z).}
\end{equation}
The row is lossless for all positive weights and all such functions precisely when the conditional laws agree within each report fiber. If marks include the required charges and successor labels, and one world-independent conditional refinement is a permitted operation with the same joint charges and terminal conditions, this lossless reduction transfers both observation laws and the corresponding adaptive controls. Physical return additionally requires a lawful lift of the forward and reverse operations, with their resource boundary preserved.
\end{theorem}
\begin{proof}
Decompose each divergence into its report divergence and conditional divergence. At fixed $z$, the minimum of $\sum_jp_j\KL(q(\cdot\mid z)\Vert r_j(\cdot\mid z))$ is exactly $\ell_p(z)$, attained by the normalized weighted geometric mean. The bounds follow by taking the minimum over report laws. Varying $u$ can concentrate the optimum arbitrarily close to any fiber; hence zero loss for every $u$ requires zero defect on every fiber. A common conditional refinement simulates the fine mark by drawing from its world-independent law. With the stated legal lift, induction over a finite controlled history gives the same full observable law, charges and terminal tests. Any extra simulation or physical installation cost must be included in the lift; the statistical factorization alone does not furnish that operation.
\end{proof}

\paragraph{Finite-horizon approximation and common attainment.}
Suppose the preceding factorization is only approximate. On each native row let $r_0$ be a reference conditional refinement on the common support, independent of the world. Assume that $\ell_{(1/2,1/2)}(z)\le\eta$ for the pair $(r_j,r_0)$ on every row and report. Then the fine kernel and the lifted report kernel differ in total variation by at most $\epsilon=\sqrt{1-e^{-2\eta}}$. For an $n$-step controller, the discrepancy of any common $[0,1]$-valued terminal response is at most
\begin{equation}\label{eq:transfer-cert}
 \boxed{\Delta_n\le \min\{1-(1-\epsilon)^n,\sqrt{1-e^{-2n\eta}}\}.}
\end{equation}
Indeed, conditional on a common history, couple the next two marks maximally; shared controller coins select the same action until the first disagreement. The conditional affinity bounds TV by Cauchy--Schwarz, and the probability of remaining coupled is at least $(1-\epsilon)^n$. Alternatively, summing the square-root products of path probabilities backwards gives full-history affinity at least $e^{-n\eta}$, hence the second bound by Cauchy--Schwarz. These bounds hold simultaneously for all tests of one design. The comparison requires a common legal action skeleton and matching successor and resource labels. Hard caps must be checked on the complete common support, including the refinement's own physical charges; an expectation bound alone cannot certify them. When a physical lift in each direction respects that boundary, applying the estimate in both directions gives inner and outer response-region brackets with this slack. The certificate applies to the specified finite realization.

The same defect relates a forward law $F$ and a time-aligned reverse law $R$. With weights $(1-t,t)$ and positive conditional support,
\begin{equation}\label{eq:affinity-return}
 \left.\frac{d}{dt}\ell_{(1-t,t)}(z)\right|_{0^+}
 =\KL(F(\cdot\mid z)\Vert R(\cdot\mid z)).
\end{equation}
Its expectation under the forward report is the KL divergence lost by reducing the entire marked path. When the microscopic path relation \cite{crooks1999cgi} identifies mean excess work in units of $k_BT$ with the forward--reverse divergence, the lost divergence measures how much dissipation coarse graining conceals \cite{gomezmarin2008cgi}. Only reverse processes compatible with the available operations enter the work minimum.

Consider a reversible contact between two equal blocks. In two worlds the contact has the same uniform marginals and zero signed work. The block reports are identical. Yet a finer observation reveals that the contact preserves a label with probability $3/4$ in one world and $1/4$ in the other.

\subsection{The Power of a Representation}
\phantomsection\label{ins:equal-information}The information bottleneck asks how much information about a specified target survives compression~\cite{tishbyIB}. How much predictive value survives when the record has a fixed number of bits? Even at equal acquisition cost and equal mutual information with the source, ten bits can preserve the entire reduction in squared prediction loss in one experiment and at most $1.36\%$ in another. In one experiment ten signs determine the answers to $1{,}023$ parity questions. In the other the $1{,}023$ signs vary independently. Let $T$ be the vector of centered target questions, weighted by square roots of their weights, chosen independently for subsequent service. The optimal improvement in squared prediction loss from record $K$ is $\EE\|\EE[T\mid K]\|^2$. A finite memory must encode the posterior vectors themselves, through a partition or a randomized rule. Their covariance describes only the corresponding linear approximation. We embed the coordinate and parity families of~\cite[Proposition~8]{soltanalianFiniteIntelligence} in a single prediction problem. Take two independent uniform $d$-bit words $U,V$, where $d=2^m-1$, and an independent fair switch. If the switch is zero, the $d$ tasks are the nonconstant Walsh signs on the first $m$ bits of $U$; otherwise they are the $d$ individual signs of $V$. Weight the tasks equally. Experiments reveal $U$ or $V$, with equal native price. Their source information and spectra of the covariance of task posterior means agree, as do one- and two-task posterior distributions. In the first experiment an $m$-bit record preserves the entire posterior prediction; in the second it preserves at most $2m\ln 2/d$ of the full squared predictive norm. At $m=10$ this fraction is at most $20\ln 2/1023$. Indeed, for independent signs $V_j$, $\EE\sum_j(\EE[V_j\mid K])^2\le 2I_{\rm n}(V;K)\le2m\ln2$, using binary relative entropy and independence. The first record retains its $m$ essential bits. In both experiments the posterior mean of each sign has variance $1/4$ before weighting. Their spectra therefore predict the same linear relaxation, while their finite records serve very different collections of consequences.

\phantomsection\label{ins:memory-gap}Now predict the product of one independently and uniformly chosen target sign from each of $N$ independent copies, with all indices revealed after writing. For fixed $m\ge2$, the minimum fixed-length memory rates preserving any fixed positive fraction of the full experiment's reduction in mean squared error are $m$ and $d-1$ bits per copy as $N\to\infty$, respectively (Appendix~\ref{app:boundary328}). In the second experiment reversing all signs in two copies leaves every product unchanged. Equal information and equal spectral data can therefore conceal an exponentially different demand on memory.

More generally a binary record must admit an algebra of affordable responses. Let $X$ consist of $b$ independent fair bits, $K$ contain $m$ bits, and define the conditional entropy deficit $h=m-H(K\mid X)$, in bits. A reader must answer every parity $a^\top X$ exactly using at most $q_a$ adaptive cell reads, with no other correlated source. Then
\begin{equation}\label{eq:parity-entropy}
\boxed{\sum_{a\in\mathbb F_2^b}t^{q_a}\le(1+t)^h,\quad 0<t\le1.}
\end{equation}
In particular, if the common cap is $q$, $b\le h h_2(\min(q/h,1/2))$ for $h>0$, with $b=0$ at $h=0$. Here $h_2$ is binary entropy. Theorem~\ref{th:main} proves the general graded restriction inequality from which this follows, allowing arbitrary stochastic writers and adaptive exact readers. Wu~\cite{wu2026} studies how the costs of consulting and updating a record govern its organization. For conjunctions, counting low-degree monomials in the stored bits bounds how many questions the reader can answer~\cite[Theorem~3.5]{wu2026}. Here we count independent responses on each conditional support of the record, allowing different cells to have different costs. Memory capacity, formation allowance, acquisition and exercise must be satisfied together. These mathematical bounds differ from the classical question of how many source bits can be retained, because the record must make all its prescribed responses executable.

\paragraph{Asking the record and asking reality.}\phantomsection\label{ins:ask-reality} Suppose a learner has $1{,}024$ bits of memory for $1{,}024$ source bits. To answer a question about the parity of any subset, it may read both its record and the source. How many bits must we let it read from each? With equal limits on the two kinds of access, the least allowance that suffices for every parity is either 115 or 116 reads of each kind (Appendix~\ref{app:fresh-304}). What we must remember today depends on what we shall still be able to observe when the question is asked. Appendix~\ref{app:architectural-converses} shows how noise, circuit size and depth limit what can be recovered from the record alone.
\input{parts/state_v304.tex}
\linespread{0.986}\selectfont
\setlength{\parskip}{0.185em}
\input{parts/learner_main.tex}
\subsection{From Predicting a Limit to Attaining It}\label{sec:common-attainment-main}
Relabel the outputs of a network. The least cost of producing them can stay the same while the required answers change at almost every label (Section~\ref{sec:service374}). How much must we know to choose an operation that attains a price we can already predict? On the convex belief fibers and common finite legal menus of Appendix~\ref{app:common-attainment}, exact agreement of all optimized expected resource prices permits a common attaining lottery. Approximate agreement is more demanding: the worst normalized common-budget slack has sharp order $\min\{\sqrt{K\epsilon},\epsilon^{1/3}\}$ for a menu of $K\ge3$ policies and frontier discrepancy $\epsilon$. Thus a learner may need far more precision to attain a predicted boundary than to estimate the boundary itself. The result prices the expected use of a given menu of operations. Installing the controller carries a separate cost.
\input{parts/storage_main_v315.tex}
\input{parts/precision_main_v315.tex}

\paragraph{What structure determines.} The decision-compression, commitment and reduction laws determine what a single acquisition must preserve; the interaction and executable-memory laws determine which relationships matter and what it takes to use them. Equal information, accuracy or present limits need not determine future capabilities.

\section{The Fundamental Requirements of Intelligence}\label{sec:area-requirements}
\subsection{Joint Evidence, Motion and Resources}
Section~\ref{sec:area-structure} identified the relationships that a representation must preserve for future use. What evidence must a learner acquire to establish them? For a prescribed answer it suffices to rule out the worlds in which that answer would be wrong. One measurement can rule out several alternatives. It can also leave the apparatus far from the site of the next measurement. Adding the costs of separate tests can therefore count some evidence twice and overlook the cost of moving between sites.

Consider a finite controlled apparatus with a finite family of calibrated laws. Under type $\theta$, let $P_\theta^{xa}$ be the joint law of the mark and next state when action $a$ is taken at $x$, and let $p_\theta(x'\mid x,a)$ be its state marginal. The possible motions in the causal geometry~\eqref{eq:native-specification} define a directed graph. Draw an arrow $x\to x'$ whenever some permitted action $a$ gives $p_\theta(x'\mid x,a)>0$. We assume this graph is strongly connected under the true type $\theta$. Let $\lambda$ index alternative types. Let $c(x,a)$ denote the nonnegative vector of resource debits for this action and set $d_{\theta\lambda}(x,a)=\KL(P_\theta^{xa}\Vert P_\lambda^{xa})<\infty$. Let $E_\lambda$ contain exactly the executable programs acceptable in type $\lambda$ and fix $e\in E_\theta$. Write $z(x,a)\ge0$ for stationary occupation rates up to scale, or expected visit counts over a run of finite mean length with identical initial and final state laws. Its total resource vector is $b$, and $D_\lambda$ is its accumulated mean log-likelihood evidence against type $\lambda$. The graph tells us where the apparatus can go. The transition probabilities constrain how often it can visit each state. The same visits supply the evidence and incur the resource charges. For known $\theta$, their joint range is the image of the balanced occupation cone.
\begin{equation}\label{eq:cone}
\boxed{\begin{aligned}
 b&=\sum_{x,a}z(x,a)c(x,a),\\
 D_\lambda&=\sum_{x,a}z(x,a)d_{\theta\lambda}(x,a),\\
 \sum_a z(x,a)&=\sum_{u,a}z(u,a)p_\theta(x\mid u,a).
\end{aligned}}
\end{equation}
The constraint $D_\lambda\ge1$ for every rejecting type $\lambda$ (one with $e\notin E_\lambda$) prices the evidence against all incompatible alternatives using the same observations.  Balance restricts experiment frequencies to those consistent with the state dynamics. Boundary conditions, confidence, computation and return still need a construction.

The cone is calculable without deciding on the architecture of a learner. Balance follows by equating expected departures and arrivals at each state. Conversely, normalize a nonzero balanced flow to unit mass and choose actions in proportion to their weights at each occupied state. The state marginal is stationary, hence a mixture of stationary laws on recurrent classes. Under $\theta$, a stationary policy giving every available action positive probability has finite mean travel time between states. Thus a visit to each class for its prescribed fraction of a long run incurs vanishing mean travel cost per step. This is a statement about a supplied observation law and its steady-state mean geometry; a learner that must first discover its type and then guarantee whole-system confidence must also pay for the discovery, commitment and execution. The forest and hidden-interface constructions below address that harder requirement in their native settings. Controlled sensing and sequential design are important antecedents \cite{nitinawaratmarkovcgi,nitinawarat2013cgi}.

There is a direct transformation principle in (\ref{eq:cone}). Fix the nominated truth $\theta$, a nonnegative scalar resource price, and a collection of possible rejecting alternatives. In the returning mean-rate interface, define $S_\theta$ as the downward set of evidence vectors that balanced flows can produce at price at most one. For a required nonnegative vector $v$, the minimum balanced price is its gauge $g(v)=\inf\{b\ge0:v\in b S_\theta\}$. If two apparatuses $P,Q$ admit these same evidence coordinates, the sharp joint-evidence substitution factor is
\begin{equation}\label{eq:gauge}
 \Lambda_{P\leftarrow Q}=\inf\{l\ge0:S^Q_\theta\subseteq l S^P_\theta\}
 =\sup_{v\in S^Q_\theta}g_P(v).
\end{equation}
This is an exact gauge identity for the closed balanced regions (with extended values). Finite polyhedral specifications permit linear-program certificates. The observation law, reachable state, price and required rejecting worlds must all be specified. For two alternatives, suppose $P$ has a unit-price evidence body given by the triangle $v_1+v_2\le1$, $v_i\ge0$, and $Q$ has the square $0\le v_i\le1$. The coordinatewise maxima agree, yet simultaneous unit evidence has price two in $P$ and one in $Q$. The substitution factor is two. If acquisition of the apparatus or the pilot is needed, its price joins the same resource region; the balanced-rate identity does not itself assert exact finite channel simulation. In particular, arbitrary output-law simulation and hard-resource stopping have different constraints. Li and Liu~\cite{liuli2026} determine the expected number of samples needed to reproduce a sequential experiment from another source to leading order. Here each observation can change the state of the apparatus and hence which measurements and return paths remain available.

Mean charges are insufficient for a different reason when the resources are hard caps. In the finite returning apparatus of Theorem~\ref{gx:th:hard}, the marked law has a common value function $H(p,\lambda)$ with an additive potential on the native state. The within-row minimum has exactly the form (\ref{eq:affinity-law}). A one-sided derivative of this value gives the stationary expected information--resource region (Theorem~\ref{gx:th:tangent}), whereas its full dependence on prices gives the hard-reliability calculation (Theorem~\ref{gx:th:hard}). For two devices with identical observation and load marginals, different coupling of evidence with loads can yield distinct optimal error exponents. The explicit load example (Proposition~\ref{gx:prop:load}) and finite comparison construction show why it is the \emph{joint mark} that belongs to the geometry. Guaranteed navigation in that theorem is stronger than almost-sure eventual return; it must not be dropped.

\input{parts/continuation_v308.tex}
For exact world identification, Theorem~\ref{th:reject319} gives a finite converse when a single observation supplies evidence against several alternatives. At a fixed true world the events of declaring distinct wrong worlds are disjoint. This argument need not extend to alternatives that share acceptable answers. We apply it next to connectivity and whole-map reliability.
\input{parts/pool_main_v319.tex}
\input{parts/five_ports_main_v328.tex}

\input{parts/acquire.tex}
\input{parts/detector_field_main_v327.tex}
\input{parts/precision_transition_main_v335.tex}
\subsection{Physical Work}\label{sec:physical-work330}
Prediction enters both the dissipation of driven systems~\cite{stillPrediction} and the work extractable in perception--action loops~\cite{fiderer2026agents}. How much work must a learner supply to acquire the knowledge on which a prediction rests? A reading can serve twice, first to obtain the answer and later to restore the memory used to find it. Even when two learners recover the same bit from the same readings, the minimum work can depend on when those readings are available.

To evaluate $W^*$ in~\eqref{eq:gamma-governing}, we ask which reverse processes the available controls permit. For a prescribed transformation in an ideal partition medium, Theorem~\ref{th:reverse-access} gives
\begin{equation}\label{eq:work-main}
 \frac{W^*}{k_BT}=\Delta\Psi+\min_{g\ {\rm legal}}\KL(P\Vert Q_g).
\end{equation}
Here $\Psi$ is the conditional free energy in units of $k_BT$. The forward law $P$ describes the world, the incoming record, the ports visited and their readings, and the outgoing record. The law $Q_g$ describes the reverse process in the same coordinates. The controller $g$ can use only the readings available through its contacts. The free-energy floor is attained precisely when such a return reproduces the full joint law. Even experiments with identical forward contact laws and grouped entropies can differ in this respect (Appendix~\ref{app:reciprocal-full}).

\Needspace{4\baselineskip}
\phantomsection\label{ins:five-windows}Consider five equally probable worlds $(X,Y,Z)$, namely $000,001,010,100,111$. The learner must tell whether it is in the last world. Either product $XY$ or $YZ$ gives the answer. Observing either pair together permits formation at the free-energy floor in this ideal medium. What if each reading disappears before the next arrives?

\phantomsection\label{ins:history-work}\looseness=-1 The bit can still be recovered. To see how the timing of the readings enters the work, consider successive thermal banks with independently driven active contacts. At stage $t$, let $I_t$ and $J_t$ be the old and new banks, $X$ the persistent world, and $V_t$ the signal available at return; $I_b$ denotes conditional mutual information under the joint post-write law $b$ of $(X,I_t,J_t)$. Write $\Delta\mathcal F$ for the change in dimensionless memory free energy including correlations, $\tau_t$ for the hold duration and $\mathcal D_t$ for the passive free-energy dissipation rate per unit time. Let $L$ be the total minimum absolute active current length required for writing, return and compensated holding, and $A$ the upper bound on expected active transitions, with $A>L$ for finite work if $L>0$. For each feasible history these quantities determine the minimum net work.

\Needspace{7\baselineskip}\smallskip
\phantomsection\label{ins:bank-work}%
\noindent\makebox[\linewidth][c]{\textbf{The fundamental work equation for forming and maintaining knowledge}}
\[
\boxed{\begin{aligned}
\frac{W^*}{k_BT}={}&\underbrace{\Delta\mathcal F}_{\substack{\text{Change in free energy of}\\\text{memory and its correlations}}}+\underbrace{\sum_t I_b(X;I_t\mid J_t,V_t)}_{\substack{\text{Old bank's information about }X\\\text{given new bank and signal}}}\\[-1pt]
&+\underbrace{\sum_t\tau_t\mathcal D_t}_{\text{Work to counter thermal noise}}+\underbrace{2L\operatorname{artanh}(L/A)}_{\substack{\text{Extra work from limited}\\\text{memory state changes}}} .
\end{aligned}}
\]
Each term on the right is dimensionless. The final term uses the inverse hyperbolic tangent; it is zero at $L=0$, including the case $A=0$. For the prescribed history, $W^*$ is the infimum of net bank work, including the work supplied by the active drives (Theorem~\ref{th:joint-cycle}). The causal geometry fixes which signals $V_t$ are available at return. The second term measures how much the old bank still tells us about the world once the new bank and those signals are known.

 When only the endpoints are prescribed, which of the histories connecting them requires the least work? The final law of each stage must be the initial law of the next. Theorem~\ref{th:common-history} minimizes over such histories for reciprocal transformations interleaved with motion. The physical ingredients of the bank equation include Landauer's bound, reversible uncomputation and finite-activity transport \cite{landauer,bennett1973,dechant2022cgi}.

\input{parts/five_main_v304.tex}
\input{parts/attainment_main_v307.tex}
\input{parts/power_main_v319.tex}
\input{parts/work_memory_main_v315.tex}
\input{parts/calibration_main_v315.tex}
\subsection{An Intelligence That Discovers Its Own Executable Structure}\label{sec:flagship}
Can a learner attain a fundamental limit when it must first discover the relationships that make its observations informative? Consider a forest in which each connection passes its signal only at the right input setting. Once the learner knows the settings through one layer, it can choose inputs that reveal the wiring in the next. For width 16 and depth 10, the same exact future response law requires 50 successive layer observations or 5,119 observations fixed in advance. What does it take to turn those 50 observations into a working replica? At each depth $\ell=0,\ldots,L$, there are $w=2^d\ge2$ vertices. The roots return $y_{0,j}=x_{0,j}$, with the root bits chosen by the learner during acquisition. Each vertex at positive depth has an unknown predecessor $p_{\ell,j}$ and an unknown binary sign $s_{\ell,j}$, and responds by
\begin{equation}\label{eq:flagship}
 y_{\ell,j}=\mathbf1_{\{x_{\ell,j}=s_{\ell,j}\}}y_{\ell-1,p_{\ell,j}}.
\end{equation}
In each experiment the learner chooses a whole stimulus and a positive depth. It observes only the $w$ responses at that depth. Capability is exact service of \emph{every} response at every layer for all subsequent inputs, with no teacher access at service. The native layout is public. The wiring and signs are hidden. An experiment fixed in advance need not reach a vertex's informative setting at all.

\begin{figure}[!t]
\centering\includegraphics[width=\linewidth]{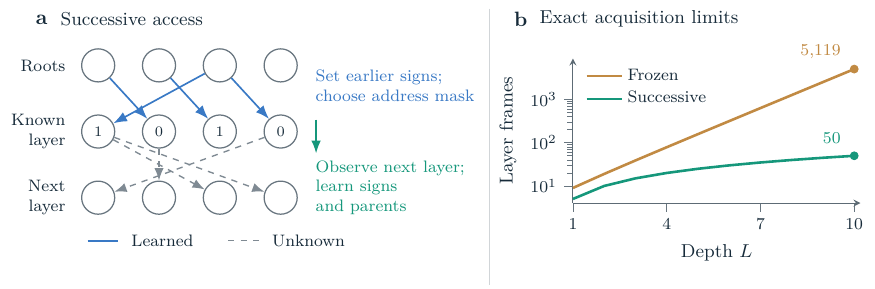}
\caption{From observation to executable knowledge in the hidden forest. (a) The schematic shows four vertices per layer. The layer layout is public, but each parent and sign is initially unknown. Learned signs allow the experimenter to set the preceding layer to the desired address masks; observations at the next layer disclose the remaining signs and parents. (b) Exact frame counts from (\ref{eq:forest-count}) for width $16$ ($d=4$). The two learners have the same required exact response law. Stimulus generation, formation, and service have their own charges.}\label{fig:forest-overview}
\end{figure}

Theorem~\ref{core:frozenprice} gives the exact fundamental acquisition limit:
\begin{equation}\label{eq:forest-count}
\boxed{Q_{\rm successive}^*=L(d+1),\qquad Q_{\rm frozen}^*=(d+1)2^L-1.}
\end{equation}
\Needspace{4\baselineskip}There are $2^{wL(d+1)}$ distinct response laws, and a layer frame can disclose at most $w$ bits. To attain the lower bound, set earlier inputs to the signs already learned, find the signs at the new layer, and query the $d$ address bits by setting the predecessor responses to the corresponding address mask. The frozen converse partitions each layer's experiments by the preceding settings and sign of the target; every complement class of candidate predecessors must be distinguished. Appendix~\ref{core:frozen} proves both limits and the matching nonadaptive construction. It also proves that optimum adaptive acquisition requires $L+1$ batches. The count is exact for this family of networks and this choice of experiments. Learning circuits by querying or injecting values has classical antecedents \cite{angluin}; what is important here is the exact adaptive versus frozen limit for this native interface and the independently specified executable capability.

\phantomsection\label{ins:forest-count}A sign learned at an intermediate layer serves twice. It guides the next experiment and becomes part of the program that will answer future questions. We can follow the cost of this process from the first stimulus to the installation and use of the program. In the two-wire padded native sensor of Theorem~\ref{th:form}, at the minimum $B_0=wL(d+1)$ resident bits, exact recovery also requires $2B_0$ received wires, $B_0$ decoding gates, $B_0$ committed writes and $2B_0-1$ checker gates. A simple construction attains these simultaneous bounds, including direct stimulus traffic. For a sensor that supplies the answer directly, the padded decoding charge is absent. Thus the same number of unknown bits can require different amounts of work to acquire.

\input{parts/forest_physical_v307.tex}
\input{parts/panel_main_v319.tex}
\subsection{The Cost of Using a Learned Network}
\label{sec:service374}The teacher has now been removed. What does it cost to run the forest on a fresh input? Fix the binary gate medium of Theorem~\ref{th:timed}. Each gate has two inputs, one output, duration $t$ and native price $c+a/t$, $a>0,c\ge0$. A public schedule cannot depend on the fresh service input. At deadline $T$ with $m=(1+r)w$ actuators, let $n=wL$ and use $G=n(1+\alpha)$ gates. The minimum count for exact service is $n$, but the minimum work may require more gates. With variable work divided by $anL/T$, the sharp limiting worst-world boundary for $0\le\alpha<1$ is
\begin{equation}\label{eq:service-main}
 f_r(\alpha)=\begin{cases}
 (1-\alpha)^2+4\alpha^2/r,&0\le\alpha\le r/(r+2),\\
 (1+\alpha)^2/(1+r),&\alpha\ge r/(r+2).
 \end{cases}
\end{equation}
The converse covers every admitted acyclic fan-in-two circuit, including alternatives to the original forest. The vertical disjoint-chain world forces many target gates onto ordered paths; if an implementation adds $k$ gates, at least $n-k$ selected targets lie on $w$ ordered paths. Their total time is at most $wT$. Cauchy--Schwarz on that group and the remaining gates gives the first branch and then the total capacity bound. A compiler splits paths into blocks, computes local products in parallel, joins their previously learned ancestors, and fills in the skipped outputs. It attains the boundary on every forest with rational compatible periods or asymptotically rounded schedules. Detailed proofs are in Appendices~\ref{sec:service} and \ref{sec:joint}.

\phantomsection\label{ins:service-cost}For $m=2w$ and $c=0$, using 20\% more gates gives 20\% less variable service work at fixed deadline. This can already be achieved with five-layer blocks: four main slots per block and two auxiliary invocations per width position. The calculation includes the price and duration of each extra gate. With $\lambda=cT/(aL)$, the optimum of the priced boundary is
\begin{equation}\label{eq:joint-service}
 1+\lambda-\frac{r(2-\lambda)_+^2}{4(r+4)}.
\end{equation}
The separate count and work minima are simultaneously approachable precisely for $\lambda\ge2$ in this model. The proof supplies a constructive instance of joint attainment and of its obstruction.

\begin{figure}[!t]
\centering\includegraphics[width=.88\linewidth]{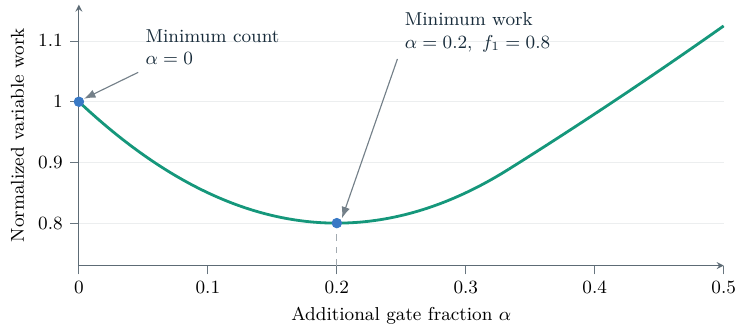}
\caption{The exact limiting service frontier for two actuator pools of width $w$ with $c=0$. The minimum-count design has normalized variable work one. At an additional gate fraction $\alpha=1/5$, variable work is minimized at $4/5$; the two objectives need not share a minimizer. The gate model assigns a work cost to each operation at its allotted duration.}\label{fig:forest}
\end{figure}

How often will the learner use what it has learned? Theorem~\ref{th:lifetime} combines formation and verified installation with the cost of repeated service. For one explicit scaling with unit native formation prices, $H=L(d+1)$ service calls, $a=T/L=1$, $m=2w$, $c=0$, and fixed width, the two leading normalized costs are $C=3+\alpha$ and $W=3+f_1(\alpha)$. Normalization is by $w(d+1)L^2$, so that formation retains a nonvanishing share. The compiler's own costs are subleading under the stated interface. Conversely, how deep a forest can the learner form and use within a given budget? At full instruction and work budgets $C_{\max},W_{\max}$ diverging in bounded positive ratio, the largest supported depth, with the other required budgets sufficient, is
\begin{equation}\label{eq:forest-inverse}
 (1+o(1))\sqrt{\frac{1}{w(d+1)}\max_{0\le z\le1/5}\min\left\{\frac{C_{\max}}{3+z},\frac{W_{\max}}{3+f_1(z)}\right\}}.
\end{equation}
We can now read the same boundary in both directions, as in~\eqref{eq:gamma-governing}. Fix the depth and $\mathcal R$ gives the budgets that suffice. Fix the budgets and~\eqref{eq:forest-inverse} gives the greatest depth the learner can discover and use, a limit on its attainable capabilities $\mathcal K$.

We have seen how the wiring of a network determines the cost of using it. How much of the wiring can we infer from the cost?

Consider $w$ labeled outputs, each the product of a common factor and two inputs, one from each of two banks of size $w$. If each input is used once, there are $(w!)^2$ ways to wire the network. Relabeling the inputs leaves the attainable combinations of work and computation unchanged in a medium with free wiring. It can change the answer at every output. We can know exactly what the best computation costs and still have to discover which computation to perform.

\Needspace{11\baselineskip}
\section{The Evolution of Intelligence}\label{sec:area-evolution}
\subsection{How the Geometry of Knowledge Changes}
Preserving knowledge can be far easier than recovering the same knowledge after it has been lost. The measures in~(\ref{eq:profile-geometry324}) describe how the conditional memory profiles are related to the world. How do these measures change when the learner writes one more symbol? Suppose it selects signal $g_i$ in incoming sector $i$, $i=1,\ldots,b$. For a sign pattern $z\in\{-1,1\}^b$, let $T_z$ be the stochastic transition matrix for that pattern and $L_z(q)=qT_z$ the induced map on conditional memory profiles. The notation $(L_z)_\#$ means moving each mass of a measure from $q$ to $L_z(q)$, without changing its weight. If there are $h$ private writes left before the prescribed tests, the next measures for $f\in\mathcal V_{b(h-1)}$ are
\begin{equation}\label{eq:profile-update324}
 \boxed{\nu'_f=2^{-b}\sum_z\sum_{S\subseteq\{1,\ldots,b\}}
 \left(\prod_{i\in S}z_i\right)(L_z)_\#\nu_{f\prod_{i\in S}g_i}.}
\end{equation}
Equation~\eqref{eq:profile-update324} gives the action of $\Phi$ on the measures in~\eqref{eq:profile-geometry324} for a private write. Expanding the indicator of the pattern $z$ gives the weight that moves from $q$ to $qT_z$ (Appendix~\ref{app:interaction324}). A public observation whose likelihood is $l(X)=a+cg(X)$ changes $\nu_f$ to $\nu_{fl}/\EE l$ on its positive-probability observed branch. The prior measure indexed by $fl$ must be available, which can require one additional interaction order before that observation. Thus a private write moves the profiles, while a public observation changes their relative weights. In both cases we carry forward the public history and the physical charges. Each profile gives rise to at most $2^b$ others per write, hence to at most $2^{bj}$ after $j$ writes. Applying the static panel equivalence at each positive remaining horizon with at most $2M2^{bj}-1$ conditional replica indicators proves Theorem~\ref{th:evolve331}. For each intervening public observation of one sign, reserve one additional interaction order initially, with the likelihood independent of memory given $X$. At the terminal cut the profile distributions agree.

At the next cut we can apply Theorem~\ref{th:commit327} with the new legal observations and future requirements. The world can remain unchanged while the description we must carry forward grows.

\paragraph{The value of carrying knowledge forward.}  Even when every possible profile location is known, the observations needed to reconstruct its relationship to the world can grow rapidly.

\Needspace{6\baselineskip}
\begin{theorem}[Exact reconstruction after successive writes]\label{th:fresh-identification333}
For every $j\ge1$, there is a sequence of $j$ known positive binary writes, starting at a fair independent bit, after which $N=4^j$ distinct conditional memory probabilities are possible. Suppose a calibration trial may read at most two coordinate signs and sample at most $m$ independent memory replicas conditional on the same hidden input; fresh trials use fresh inputs. The exact population laws of these trials determine the price of a specified final write and compensated hold for every source law on the constructed sign family if $m\ge N-1$. For $m<N-1$ there are full-support laws indistinguishable by all such trials, even adaptive ones, with different prices for that same hold. Thus the worst-case number of grouped replicas required for exact price identification is
\begin{equation}\label{eq:replica-sharp333}
\boxed{m^*(j)=4^j-1.}
\end{equation}
In this family a truncation of even degree $m\ge2$ determines an approximation to the price with absolute error at most $2(.08)^{m+2}/[(m+1)(1-.08^2)]$, independently of $j$. The same identification statements hold with known invertible independent read noise for the fixed calibration subtrials.
\end{theorem}
The construction and both bounds are proved in Appendix~\ref{app:reconstruction333}. The prices in the indistinguishable pair can be arbitrarily close as the number of writes grows. The exponential requirement concerns the number of replicas needed for exact identification. Decisions at a fixed margin and the number of trials needed for estimation are separate questions. Equation~(\ref{eq:profile-update324}), by contrast, requires no fresh replicas to propagate an already identified family of measures through these known writes. Carrying a description forward can thus spare the learner exponentially many replicas for exact reconstruction. Preservation itself costs memory, computation and work. How much does it matter whether the learner can revise an earlier record?

\input{parts/temporal_memory_v335.tex}

\subsection{The Price of Retaining a Useful Relationship}
Knowledge can reduce the total cost of future acquisition when its relationships remain valid and executable and its formation and preservation cost less than repeated discovery. To separate these effects exactly, consider a family of $N=2^k$ addressed ports with one live port per round. Its fresh payload must be delivered exactly. A native probe costs one. The initial live address is uniform. Between rounds the live address redraws uniformly within a dyadic block of random size $R_i$ containing its previous address. The redraw sizes are hidden. A retained selector has $M=2^b$ possible states, with installation debit $F(M)$ and per-round preservation and access debit $H(M)$, $0\le b\le k$. Every surviving source-dependent influence is charged against that state capacity. Payload delivery costs $d$ per round.

At any fixed size the exact optimum for $T$ rounds is
\begin{equation}\label{eq:selector-main}
 \boxed{\begin{aligned}
 C_M={}&F(M)+(T-1)H(M)+dT+\frac{N+1}{2}\\
 &+\frac12\sum_{i=2}^T\left(1+\EE\max\{N/M,R_i\}\right).
 \end{aligned}}
\end{equation}
Optimize over the dyadic sizes $M$. Theorem~\ref{thm:port} proves the finite law against arbitrary encodings and adaptive transient computation. Until a hit, all responses are identical; each retained state supplies an all-silent search list. The union of the first $\ell$ probes in all lists contains at most $M\ell$ ports. The actual renewal block supplies the second restriction, of at most $\ell/R_i$ success probability. A selector retaining the prefix of the previous address, searching its block and then successively larger sibling blocks, attains both restrictions simultaneously without observing the renewal sizes. This construction shows why fresh information and retained information cannot simply be added as independent contributions: one law determines which retained relationships survive, another which physical interactions can recover the new payload.

Let $N=T=q$ grow dyadically. Assume the mean renewal size scales as $q^\kappa$, installation as $M^\rho$, and preservation as $M^\eta$ for $M>1$, with $0\le\kappa\le1$, $\rho\ge1$ and $\eta\ge0$. The null selector is free. Proposition~\ref{prop:port-scaling} gives the sharp exponent
\begin{equation}\label{eq:amplification}
\boxed{C^*(q)\asymp q^g,\qquad g=\max\left\{1+\kappa,\frac{2\rho}{1+\rho},1+\frac{\eta}{1+\eta}\right\}.}
\end{equation}
\phantomsection\label{ins:renewal}The proof of this lifetime amplification law balances $q^2/M$, $M^\rho$, $qM^\eta$ and $q^{1+\kappa}$. With inexpensive persistent knowledge the cost is linear, while bounded retention forces quadratic cost. At a given expected budget $B$ the corresponding capability indices are of orders $B$ and $\sqrt B$. When mean renewal size grows linearly, even unrestricted retention does not improve the quadratic exponent.  The count includes the operations for initial discovery, construction, preservation and use. Charging for addressing or word operations can introduce logarithmic factors.

\begin{figure}[!t]
\centering\includegraphics[width=.89\linewidth]{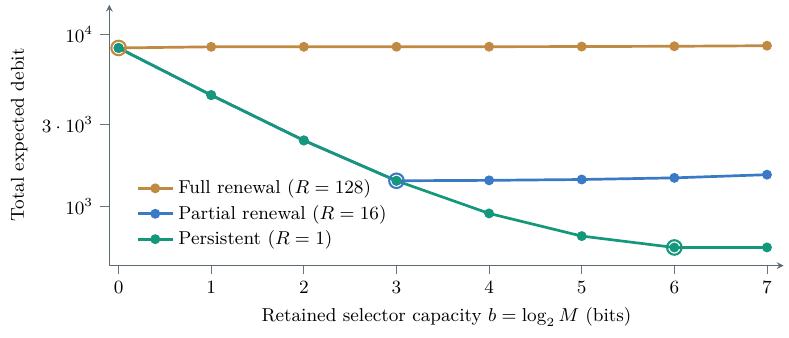}
\caption{Exact total expected debit from (\ref{eq:selector-main}) for $N=T=128$, unit delivery debit, and a selector with $F(M)=M$, $H(M)=1$ for $M>1$, $F(1)=H(1)=0$. Each inter-round renewal scale is fixed at $R=1$, $16$ or $128$ in the respective world. Points are the allowed dyadic state counts, and connecting lines guide the eye. The circles mark the minimum in each world. In the persistent case the debit is $574$ at $M=64$ and $574.5$ at $M=128$. Formation and maintenance of the selector are included. No energy conversion is implied.}\label{fig:lifetime-geometry}
\end{figure}

\phantomsection\label{ins:lifetime}Figure~\ref{fig:lifetime-geometry} illustrates why the life of a relationship matters as much as the resources available to remember it. When the address persists, storing it eliminates almost all further searching. When its low-order address bits are refreshed, remembering those bits cannot improve subsequent access. A sufficiently large selector in the intermediate world therefore ceases to be worth forming. These are different physical geometries of learning, all governed by the same lifetime law. More memory is not invariably more useful: an expensive record of rapidly renewed relationships may be worse than reacquiring them when needed.

\paragraph{The value of a surviving calibration.}
In the simple calibration example, let $q$ independent offsets persist over $H$ episodes and let $k$ fresh targets per offset be acquired per episode. A complete calibration cycle reveals one offset at debit $p$; ordinary contacts reveal the masked targets at unit debit. In the exact independent-offset checkpoint interface, retaining $r\le q$ offset bits in addition to all learned target bits permits the exact acquisition bill
\[
Hqk+p\{q+(H-1)(q-r)\}.
\]
The first episode requires $q$ independent calibrations. Conditioned on previous exact target records, each later checkpoint of $r$ bits leaves at least $q-r$ bits of offset uncertainty; exact recovery must resolve that uncertainty through calibrated contacts. Retaining a fixed $r$ offsets and recalibrating the others meets the bound, provided the only source-dependent state surviving each cut is the stipulated record. At the final cut, in supplied reversible contacts with all target and retained offset bits represented in blank thermal memory, the ideal net formation work is $(Hqk+r)k_BT\ln2$. Physical control and operation at finite speed carry separate costs. What must we learn from an instrument before replacing it destroys the opportunity to do so?

\input{parts/irreversible_main_v308.tex}
\input{parts/future_main_v319.tex}
\subsection{When Intelligence Changes the Limits}\label{sec:limits-transform332}\phantomsection\label{ins:limits-change}
\input{parts/limits.tex}

\Needspace{4\baselineskip}\phantomsection\label{ins:capability-inverse}What can a learner do with the resources it saves?

\phantomsection\label{ins:brain}An important scientific objective is to construct intelligence exceeding today's capabilities at the same total resources. Nature makes this objective especially compelling. The human brain supports perception, learning, reasoning and creative activity on roughly $20$ W of metabolic power \cite{balasubramanian2021brain}. A published training accounting for Llama~3.1 uses $30.84$ million H100 GPU-hours for its 405-billion-parameter model \cite{metallama31modelcard}. At nominal $700$ W per GPU this corresponds to approximately $7.8\times10^{13}$ J, the energy that would sustain a $20$ W load for about $1.2\times10^5$ years. Meanwhile, in the ideal quasistatic writing medium, writing an already known 16-bit record of that parameter count at 300 K has scale $1.9\times10^{-8}$ J. The nominal training and ideal writing energies differ by nearly 22 orders of magnitude. A comparison of efficiency would require a common capability and a common accounting of the work needed to attain it.

The brain establishes that rich and continually developing capabilities are compatible with modest sustained power; the writing scale isolates one physical component of forming a representation. The cost of discovering, constructing, maintaining and exercising the required relationships remains to be determined. This is why constructive attainment is central: it converts a lower bound into a target that a learner can approach, in the native settings of Theorems~\ref{th:power319} and \ref{th:physical-plans308} and the unknown-network constructions. Given a complete resource budget, what can a learner achieve, and which changes in the means of learning would enlarge that capability? The preceding constructions answer these questions for specific tasks and physical systems. Determining the minimum resources needed to match the capabilities of today's leading language models remains an open problem.

\section{Attainment, Evidence, and the Scope of the Theory}
\input{parts/diffuse_v304.tex}
\subsection{From a Predicted Limit to a Working Learner}\label{sec:measurements}

How much can we predict about a language model without specifying its architecture? We begin by measuring what the model can already do.

\input{parts/late_budget_main.tex}

\input{parts/preparation.tex}

\input{parts/ask.tex}

\paragraph{How much work does it take to write an answer?}\phantomsection\label{ins:empirical}
Two observations can carry the same mutual information about a fair sign and predict it equally well. Must it then cost the same physical work to write an answer of prescribed accuracy?

\begin{figure}[!t]
\centering\input{parts/neural_figure.tex}
\caption{Predicting the work of writing an answer. Each point compares two observations derived from the same model on the same task. Both axes give the difference in ideal work in units of $10^{-3} k_BT$. The dashed line marks agreement. Intervals account for all nine comparisons. The diamond marks the one case that missed the prescribed tolerances.}\label{fig:r45-evidence}
\end{figure}

For the sign $Y$ and observation $Z$, let $m=\EE[Y\mid Z]$. We wish to write a sign $U$ with $\EE[YU]=b$, so the answer is correct with probability $(1+b)/2$. With $Z$ available and a fair bit as the initial record, the ideal conditional write of Section~\ref{sec:physical-work330} requires
\[
 \frac{W^*(b)}{k_BT}=\sup_{u\geq 0}\{ub-\EE\ln\cosh(um)\},\qquad 0\leq b\leq\EE|m|.
\]
Write $M_j=\EE[m^j]$. For $M_2>0$, as $b$ tends to zero (\hyperref[app:writegap]{Appendix~\ref*{app:commit327}}),
\[
 \frac{W^*(b)}{k_BT}=\frac{b^2}{2M_2}+\frac{M_4 b^4}{12M_2^4}+O(b^6).
\]
Two observations with the same $M_2$ can thus appear equally costly at low correlation. The fourth moment enters as we ask for greater accuracy. Near $\EE|m|$, even a small error in calibration can place the requested accuracy beyond reach.

We formed two observations from each score of Qwen2.5 (1.5B and 7B) and SmolLM2 (1.7B). Separate samples served to design the observations, forecast the difference in ideal work and evaluate it. In the first study six of nine forecasts met the accuracy criterion and two pairs met all criteria. For \href{https://huggingface.co/collections/HuggingFaceTB/smollm2}{SmolLM2} on \href{https://doi.org/10.18653/v1/N19-1300}{BoolQ} the target exceeded the attainable correlation on the test sample.

With three fresh tasks we allowed a larger margin for uncertainty in the attainable correlation. We matched the two observations in mutual information, curvature at the origin and maximum correlation within prescribed tolerances. Eight of nine comparisons met all criteria (Fig.~\ref{fig:r45-evidence}). For SmolLM2 on SNLI the predicted difference was $0.0195\,k_BT$ and the measured score distributions gave $0.0021\,k_BT$. The quadratic approximation alone gave $0.0025\,k_BT$. In the other eight cases the distribution revealed a price that all three summaries left undetermined.

\Needspace{6\baselineskip}
\paragraph{Do fewer observations mean less computation?}
More observations can make a calculation easier \cite{eamazAbundanceIntro}. In one-bit sensing, sufficiently many measurements can reduce recovery to solving linear inequalities, even when the original formulation imposes costly matrix constraints~\cite{eamazPhase,eamazAccelerated}. In a random model of noisy parity fitting, further readings of the same source can make exact optimization tractable with high probability while leaving the objective and feasible set unchanged~\cite{soltanalianExactAbundance}.

What does reusing a discovery save? We counted the queries needed to learn parities of selected bits in features from fixed language models. A learner that reused the shared structure answered all 4,608 tasks exactly in 72 worlds. It used 33,750 queries, compared with 323,160 for solving the tasks afresh. In 2,772 tasks it needed no new labels. The learner attained the conditional lower bound in all 36 worlds with a known family. Discovering the family in the remaining worlds cost 126 additional queries in total.

\hyperref[app:controls372]{Appendix~\ref*{app:commit327}} examines how choosing a measurement can save memory and when fitting a relationship improves prediction.

\subsection{Connections with Communication and Learning}\label{sec:learning-scales}
The form of a fundamental limit depends on the causal geometry in which intelligence operates. By specializing the geometry in~\eqref{eq:native-specification}--\eqref{eq:gamma-governing}, we recover the classical limits of communication and obtain scaling laws of learning whose exponents can themselves change as knowledge accumulates.

Consider a finite memoryless channel $W$. Given an input word, what must a learner remember to reproduce the channel's response law at any one address chosen later? For each input symbol $x$, the only admissible law in~\eqref{eq:plan-rate308} is the channel row $W_x$. With $\mathcal C_x=\{W_x\}$, the plan radius becomes
\[
 R=\min_Q\max_x D_2(W_x\Vert Q)=\max_P I_P(X;Y)=C(W).
\]
By the channel coding theorem, $C(W)$ is the supremum of reliable rates in bits per use~\cite{shannon,cover}. By~\eqref{eq:plan-rate308}, it is also the asymptotic minimum memory in bits per symbol. For the ideal conditional writer of Theorem~\ref{th:plan-work308}, the least worst-case mean work per symbol is $k_BT\ln 2\,C(W)$.

Now admit every reconstruction law with expected distortion at most $D$ per symbol. For words of type $P$, the radius per symbol tends to the rate--distortion function $R_P(D)$. Appendix~\ref{app:communication350} gives the finite-block bounds and combines source and channel coding to obtain the separation boundary~\cite{shannonfidelity,cover}.

In learning, a message can change how the next message is obtained. The signs in one layer of the forest tell us how to measure the next. Equation~\eqref{eq:forest-inverse} gives the greatest depth attainable within a budget. For a given training budget, the boundary of $\mathcal K$ in~\eqref{eq:gamma-governing} gives the least attainable prediction loss. We determine it first for passive observations and then for observations the learner can direct.

\input{parts/scaling_main.tex}

\Needspace{6\baselineskip}What, then, does one part of the universe gain by acquiring a representation of another? The sign of the sensor tells us nothing about the next target. It tells us how to read the instrument. In the ranked table, the first answers leave the later ones just as uncertain as before. They tell us where to look. In the same world, with the same instruments, that freedom can change the exponent of the learning curve.

Each act of learning can change the geometry that governs the next. Which worlds permit the successive discovery of ever leaner representations? How closely can intelligence approach its fundamental limits while discovering the means of attaining them?

The power of intelligence lies in the persistent relationships of reality that it can faithfully reproduce, and in the new consequences those relationships make accessible.

\setlength{\abovedisplayskip}{11pt plus 3pt minus 6pt}
\setlength{\belowdisplayskip}{11pt plus 3pt minus 6pt}
\linespread{1}\selectfont
\setlength{\parskip}{0.2em}
\section*{Acknowledgements}
In the course of developing these ideas, I have found general-purpose large language models to be close and valuable intellectual companions. They have helped me explore possible lines of proof and prepare the manuscript. The core ideas on which the theory rests are my own.

\FloatBarrier
\Needspace{4\baselineskip}
\pdfbookmark[1]{References}{cgi-references}

\clearpage
\makeatletter
\typeout{CGIcounts:\arabic{theorem},\arabic{equation},\arabic{figure},\arabic{table},\number\Hy@linkcounter}
\makeatother
\end{document}

%% file: parts/insight_map_v340.tex
\clearpage
\refstepcounter{table}\label{tab:principal}
\begingroup
\newcommand{\CGIat}[1]{\hyperref[#1]{\pageref*{#1}}}
\newcommand{\CGIpage}[1]{\ifcsname r@#1\endcsname\hyperlink{page.\getpagerefnumber{#1}}{\pageref*{#1}}\else\pageref*{#1}\fi}
\fontsize{10.5}{12.0}\selectfont
\renewcommand{\arraystretch}{1.00}
\noindent\begin{tabularx}{\linewidth}{@{}>{\raggedleft\arraybackslash}p{1.36em}@{\hspace{.62em}}>{\raggedright\arraybackslash}X@{\hspace{.56em}}>{\raggedleft\arraybackslash}p{4.75em}@{}}
\multicolumn{2}{@{}l}{\large\bfseries Insights That Emerge} & \textbf{See p.}\\[10pt]
\multicolumn{3}{@{}l}{\bfseries I. The Nature of Intelligence}\\\addlinespace[2.4pt]
1. & Intelligence is governed by fundamental limits arising from\newline the causal structure of reality and the physical means available to it. & \mbox{\CGIat{eq:native-specification}\ifnum\getpagerefnumber{eq:native-specification}=\getpagerefnumber{eq:gamma-governing}\relax\else--\CGIat{eq:gamma-governing}\fi}\\\addlinespace[2.0pt]
2. & The fundamental requirements of intelligence depend on the structure\newline of what must be learned, not merely on its information content. & \mbox{\CGIat{eq:native-specification}\ifnum\getpagerefnumber{eq:native-specification}=\getpagerefnumber{eq:gamma-governing}\relax\else--\CGIat{eq:gamma-governing}\fi,~\CGIat{ins:memory-gap}}\\\addlinespace[2.0pt]
3. & Fundamental limits can be determined before choosing a learner architecture,\newline but not every architecture can attain them. & \mbox{\CGIat{eq:gamma-governing},~\CGIat{sec:arch-converse}}\\\addlinespace[2.0pt]
4. & A simple yes-or-no question asked later can require remembering\newline arbitrarily many earlier observations. & \mbox{\CGIat{ins:irreducible}}\\\addlinespace[2.0pt]
5. & Even an infinite amount of data can leave a relationship hidden. & \mbox{\CGIat{ins:infinite-data}}\\\addlinespace[2.0pt]
\addlinespace[7.5pt]
\multicolumn{3}{@{}l}{\bfseries II. The Power of Knowledge}\\\addlinespace[2.4pt]
6. & The value of knowledge lies in what it enables intelligence to do\newline and what it enables intelligence to learn next. & \mbox{\CGIat{ins:calibration}\ifnum\getpagerefnumber{ins:calibration}=\getpagerefnumber{ins:replica}\relax\else--\CGIat{ins:replica}\fi,~\CGIat{ins:renewal}}\\\addlinespace[2.0pt]
7. & Observations with equal information about the source can require\newline exponentially different amounts of memory for prediction. & \mbox{\CGIat{ins:memory-gap}}\\\addlinespace[2.0pt]
8. & Preparing for many futures can require knowledge that no single future needs. & \mbox{\CGIat{th:fields327}}\\\addlinespace[2.0pt]
9. & Knowledge that predicts nothing today can make tomorrow's observations informative. & \mbox{\CGIat{ins:calibration}}\\\addlinespace[2.0pt]
\addlinespace[7.5pt]
\multicolumn{3}{@{}l}{\bfseries III. The Fundamental Requirements of Intelligence}\\\addlinespace[2.4pt]
10. & Even an unrelated future learning task can increase the cost of learning today. & \mbox{\CGIat{th:reserve319}}\\\addlinespace[2.0pt]
11. & Using more of the available evidence can reduce the total physical work\newline needed to form a record at a given accuracy. & \mbox{\CGIat{wa-frontier}}\\\addlinespace[2.0pt]
12. & The minimum amounts of memory, computation and physical work\newline for the same task need not be attainable together. & \mbox{\CGIat{wa-frontier}\ifnum\getpagerefnumber{wa-frontier}=\getpagerefnumber{fig:forest}\relax\else--\CGIat{fig:forest}\fi}\\\addlinespace[2.0pt]
13. & When evidence becomes available can determine the minimum physical work of learning. & \mbox{\CGIat{ins:five-windows}\ifnum\getpagerefnumber{ins:five-windows}=\getpagerefnumber{sec:construction307}\relax\else--\CGIpage{sec:construction307}\fi}\\\addlinespace[2.0pt]
14. & A learner can preserve an earlier observation in its choice of where to measure next. & \mbox{\CGIat{ins:experiment-writes}}\\\addlinespace[2.0pt]
\addlinespace[7.5pt]
\multicolumn{3}{@{}l}{\bfseries IV. The Construction and Attainment of Intelligence}\\\addlinespace[2.4pt]
15. & A single learner can approach minimum memory and physical work\newline while achieving the optimal computational growth rate. & \mbox{\CGIat{eq:physical-plans308}}\\\addlinespace[2.0pt]
16. & Recursive intelligence can attain fundamental learning limits\newline by using each discovery to enable the next. & \mbox{\CGIat{th:general-attainment},~\CGIat{th:forest-physical307}\ifnum\getpagerefnumber{th:forest-physical307}=\getpagerefnumber{th:panel319}\relax\else--\CGIpage{th:panel319}\fi}\\\addlinespace[2.0pt]
17. & A learner can approach minimum physical work even when it must\newline discover the unknown structure of what it learns. & \mbox{\CGIat{th:forest-physical307}\ifnum\getpagerefnumber{th:forest-physical307}=\getpagerefnumber{th:panel319}\relax\else--\CGIpage{th:panel319}\fi}\\\addlinespace[2.0pt]
18. & Some language models cannot reliably recover evidence buried in their input,\newline however long they continue generating text. & \mbox{\CGIat{th:diffuse-ar}}\\\addlinespace[2.0pt]
\addlinespace[7.5pt]
\multicolumn{3}{@{}l}{\bfseries V. The Evolution of Intelligence}\\\addlinespace[2.4pt]
19. & Acquired knowledge can change the fundamental limits of learning\newline without changing the world being learned. & \mbox{\CGIat{ins:limits-change},~\CGIat{ins:guidance}}\\\addlinespace[2.0pt]
20. & Two learners with identical learning costs can face\newline different remaining costs after receiving the same evidence. & \mbox{\CGIat{ins:successor374},~\CGIat{ins:parities374}}\\\addlinespace[2.0pt]
21. & Retaining knowledge can turn quadratic learning costs into linear ones,\newline even after paying to acquire and preserve it. & \mbox{\CGIat{ins:renewal}\ifnum\getpagerefnumber{ins:renewal}=\getpagerefnumber{fig:lifetime-geometry}\relax\else--\CGIat{fig:lifetime-geometry}\fi}\\\addlinespace[2.0pt]
22. & Learning in stages can replace exponentially many\newline preplanned experiments with linearly many. & \mbox{\CGIat{eq:forest-count}\ifnum\getpagerefnumber{eq:forest-count}=\getpagerefnumber{ins:forest-count}\relax\else--\CGIat{ins:forest-count}\fi}\\\addlinespace[2.0pt]
23. & Using acquired knowledge to guide observations can change the scaling laws of learning. & \mbox{\CGIat{ins:guidance}}\\\addlinespace[2.0pt]
24. & Intelligence can change the laws governing its own development. & \mbox{\CGIat{ins:limits-change}}\\\addlinespace[2.0pt]
\end{tabularx}\par
\endgroup
\clearpage

%% file: parts/prh.tex
The Platonic Representation Hypothesis proposes that models trained independently converge toward a common statistical representation of reality~\cite{huh2024platonic}. Under suitable conditions, joint-embedding predictive architectures learn representations that agree up to an orthogonal transformation across modalities~\cite{balestriero2026jepa}. What can such agreement tell us about the world? Two observers may both retain the first of two independent fair signs and be equally unable to recover the second. Conversely, one may retain both signs and the other the first sign and their product. Each can recover either sign exactly (Appendix~\ref{app:convergence340}). Which relationships must each observer learn? What will it cost to discover them with the instruments available?

%% file: parts/convergence_main_v340.tex
\paragraph{What it means for independent intelligences to recover the same law.}
Suppose a change in the world leaves the joint law of all readings along an observer's path unchanged. Could it change the law of a common test? If so, the observer cannot recover that law uniformly over worlds from this path. In a linear experiment we can calculate the chance of success even when the instruments of different observers have different resolutions. Consider a persistent unknown vector $\theta\in\mathbb R^d$. A common service action $q$ returns $q^\top\theta$ plus fresh standard Gaussian noise. Let $\mathcal Q$ be a finite family of legal action words, including all allowed stopping prefixes, with legality determined by the public action history. Let $\Phi_{\rm N}$ denote the standard normal distribution function, $h\in\mathbb R^d$ a difference of world vectors, and $s\ge0$ a scalar argument. Define
\[
 \mathcal D(h)=\max_{w\in\mathcal Q}\left(\sum_{q\in w}(q^\top h)^2\right)^{1/2},\qquad g(s)=2\Phi_{\rm N}(s/2)-1.
\]
Here $\mathcal D$ is a seminorm on differences between worlds. For probability laws $P,Q$, total variation is $\TV(P,Q)=\sup_E|P(E)-Q(E)|$, where $E$ ranges over measurable events; on a finite alphabet it equals $\frac12\sum_x|P(x)-Q(x)|$. The greatest total variation distance between the full service transcripts of worlds $\theta$ and $\theta+h$, over all admitted feedback tests, is $g(\mathcal D(h))$. A maximizing fixed word achieves it; Appendix~\ref{app:convergence340} proves that feedback cannot improve this separation in the declared Gaussian interface.

An observer may acquire the law using different rows $a$ of its own instrument, with observations $a^\top\theta+Z$ and independent standard Gaussian $Z$. Let $\mathcal P_i$ be its finite set of legal acquisition paths, including any required physical navigation, return and hard budget constraints; each can be executed open loop. Write $J_v=\sum_{a\in v}aa^\top$ for the information matrix of path $v$, $J_v^+$ for its Moore--Penrose inverse, and $G\sim N(0,I_d)$ for a standard Gaussian vector in $d$ dimensions. For $s>0$, define
\[
 F_i(s)=\max_{v\in\mathcal P_i:\,\ker J_v\subseteq\ker \mathcal D}
 \Pr\{\mathcal D((J_v^+)^{1/2}G)\le s\},\quad G\sim N(0,I_d),
\]
with maximum zero when the set is empty. For independent private observations and coins across observers conditional on $\theta$, without record exchange, and reports required to be single-world models, the optimal worst-world probability that all their common service laws are within total variation $\delta\in(0,1)$ of the truth is
\begin{equation}\label{eq:gaussian-convergence-304}
 \boxed{\prod_i F_i(g^{-1}(\delta)).}
\end{equation}
When qualifying paths exist, a fixed maximizing path and least squares attain each factor at every world. If any observer lacks such a path, the worst-world joint optimum is zero. The converse, including adaptive acquisition, is proved in Appendix~\ref{app:convergence340}. The absence of an adaptive advantage in this calibrated linear Gaussian acquisition problem is consistent with the classical Gaussian information results of Kadane, Wasilkowski and Wo\'zniakowski \cite{kadane1988cgi}. Thus along growing sequences, simultaneous faithful convergence requires and is achieved by $\sum_i(1-F_i(g^{-1}(\delta)))\to0$. No identity of private geometries is required. A common causal law can be learned by different means, and an unobservable nuisance direction matters only when the service tests see it. Equation~\eqref{eq:gaussian-convergence-304} gives the greatest probability, in the worst case over worlds, that all observers meet the prescribed fidelity using their permitted acquisition paths. Computation and physical work require separate accounting. Each~observer here reports the service law of a single fitted world. If an observer may report a mixture of the service laws of several worlds, the optimum requires a separate analysis.

%% file: parts/common_geometry_v340.tex
\subsection{Learning Before the Question is Known}\label{sec:joint-decisions324}
Two observers study the same world. For every question we can pose, each can select an experiment that answers it equally well. Does this make them interchangeable? Change the order of events~\cite{soltanalianFiniteIntelligence}. Tell them which questions may arise, let each acquire a record, and only then reveal the question. What must survive in the record depends on what the questions have in common.

\begin{figure}[!t]
\centering\includegraphics[width=.94\linewidth]{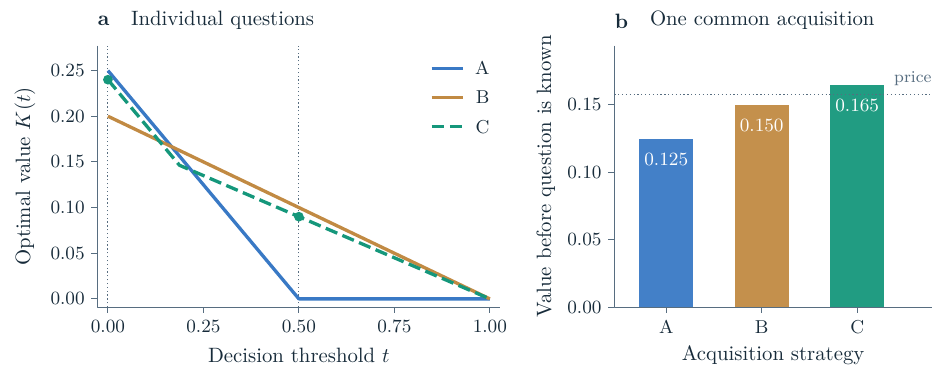}
\caption{Only one question will be asked. If its threshold is announced first (left), experiment C never improves on the better of A and B. If the experiment must be chosen before one of the two marked thresholds is announced (right), C is worth $0.165$ and the best alternative $0.150$. Values are exact for the posterior laws in the text.}\label{fig:joint-decisions324}
\end{figure}

Even a world with two possibilities exhibits this effect. Let $W$ be a fair sign. An admissible acquisition strategy $\pi$ induces a finite experiment ending in a record $H$; any source-dependent information available at the decision, including a remembered strategy choice, is included in $H$. Write $M_\pi=\EE[W\mid H]$. If the eventual choice is whether to accept the payoff $W-t$ or to receive zero, the value of this knowledge is the curve
\[
 K_\pi(t)=\EE(M_\pi-t)_+,\qquad -1\le t\le1.
\]
Here $(x)_+=\max(x,0)$. For one experiment the curve determines the law of its posterior mean, since its right derivative is $-\PP(M_\pi>t)$. For a menu $\mathcal A$ of admissible strategies, suppose the learner knows the distribution $\mu$ of a threshold $T\in[-1,1]$ before acquisition. The threshold is drawn independently of the world and the record and revealed only after acquisition. The attainable value is
\begin{equation}\label{eq:joint-curves324}
 V_{\mathcal A}(\mu)=\max_{\pi\in\mathcal A}\int_{-1}^{1}K_\pi(t)\,\mu(dt).
\end{equation}
In general this is smaller than the integral of the pointwise maximum. The latter would allow a different acquisition for each realized question.

Three genuine experiments illustrate the difference. Their posterior means and masses are shown below. Each entry in a $\pm$ column is the mass of \emph{each} sign. The means are zero, so each law $P$ is realized by the conditional record law $(1+wm)P(dm)$ in world $W=w$.
\begin{center}\small
\begin{tabular}{@{}lrrrrrr@{}}\toprule
Experiment & $0$ & $\pm3/16$ & $\pm1/2$ & $\pm1$ & $K(0)$ & $K(1/2)$\\\midrule
A & 0 & 0 & .50 & 0 & .25 & 0\\
B & .60 & 0 & 0 & .20 & .20 & .10\\
C & 0 & .32 & 0 & .18 & .24 & .09\\\bottomrule
\end{tabular}
\end{center}
The menus $\{A,B\}$ and $\{A,B,C\}$ have identical optimized values at every individual threshold: $K_C(t)\le\max(K_A(t),K_B(t))$. Yet when $0$ and $1/2$ are equally likely, the best common acquisition value rises from $.150$ to $.165$. If acquiring any one record costs $.1575$ and declining costs nothing, the observer declines with $\{A,B\}$ and buys $C$ with $\{A,B,C\}$. Figure~\ref{fig:joint-decisions324} shows why the additional experiment is invisible to every individual binary decision and strictly improves a decision about joint future use. Appendix~\ref{app:decision-geometry324} shows that the very same example survives separately optimized statistical, computational, neural and priced physical-response sweeps. Each test taken separately misses the advantage of preparing for several questions at once.

\paragraph{How much can a family of tests miss?} Let the world have $d\ge2$ possible states, a common prior, and finite menus of finite acquisition experiments. After observing the record, a decision maker has a posterior probability vector $P$. A finite task is a set $U$ of action utility vectors $u\in\mathbb R^d$. The best conditional utility is $g_U(P)=\max_{u\in U}P^\top u$. Let $D$ be the supremum of absolute differences of optimized expected utility between two acquisition menus over all allowed finite tasks, and $D_r$ the same supremum restricted to at most $r$ actions. Write $R_r(E,U)$ for the minimum loss, in a fixed experiment $E$, when its record must be compressed into one of $r$ messages before responding:
\[
 R_r(E,U)=\EE g_U(P)-\max_{\substack{S\subseteq U\\1\le |S|\le r}}\EE g_S(P).
\]
Sending the index of the best available action attains the second term. Randomization cannot improve it. The task is known to the compressor in this definition; the acquisition menus in the comparison are fixed before a task is selected.

\begin{theorem}[Decision complexity and hidden capability]\label{th:decision-compress324}
For a class of tasks closed under nonempty subsets and giving finite discrepancies, over a class of acquisition menus containing singleton experiments and the menus of their deterministic $r$-message compressions, the largest discrepancy invisible to all tasks with at most $r$ actions equals the worst loss from compressing one experiment to $r$ messages:
\begin{equation}\label{eq:decision-identity324}
 \boxed{\sup(D-D_r)=\sup_{D_r=0}D=\sup_{E,U}R_r(E,U).}
\end{equation}
For a fair binary world $W\in\{-1,+1\}$, let $m$ be the value of the posterior mean $M_\pi=\EE[W\mid H]$ for the record at hand. If action $j$ pays $u_j^+$ in world $+1$ and $u_j^-$ in world $-1$, its posterior expected utility~is
\[
 \frac{1+m}{2}\,u_j^++\frac{1-m}{2}\,u_j^-=a_j+b_jm,
 \qquad a_j=\frac{u_j^++u_j^-}{2},\quad b_j=\frac{u_j^+-u_j^-}{2}.
\] Consider the subset-closed class of finite tasks with $\max_j b_j-\min_j b_j\le1$. For comparison this is equivalent to bounding the total slope increase of the optimal payoff by one: retaining one action for each open affine piece preserves its envelope and its attainable compression values, since every compressed message has a mean posterior in the same interval. Denote the common worst-case value in (\ref{eq:decision-identity324}) by $\Delta_r$. For $r\ge2$,
\begin{equation}\label{eq:sharp427324}
 \max_{n>r}\frac{n-r}{n(n-1)^2}\le\Delta_r\le\frac{4}{27(r-1)^2},
 \qquad \boxed{\lim_{r\to\infty}r^2\Delta_r=\frac4{27}.}
\end{equation}
For $d$ states and all finite menus with utilities in $[-1,1]$, at a uniform prior,
\begin{equation}\label{eq:decision-dimension324}
 \boxed{\Delta_r=\Theta_d\big(r^{-2/(d-1)}\big).}
\end{equation}
Here $\Theta_d$ means that, for all sufficiently large $r$, the ratio of $\Delta_r$ to $r^{-2/(d-1)}$ lies between two positive constants depending only on $d$. The upper order holds for any prior; the lower order holds at every fixed interior prior, with prior-dependent constants. The upper inequality in (\ref{eq:decision-identity324}) does not require the menus to admit compression.
\end{theorem}
\begin{proof}[Proof of the identity]
Take a task favoring the first system and its winning experiment $E$. Restrict that task to the best subset of at most $r$ actions for $E$. The first optimum decreases by at most $R_r(E,U)$; the second cannot increase. This bounds the difference between unrestricted and restricted comparisons. Conversely, compare $\{E\}$ with the fixed menu of all deterministic $r$-message compressions of its record. Every $r$-action task has a compression that preserves its optimum exactly, and no compression can improve on $E$. For the original task the second menu attains precisely the best subset value. Taking suprema proves (\ref{eq:decision-identity324}). The sharp asymptotics are proved in Appendix~\ref{app:decision-geometry324}.
\end{proof}

In a binary world the optimal payoff for finitely many actions is an affine function plus a nonnegative sum of $(m-t)_+$ terms, one at each slope change \cite[\S\S~2.3--2.4]{reidwilliamson324}. Consequently (\ref{eq:joint-curves324}) for all finite threshold laws characterizes all terminal decision values. The retained geometry is the downward closure of the convex hull of attainable curves. It can be constructed from a finite legal experiment by conditioning on each observed branch, combining feasible successor curves and retaining the accompanying costs. Blackwell compared fixed experiments by decision problems, including restrictions on the number of actions \cite{blackwell1953cgi}. Here the observer chooses an experiment from a menu before learning the task. The approximation orders have antecedents in convex approximation and channel quantization \cite{rote324,kartowskytal324}. The identity quantifies the loss that restricted decision tests can miss when comparing menus.

The implication is quantitative. A collection of tests may overlook a capability even when the optimal values agree exactly on every test in that collection. The worst hidden difference decreases quadratically with the number of admissible actions in a binary world, but much more slowly in high-dimensional worlds. A test of intelligence should specify the possible questions and when the learner will know which one it must answer. When observations, physical permissions or tasks can change during acquisition, the state of the continuation must also survive; a terminal utility description alone cannot determine it.

\input{parts/commitment_main_v327.tex}

\subsection{How Much of Reality Must a Replica Represent?}\label{sec:interaction324}
The preceding construction identifies the consequences to preserve. Can we determine which relationships in the world are needed to predict their cost? The answer can depend on the physics of the consequence, even with an unchanged observation library.

Let $X$ be a persistent finite world, and $\mathcal G$ a library of binary signals $g(X)\in\{-1,1\}$ including the constant $1$. Let $\mathcal V_j$ be the real span of products of at most $j$ such signals. These products describe correlations of increasing order; dependencies in the library are allowed. Consider a memory with $b\ge2$ states. During each of $h\ge1$ writes a designer may choose a signal separately for each incoming state, and the new state is drawn from a strictly positive stochastic row depending on that signal. A realized path reads only one signal per write. The conditional law of the record, however, is a mixture over all its possible paths. Nonlinear physical responses can therefore depend on relationships between paths that are never traversed together.

\begin{theorem}[Interaction order of a conditional response]\label{th:interaction324}
Consider $h$ writes with incoming widths $b_{t-1}\ge2$, a known positive independent initial record, and freely adjustable positive stochastic rows with one selectable library signal per row. Let a prescribed test report the expected value of a continuous function $F$ of a scalar contrast of the terminal conditional law. Assume the rows can realize the freely variable interior affine-contrast families used in Appendix~\ref{app:interaction324}. Let $D$ be the degree of $F$ on the reachable open contrast interval, with $D=\infty$ for nonpolynomial $F$. Agreement on all such tests is equivalent to agreement of expectations on $\mathcal V_{S_D}$, where
\begin{equation}\label{eq:interaction-order324}
 \boxed{S_D=\sum_{t=1}^{h}\min(D,b_{t-1}).}
\end{equation}
A constant response has $S_0=0$. The order applies to the complete panel. An individual test may require less.
\end{theorem}

The interaction-order law follows from counting paths. A terminal probability sums over possible paths. A product of $D$ such probabilities can combine $D$ paths, exposing at most $\min(D,b_{t-1})$ different signals at stage $t$. For a nonpolynomial physical response all rows may interact. The converse is important: by varying the rows, the tests can expose \emph{every} product of the indicated order. The proof constructs those variations explicitly.

For an example with $n$ coordinate signals on the full sign cube, the minimum continuous dimension of the required moment description is
\begin{equation}\label{eq:moment-dimension324}
 d_j=\dim\mathcal V_j-1=\sum_{\ell=1}^{\min(j,n)}\binom n\ell.
\end{equation}
These dimensions count real coordinates. Their storage cost depends on the required precision. At fixed width and number of writes, a polynomial description can suffice even when the native law has $2^n-1$ coordinates. When the response needs products of all orders, that reduction disappears. Which relationships matter depends on what the learner must do.

The work equation in Section~\ref{sec:physical-work330} makes this change of order physical. We measure work in units of $k_BT$, where $k_B$ is Boltzmann's constant and $T$ the absolute temperature. A thermal bank is a physical memory with states that can be populated, read, reset and disturbed by thermal transitions. Use the adjustable bank medium specified in Theorem~\ref{th:joint-cycle}, with fresh uniform banks, one selectable library signal per write row and one per outgoing state for return. Write and return menus may overlap. During a compensated hold the passive transitions join each of the first $b-1$ memory states to the last one; this star-shaped network is held against thermal disturbance by source-conditioned active currents. For strictly positive rows and a final hold of duration $\tau>0$ with symmetric passive edge rate $\kappa>0$, take a fixed expected activity cap $A>4h+\tau\kappa(b-1)$. Then the following panels are exactly equivalent to the indicated source moments (Appendix~\ref{app:interaction324}):
\begin{equation}\label{eq:bank-hierarchy324}
 \boxed{\underbrace{\mathcal V_h}_{\text{Forward service}}\;\longrightarrow\;
 \underbrace{\mathcal V_{h+1}}_{\text{Service and return work}}\;\longrightarrow\;
 \underbrace{\mathcal V_{bh}}_{\text{Including maintenance}}.}
\end{equation}
Return uses an additional signal. A hold acts on the conditional mixture of the paths. The same phenomenon determines the cost of acquiring information: if $\ell$ public signal contacts are also permitted, with their records retained and costs accounted for separately, their likelihoods contribute up to $\ell$ additional factors to each space. This is an exact order characterization when exact public reads of the selected signs are available and the transcript is retained; general one-sign likelihoods give the upper bound. Thus the amount of reality that must be understood depends on the future physical obligations of knowledge.

For 64 binary variables, two writes and a two-state memory, the three panels need respectively 2,080, 43,744 and 679,120 continuous coordinates. The full distribution needs $2^{64}-1$. What can a fourth-order relationship change? Two worlds with four fair signs and joint probabilities
\[
 \PP_\theta(x)=2^{-4}(1+\theta x_1x_2x_3x_4),\qquad \theta=\pm 1/2,
\]
agree on every marginal of order at most three. All two-write forward and no-hold work tests in (\ref{eq:bank-hierarchy324}) agree. Use a fair initial bit; select $x_1$ or $x_2$ according to its state for the first noisy copy, and $x_3$ or $x_4$ for the second, each with flip probability $0.1$. With constant return signals, unit hold duration, unit passive flip rate and activity cap 10, the minimum net bank work in units of $k_BT$ is
\begin{center}\small
\begin{tabular}{@{}lrr@{}}\toprule
& Without hold & With hold\\\midrule
$\theta=-1/2$ & 0.864403 & 2.396564\\
$\theta=+1/2$ & 0.864403 & 2.065813\\\bottomrule
\end{tabular}
\end{center}
The record is a fair bit in either world. If keeping it is worth $2.5$ units, should we keep it in both? Under the priced-activity version of this model, with prescribed conditional service, the optimized premiums for maintenance are $2.799258$ and $2.167532$ in the normalized price units of Appendix~\ref{app:cross-realization324}. We should release the first record and keep the second. Preserving the bit exposes a fourth-order relationship that every permitted forward or return test missed.

\paragraph{From computation to physical maintenance.} How can counting votes tell us what it costs to preserve a memory? The number of votes needed for a decision can reveal correlations that also determine the cost of maintaining a record. To calculate that cost we must know the physical properties of the memory. Consider $n\ge5$ binary predictors $X_i\in\{-1,1\}$ with an arbitrary joint law. On a quartet $S$, evaluate three predictors, then the remaining predictor $\ell$, and, if necessary, a fifth distinct predictor; stop when three votes agree. Let $C_{S,\ell}$ denote the expected number of calls. In the same two-write binary bank used above, write from a pair $e$ first and a disjoint pair $f$ second, copying the sign selected by the incoming state with flip probability $0.1$. Let $K_{e|f}$ be the compensated hold premium per unit time, priced as normalized bank work plus activity at price $2/3$ and passive rate 1, with prescribed output and common write and return permissions as in Appendix~\ref{app:cross-realization324}.

\begin{proposition}[Two-write voting--maintenance transfer]\label{th:vote-transfer331}
Write $c_e=\EE[X_iX_j]$ for a pair $e=\{i,j\}$ and $t_S=\EE\prod_{i\in S}X_i$ for a quartet. Each complete panel of values $C$ or $K$ determines every difference in the other panel. One additional pair measurement determines all absolute values. The joint panel has exact minimum continuous descriptive dimension
\[
 \boxed{\binom n2+\binom n4.}
\]
The statement holds on the full source simplex for these labelled tests and the specified bank, without assuming independent predictors.
\end{proposition}
For six predictors the panel needs 30 coordinates and the full law needs 63. The panel grows polynomially in $n$, the full law exponentially. The proof (Appendix~\ref{app:vote331}) shows how to reconstruct one panel from the other. Relative computational costs alone can leave the physical decision undetermined.

\input{parts/maint.tex}

Once the pair correlations are known, the mean vote count in one suitably chosen order determines the price of maintaining a two-write record. What changes with a third write?

\begin{proposition}[Several computational experiments for one physical decision]\label{prop:three-write333}
Read the votes of seven binary predictors in a fixed order until four agree. Two populations can agree on the entire joint distribution of the answer and the number of votes read, yet call for opposite decisions about preserving a record formed by the same three writes. In the family of Appendix~\ref{app:vote331}, no single additional voting order suffices in general to settle the decision. The mean vote counts in two suitably chosen additional orders suffice.
\end{proposition}
Each of the two orders reveals a relationship that the first experiment left undetermined. The cost of preserving one bit depends on both.

\paragraph{The geometry of an existing intelligence.} A replica has already undergone a physical history. Let $Q(x)$ denote the conditional probability vector of its current state given $X=x$, with positive entries. The writer observes a single state drawn from $Q(x)$. For $h$ remaining private writes, a necessary and sufficient description for all the foregoing service and compensated-hold tests is the family of signed measures
\begin{equation}\label{eq:profile-geometry324}
 \boxed{\nu_f(B)=\EE[f(X)1_{\{Q(X)\in B\}}],\qquad f\in\mathcal V_{bh}.}
\end{equation}
Here $B$ is any set of conditional probability vectors. Equivalently, $\nu_f=\EE[f(X)\delta_{Q(X)}]$, where $\delta_q$ is unit mass at $q$. The measure $\nu_1$ describes the distribution of memory profiles; the other measures describe how the world is related to those profiles. One basis of signal products suffices. For a known profile map, with fibers $C_q=\{x:Q(x)=q\}$, the exact minimum continuous dimension is
\begin{equation}\label{eq:profile-dimension324}
 \sum_q\dim(\mathcal V_{bh}|_{C_q})-1.
\end{equation}
The dimension can change as intelligence writes and forgets. The same world can therefore require different descriptions at successive stages of learning.

\paragraph{Can different realizations recover the same geometry?}\phantomsection\label{ins:cross-realization} For preparations with at most $M$ unknown positive profile values, the measures in (\ref{eq:profile-geometry324}) are determined by the finitely many expectations $\EE[f(X)Q^\alpha]$, where $Q^\alpha=\prod_i Q_i^{\alpha_i}$, $f\in\mathcal V_{bh}$ and $|\alpha|=\sum_i\alpha_i\le2M-1$. These coordinates are recovered by four separately optimized panels, constructed in Appendix~\ref{app:cross-realization324}: exact bit-probe programs, statistical decisions, population regularized neural risks, and priced maintenance work. Each panel determines the other three at the level of their exact population optima; the equivalence need not be numerically stable for finite samples. The physical panel uses prescribed conditional output laws and optimizes the writer and return implementation before and after a compensated hold. With freely optimized activity at a positive price and no additional binding cap, the difference removes their common formation charges. The computational, statistical and neural panels require their specified observations and conditionally independent samples of the incoming record. The grouped-sample identification threshold has a classical antecedent \cite{vandermeulenscott324}. Neither repeated samples nor physical coefficients are supplied by the reduction itself.

\begin{theorem}[Evolving equivalence]\label{th:evolve331}
In the preceding finite positive-profile setting, equality of any complete calibrated panel is equivalent to equality of the measures in (\ref{eq:profile-geometry324}). After $j$ common admissible private writes, the measures at order $b(h-j)$ still agree; the profiles remain positive and each preparation has at most $M2^{bj}$ distinct profiles. At each positive remaining horizon the four panels are equivalent with this updated bound and their specified calibration permissions. At zero remaining writes the forward implication gives equality of the profile distributions and their profile-only tests. Public observations require the additional likelihood orders in (\ref{eq:profile-update324}).
\end{theorem}
For these tests the measures in~\eqref{eq:profile-geometry324} capture the part of $\Gamma$ common to all four realizations. Appendix~\ref{app:cross-realization324} proves the identification and Section~\ref{sec:area-evolution} derives the update. A trained risk can, for example, identify a relationship that determines whether preserving a record is worth its physical cost. The prediction uses the device's passive rates, control permissions and prices as inputs. What does it cost to carry this description forward as the learner writes and forgets?

%% file: parts/commitment_main_v327.tex
\subsection{One Intelligence for Many Possible Futures}\label{sec:commit327}
A sensor available today may be gone by the time we learn which question its readings must answer. For given readings, the \emph{future-task information} introduced in~\cite{soltanalianFiniteIntelligence} measures the least information a record must retain to preserve the value of later decisions. Which readings should we acquire in the first place, and what should we retain if one memory of bounded size must serve all these futures?

Consider finite menus and histories. Let $X$ be a finite persistent state, including every hidden variable through which the acquisition can influence later observations, permissions and rewards. The writer retains only a symbol $J\in\{1,\ldots,r\}$. The future reader sees $J$ and an externally selected experiment $t$, but no other history-dependent state, including the writer's coins. In experiment $t$ a complete legal contingent plan $a$ has conditional expected net reward $u_{ta}(x)\in[0,1]$ in state $x$. All such plans are available at every symbol; any public mode and remaining allowances are specified at the cut. Joint affine restrictions on expected acquisition and writing debits may be imposed on the mixture, and hard restrictions must hold on every supported path. Costs of the future plans may enter their net rewards or their individual admissibility conditions. In the following formula, choices at different symbols and experiments are independent: a shared execution budget coupling these choices is excluded. Such a budget requires a separate joint optimization (see Appendix~\ref{app:commit327}).

For each permitted acquisition and writing policy, sum the trajectory law~\eqref{eq:native-history} over everything except the persistent state $X$ and the surviving symbol $J$. The resulting joint laws $Y_{xj}=\PP(X=x,J=j)$ form a region $\mathcal Y_r=\mathcal Y_r(\Gamma)$. We assume this region is nonempty and compact. Private mixtures of finitely many legal controllers make it convex. For an array of rewards $U$, write $F_r(U)=\max_{Y\in\mathcal Y_r}\sum_{x,j}Y_{xj}U_{xj}$. With an unrestricted writer this is an ordinary acquisition problem with $r$ terminal alternatives. At a final observation history it selects the largest conditional expected reward; at earlier histories it chooses among available experiments using the remaining allowances. Restricted writers must realize the same label selection through their actual operations. We can now change the rewards for later decisions while keeping the acquisition region fixed.

For each later experiment let $b_t$ be its desired reward, for example the optimum available to a specialist who can choose acquisition after learning $t$. The smallest uniform shortfall is
\begin{equation}\label{eq:commit-def327}
 D_r=\min_{Y\in\mathcal Y_r}\max_t\left[b_t-\sum_j\max_a\sum_xY_{xj}u_{ta}(x)\right].
\end{equation}
A zero challenge can be included to ensure nonnegativity. We use $D_\infty$ for the relaxation in which the whole acquisition history may survive without a storage charge, but acquisition must still precede the announcement of $t$.
\begin{theorem}[Formation for unknown future experiments]\label{th:commit327}
For a candidate list of $r$ beliefs $q_j$ on $X$, choose $a(t,j)$ maximizing $q_j^\top u_{ta}$, with a fixed convention for ties. Let $\mu$ range over probability vectors on the future experiments and set $U_{\cdot j}(q,\mu)=\sum_t\mu_t u_{t,a(t,j)}$. Then
\begin{equation}\label{eq:commit327}
 \boxed{D_r=\min_{q_1,\ldots,q_r}\max_{\mu}\left\{\sum_t\mu_t b_t-F_r\big(U(q,\mu)\big)\right\}.}
\end{equation}
For $r\ge2$, the entire family of values with only $r-1$ alternatives does not suffice to determine $D_r$, even in a binary world. A minimizing law in the associated finite primal problem constructs one writer for every future experiment.
\end{theorem}
The proof fixes the reader's plans, applies minimax to the attainable joint laws and the lottery of future experiments, and then takes the actual posterior beliefs at an optimal record. This recovers the unrestricted optimum; Appendix~\ref{app:commit327} gives the details and the sharp necessity example. The number of value queries can still be large. The reduction concerns the number of alternatives in each query. It turns preparing for many possible futures into ordinary acquisition problems whose terminal choice complexity is governed by the surviving memory.

\paragraph{Deriving the coordinates.} Even a convenient finite description of $X$ need not be available. At each accessible history $h$ compute the vector $v(h)$ of conditional rewards for all complete legal future plans, by following their branches through the native kernels. If these rows have affine dimension $k$, subtract one row and select $k$ coordinate columns forming a maximum absolute nonsingular minor. By Cramer's rule every remaining column is an affine combination of these $k$ coordinates with coefficients of magnitude at most one. No fewer linear coordinates can reconstruct every row. The conditional mean of these coordinates at each written symbol suffices to optimize all the readers. For a fixed pilot and an unrestricted writer, histories can share a symbol without loss precisely when each future experiment has a common optimal plan at all those histories. Conditional regrets are nonnegative, so neither stochastic writing nor averaging away a positive regret can remove this compatibility requirement. Thus the least exact alphabet is the least cover by such compatible sets.

A small exact rank is not essential. Suppose every plan value has a uniform affine approximation $\alpha_l+c_l^\top s(h)$, with $s(h)\in[-1,1]^k$, $\|c_l\|_\infty\le1$, and absolute error at most $\varepsilon$. Here $l$ indexes the complete plans of all experiments. With a free writer and no other record, one encoder for all plans satisfies
\begin{equation}\label{eq:commitdim327}
 \boxed{D_\infty\le D_r\le D_\infty+2\varepsilon+C_k r^{-2/k},\qquad k\ge1.}
\end{equation}
The order is sharp at zero approximation error in the worst case at fixed $k$. The dimension controls the loss from committing to one record; the construction does not bound the computation needed to find that record. For a constant description the dimension term is zero. For a fixed acquisition and the full family of bounded decision problems, the loss of a record is the classical prior-weighted Le Cam deficiency, used for generic feature learning by van Rooyen and Williamson \cite{vanrooyen351}. Channel quantization has a related sharp power law for mutual-information loss \cite{kartowskytal324}, which does not by itself bound every decision loss at the same order. The result here includes the choice of acquisition before the future experiment is known, its native constraints, and a single finite record with a uniform dimension-dependent loss bound. Appendix~\ref{app:commit327} makes the fixed-experiment connection and the simultaneous quantization argument explicit.

For a fair binary state we now measure payoffs in slope units, dropping the preceding $[0,1]$ range restriction. Normalize the slope increase of each optimized future payoff, as a function of the posterior mean in $[-1,1]$, to at most one, and allow every single hinge payoff, with the benchmark given by the corresponding specialist optimum. With a privately randomized writer whose alphabet is its only additional restriction,
\begin{equation}\label{eq:commitbinary327}
 \boxed{0\le D_r-D_\infty\le\frac{1}{2r^2}.}
\end{equation}
The constant is sharp for every $r$ (Appendix~\ref{app:commit327}). Equations~\eqref{eq:sharp427324} and \eqref{eq:commitbinary327} concern different operations. The former measures capability hidden when the experiment is optimized separately for each restricted test. The latter measures the additional loss of forming a single finite record for all future tests. Even unlimited memory cannot undo a commitment to the wrong measurements. Further loss comes from finite memory and from an inadequate description of the relevant consequences. Their separation makes it possible to ask whether another observation, a larger record or a better representation will improve intelligence.

\input{parts/reduction_boundary_main_v328.tex}

%% file: parts/reduction_boundary_main_v328.tex
\paragraph{When can knowledge be kept small?}
The preceding approximation law is useful when the dimension of the relevant plan values is small. Must such a dimension, or even a small physical record, exist? A learner may need to retain the location at which a relationship applies as well as the relationship itself. Return to the calibration sensor and suppose that tomorrow some of a growing number of ports will be unavailable. One calibrated sign can be sufficient if its address is supplied to the reader; the sign alone may be useless when the address is lost. This is a question about the information carried by an executable response, as well as the information it carries about the world.

Consider a family $\mathcal S$ of finite problems with known laws. In each member $S$, the writer sees the whole acquired history $H$, and later a reader sees only its symbol and the externally chosen experiment $t$. The experiment is chosen without knowledge of the realized run. Each response $a\in\mathcal A_t$ specifies a complete admissible future plan, with conditional loss $\ell_t(h,a)\in[0,1]$. For a fixed acquisition this may be the shortfall from the best plan with the whole history; the loss of committing to that acquisition, as in the preceding theorem, is a separate requirement. The plans can be selected independently at the reader for each experiment, and their admissibility does not depend on hidden information lost at the cut. No shared seed survives. The writer may implement any map (including a private stochastic map) from the available history; the alphabet is the only writing constraint in this theorem. Let $L_r(S)$ be the least worst-experiment mean loss with at most $r$ surviving symbols. A plan list $A=(A_t)_t$ drawn conditionally on $H$ is an auxiliary random variable. Preserving it would require storage. Write
\[
 e(A)=\max_t\EE\,\ell_t(H,A_t),\qquad
 K_\delta=\sup_{S\in\mathcal S}\inf_{e(A)\le\delta}
 \max\left\{I_2(H;A),\ \max_t H_2(A_t)\right\} .
\]
Here $I_2$ and $H_2$ denote mutual information and entropy in bits, and an infeasible infimum is infinite. The first term measures information about the history required by the joint plans. The second measures the diversity of the responses for any one future. It counts, for instance, the address that specifies how to use a calibration.
\begin{theorem}[The boundary of uniform reduction]\label{th:uniform-reduction328}
In this interface, the uniform loss floor is
\begin{equation}\label{eq:uniform-reduction328}
 \boxed{\lim_{r\to\infty}\sup_{S\in\mathcal S}L_r(S)
 =\inf\{\delta\in[0,1]:K_\delta<\infty\}.}
\end{equation}
The same floor holds for deterministic writers. In particular, arbitrarily small loss with record size independent of the size of the system is possible exactly when $K_\delta$ is finite at every positive tolerance. The bound must hold for the \emph{same} plan list in both information quantities. Even when this limit is zero, exact recovery may require an arbitrarily large alphabet.
\end{theorem}
Necessity follows because a record of $r$ symbols determines a list and has at most $\log_2 r$ bits of entropy. Sufficiency is constructive. First retain only the most probable responses for each future, sacrificing a controlled amount of fidelity. Then refine the record whenever a future cannot yet be served. Every such refinement reveals a minimum amount of information about the plan list, so bounded information forces the procedure to terminate. Appendix~\ref{app:boundary328} gives explicit deterministic and private-randomized bit bounds. For binary function queries, the second entropy is at most one bit. Hu et al.\ \cite{hu2026features328} give deterministic universal representations with sharper bounds under a finite dual VC dimension, and extend their method to real-valued functions. The criterion here concerns one jointly chosen list of contingent response plans with bounded losses, without assuming such a combinatorial dimension bound. The code and the law used to find it may depend on the particular system. The theorem bounds the information surviving one cut. Finding and implementing the code requires a separate analysis of computation and work.

\paragraph{The limits of reduction.}\phantomsection\label{ins:irreducible}
A law can have a short description and still be costly to discover or use. Take $N$ binary symmetric channels with fair inputs and crossover probabilities chosen separately from $\{1/8,3/8\}$. Predicting every minimum error to absolute accuracy strictly below $1/8$ requires all $N$ calibration labels in the worst case. This is a limit on the scientific description of the apparatus. For a different limit, consider a single known rule: the parity of the coordinatewise products of a uniform $n$-bit word and a drive word supplied later. Even with unrestricted offline computation and a worst-drive error allowance of $1/8$, its record requires $n$ bits (Appendix~\ref{app:boundary328}). The rule has a short representation in its natural algebraic coordinates. Yet the unknown future drive makes every input bit necessary at the stated accuracy, even when the rule is known exactly. The storage requirement comes from the range of questions the learner may face. \phantomsection\label{ins:simple-discovery}A third limit concerns discovery. A device can admit a one-bit perfect record and a small continuation rank, while finding the only effective control word of length $h$ requires $2^h-1$ ordinary candidate tests for certainty. The size of a scientific description, the size of the record and the cost of discovering it are thus distinct. Even deciding whether the loss floor in~(\ref{eq:uniform-reduction328}) vanishes is impossible in general for computably specified growing families (Appendix~\ref{app:boundary328}).

\phantomsection\label{ins:unseen-port}The problem of a previously inaccessible future port remains distinct: two apparatuses can have identical accessible calibration laws, yet tomorrow one returns a target sign and the other returns that sign multiplied by a private key available only before writing. One needs no retained key; the other needs a bit. Unless physics or additional interventions constrain the new port, no amount of calibration through the old interface establishes which record will be adequate. We now turn from the existence of a reduction to the relationships in reality that determine its geometry.

%% file: parts/maint.tex
Can the measurements nevertheless settle whether a record is worth keeping? Use the bank above and write first from signs $1,2$ and then from $3,4$. Suppose the mean numbers of votes needed in orders $13524$ and $13425$ are $3.2$ and $4.8$, respectively. Every joint law consistent with these means gives a maintenance premium below $1.247$ per unit time. Interchanging the two means puts the premium above $3.333$. At a benefit of $2.5$ in the same units, the first observation calls for keeping the record and the second for releasing it. In both cases the decision is determined while the price remains uncertain. Appendix~\ref{app:vote331} gives the sharp bounds for any number of writes.

%% file: parts/state_v304.tex
\subsection{Knowing Today's Limits and Tomorrow's}\label{sec:state-evolution354}
On page~\pageref{ins:successor374} two observers needed one measurement each to determine a target bit. The same new report let one stop and left the other with the original cost. How much of what an observer knows must we describe to predict the effect of every possible report?

\phantomsection\label{ins:parities374}Take a uniform $n$-bit word, a nonzero target parity $a$, and a record giving the values of all parities in a rank-$r$ space $U$ not containing $a$. A fresh labeled parity can be obtained for at least $w>0$ units, with the target available at that price. The minimum expected acquisition debit for target error $D\in[0,1/2]$ is $w(1-2D)$ for every such $U$: without a contact the target is fair, and randomizing between guessing and buying the target attains the bound. 

Which single measurements would settle the question? For this purpose the space $U$ tells us all we need to know about the record. Measuring parity $b$ gives the following instance of $\Phi$ in~\eqref{eq:gamma-governing}:
\[
 U^+=U+\operatorname{span}(b).
\]
The direction $b$ determines which new questions we can answer. The value we observe, together with those we already know, gives the answers. After this compulsory measurement, exact recovery costs nothing further if $a\in U^+$ and $w$ otherwise. For distinct $U,V$ choose $u\in U\setminus V$ and $b=a+u$. Their successor debits differ by $w$. To forecast every labeled successor with uniform absolute error below $w/2$ therefore requires distinguishing all $U$. The number is
\begin{equation}\label{eq:structure-count-304}
 2^r\prod_{j=0}^{r-1}\frac{2^{n-1}-2^j}{2^r-2^j}.
\end{equation}
Indeed projection along $a$ gives an $r$-space in the $(n-1)$-dimensional quotient and each has $2^r$ lifts. Its binary logarithm is $r(n-r)+O(1)$. For $n=64$ and $r=32$, the stored parity values leave 32 bits of uncertainty about the word. Yet across preparations it takes 1,026 bits to specify which space of parities the observer knows, even before giving their values.

\paragraph{How many experiments would it take to discover those 1,026 bits?}
Suppose we can restore the learner to its original state before each trial. We give it the values of up to $k$ parities chosen together and learn only whether it can now determine the target. Each answer may guide our choice of the next list.

Write $d=n-r$, with $1\le r<n$. To predict the remaining cost after every possible list, the minimum number $Q_k$ of trials in the worst case satisfies
\[
 Q_1=(r+1)(2^d-1)-1,\qquad
 Q_k=\Theta\!\left(r(d+2^{d-k})\right),\quad 1\le k\le d.
\]
In the example above, one parity per trial requires $141{,}733{,}920{,}734$ trials. With up to $32$ parities per trial, $1{,}026$ trials are necessary and $1{,}086$ suffice. In either case the learner answers yes or no. How much that answer reveals depends on which observations the learner can combine (Appendix~\ref{app:paritycalibration}).

\paragraph{How far into the future must knowledge remain useful?}\phantomsection\label{ins:horizon} The learner could combine the readings because it still had the earlier ones when the last arrived. What if a reading disappears before its use becomes apparent? Let $X$ be an independent fair sign and $W$ a hidden fair sign. Two instruments first report $X$; the second report is $W$ in one and $WX$ in the other. Their complete two-report experiments are statistically equivalent. Without retention of the first report only the former identifies $W$; retaining a single bit makes the latter equally informative. Thus equivalence of complete histories does not imply equivalence of physically retainable continuations. The state must preserve relationships at the cuts where they will be used.

How much of the causal geometry in~\eqref{eq:native-specification} must we retain to predict today's limits and how they will change with the next observation? Fix a public mode $j$ including the remaining hard budgets and a finite remaining horizon. Let $p$ be a belief over its finite hidden states. All allowed deterministic policies $\pi$ belong to a common finite menu $\Pi_j$; their resource and loss vectors conditional on state $s$ are $g_j^\pi(s)$. Hard legality is enforced before any mixtures. Consider the closed upward region obtained by adding the nonnegative orthant to the convex hull of the expected policy vectors. It is an attainable region when all such mixtures are realizable with the stated accounting; otherwise it is a convexified relaxation. For nonnegative scalar prices $u$, its lower support is
\begin{equation}\label{eq:state-support-304}
 V_{j,u}(p)=\min_{\pi\in\Pi_j}p^\top g_{j,u}^\pi,
 \qquad g_{j,u}^\pi(s)=u^\top g_j^\pi(s).
\end{equation}
The supporting inequalities for all $u\ge0$ determine this upward region by convex separation. They need not determine the convex hull before adding the orthant: a dominated policy may change that hull without changing any lower support. For each $u$, retain the distinct cost vectors strictly minimizing on some relatively open subset of the full simplex; their span over all $u$, together with $1$, is $\mathcal E_j$. Let $T_{a,o}$ act on a function of the next hidden state by its native transition weighted by the probability of report $o$. The report and action fix the public successor $j'=j(a,o)$.

The permitted policies, their resource charges and their losses determine $\mathcal E_j$. The expectations of functions in this space suffice to evaluate the present limits. The transition law in~\eqref{eq:native-specification} supplies the operators $T_{a,o}$ that carry future requirements back to the present.

\begin{theorem}[The minimal linear state of evolving limits]\label{th:updateable-304}
With the stated finite common menus, define backwards
\begin{equation}\label{eq:updateable-304}
 \boxed{\mathcal G_j=\operatorname{span}\left(\mathcal E_j\cup
 \bigcup_{a,o} T_{a,o}\mathcal G_{j(a,o)}\right),}
\end{equation}
with $\mathcal G_j=\mathcal E_j$ at terminal modes. On the full belief simplex the minimal number of real linear coordinates sufficient to predict the current upward convexified resource region, every admitted outcome probability, and the corresponding updated description, is $\dim\mathcal G_j-1$. For $\gamma_j(f)=p^\top f$, the update on a positive-probability branch is
\begin{equation}\label{eq:state-update-304}
 \gamma_{j'}^+(f)=\frac{\gamma_j(T_{a,o}f)}{\gamma_j(T_{a,o}1)}.
\end{equation}
For preservation of every prescribed branch response instead of only optimal boundaries, initialize the recursion with the terminal tests and the constant (and include any tests due at intermediate modes).
\end{theorem}
\begin{proof}
For fixed $u$, remove duplicate vectors. Distinct vectors can tie only on proper hyperplanes of the affine simplex (or never tie), so the strictly active pieces determine the lower support on a dense set and hence everywhere by continuity. The expectation of their span therefore suffices for the present region. Bayes' rule gives (\ref{eq:state-update-304}); both numerator and denominator belong to the backward span. For necessity let a proposed linear compression have a tangent kernel direction $v$, with $\mathbf 1^\top v=0$. Each distinct cost vector strictly active on an open cell must be orthogonal to $v$: at an interior belief in its open cell, small positive and negative perturbations in direction $v$ otherwise change the lower support. Next the branch probability must agree along each compression fiber; hence $v^\top T_{a,o}1=0$. At interior beliefs a nonzero branch has positive probability. Equality of its successor coordinates and of its probability then implies $v^\top T_{a,o}f=0$ for each required successor function. Induction backwards proves annihilation of $\mathcal G_j$. A basis modulo constants attains the stated dimension. Products of marked transitions acting on terminal tests give the analogous all-branch recursion directly.\end{proof}
We work backward in~\eqref{eq:updateable-304} to find what must be remembered and forward in~\eqref{eq:state-update-304} to update it. The space $\mathcal G_j$ specifies which functions of the hidden state matter. Their expectations $\gamma_j(f)=p^\top f$, taken on a basis modulo constants, are the quantities we carry forward. Together with the public mode $j$, they determine the present convexified resource region and the probability of each possible report. For these purposes, the change of mode $j'=j(a,o)$ and the update~\eqref{eq:state-update-304} give the action of $\Phi$ in~\eqref{eq:gamma-governing} on the reduced description.

The backward linear closure follows the mechanism of predictive-state representations and value-directed compression \cite{littman2001cgi,poupartboutilier2002cgi,smallwoodsondik1973cgi}. A nonlinear description can be much smaller. How much it saves depends on the measurements we wish to predict. Enumerating active policy vectors may be expensive. Real coordinates may require arbitrarily many bits, and a statistically sufficient coordinate is not necessarily a physically executable representation.

%% file: parts/learner_main.tex
\paragraph{What can measurements of one learner tell us about another?}
Suppose two learners face the same unknown distribution of worlds. We know which policies each can use. Can we predict the second learner's limits by testing the first? The answer depends on which aspects of the distribution affect the two learners' costs.

Consider a family $\mathcal A$ of learners and price directions on a common finite set of worlds. Each learner has a known finite policy menu. Let $\mathcal E_{\mathcal A}$ be the span of the constant and all cost vectors that are strictly optimal on an open set of priors in~\eqref{eq:state-support-304}, after removing duplicates. A measurement gives one exact optimum price at a mixture $(1-\tau)q+\tau p$ of the unknown prior $p$ and a chosen reference distribution $q$. The experimenter chooses $0<\tau\le1$ and keeps the source of each draw hidden.

\begin{transferprinciple}[Transfer of performance limits between learners]\label{prop:learner-transfer}
Measurements on $\mathcal A$ determine every optimum price of a target family $\mathcal T$ at $p$, for every prior $p$, if and only if
\[
 \mathcal E_{\mathcal T}\subseteq\mathcal E_{\mathcal A}.
\]
A single set of $\dim\mathcal E_{\mathcal A}-1$ measurements suffices for all such target families, even if the target is chosen after the measurements.
\end{transferprinciple}
\begin{proof}
Choose a basis of $\mathcal E_{\mathcal A}$ consisting of the constant $1$ and strictly active cost vectors. For each such vector $g$, choose an interior reference $q$ where it is the unique minimizer. The menu is finite, so for sufficiently small fixed $\tau>0$ it remains optimal on the mixture uniformly in $p$. The reading is $(1-\tau)q^\top g+\tau p^\top g$, which determines $p^\top g$. The basis thus gives the expected cost of every active target vector under the inclusion. Taking minima gives every target price, with ties covered by continuity.

Conversely, suppose an active target vector $f$ lies outside $\mathcal E_{\mathcal A}$. Choose $v$ orthogonal to that space with $v^\top f\ne0$. Since $v^\top 1=0$, small opposite perturbations along $v$ of an interior prior exposing $f$ give two priors with different target prices. All active source vectors have equal expectations under the two priors, even after mixing each with the same reference. All source measurements agree.
\end{proof}

How much must we remember to predict the results of these measurements? Consider a 20-bit word drawn from a distribution known when we write the record. As its first three bits are revealed in turn, we wish to predict the probability of each report and the best chance of guessing the word at every stage. The eight possible prefixes divide the words into eight groups. We need seven group probabilities and the largest word probability in each group.

Now let the experimenter draw the word from a chosen reference distribution with probability $3/4$ and from the original distribution otherwise, keeping the source hidden. Concentrate the reference on word $i$. That word is now the best guess, and its chance of success, $3/4+p_i/4$, reveals its original probability $p_i$. To forecast all the requested probabilities uniformly to within $\epsilon$, the leading memory requirement rises from $15\log_2(1/\epsilon)$ to $1{,}048{,}575\log_2(1/\epsilon)$ bits. More generally, allowing arbitrary reference mixtures restores the full linear dimension of Theorem~\ref{th:updateable-304} as the leading coefficient even for nonlinear records (Theorems~\ref{th:forecast381} and~\ref{th:mix381}).

\paragraph{How many tasks reveal an unknown learner's limits?}
So far the policy menus were known and the prior was unknown. Now hold the world law fixed and suppose the recording rule itself is unknown. Two learners each retain one bit from three independent fair signs. One retains the majority of $(X_1,X_2,X_3)$, the other the majority of $(X_1,X_2,-X_3)$. Their minimum errors agree on all seven nonconstant parity questions, which together with the constant span every function of the input. Yet on the majority of the original signs the first learner is perfect and the second can do no better than guess.

Indeed $\operatorname{maj}(x,y,z)=(x+y+z-xyz)/2$. Optimizing the orientation of a bit reveals only the magnitude of each parity coefficient. The two records have identical coefficient magnitudes but are orthogonal. One further test separates them. Ask for the value of a sign chosen uniformly from the first and third, concealing the choice. The minimum errors are $1/4$ and $1/2$, respectively.

Let $J$ be uniform on $N\ge1$ contexts and $U$ an independent fair sign. A task asks for $Ug_J$, where $g\in\{-1,1\}^N$. On each trial the learner retains one bit $Z\in\{-1,1\}$ about $(J,U)$. It either uses a fixed recording rule or chooses a rule from a fixed finite menu after learning the task and before seeing $(J,U)$. The decoder knows the task and the chosen rule. Its only observation from the trial is $Z$.

The experimenter knows neither the rule nor the menu. For calibration the experimenter may replace $g_J$ by a hidden sign $B$ of conditional mean $h_J$, with $h\in[-1,1]^N$. Given $J$, this sign is independent of $U$ and the learner's randomization. Each measurement returns the exact minimum error in predicting $UB$ for a chosen $h$. We may choose each calibration using all preceding measurements. How many suffice to predict the minimum errors for all later tasks $g$?

With $20$ contexts, a fixed one-bit rule requires $20$ measurements in the worst case. Allowing the learner to choose a one-bit rule for each task from a common menu raises the count to $524{,}288$.

\begin{theorem}[Predicting the limits of an unknown learner]\label{th:learner-measurement}
The sharp worst-case numbers of adaptive measurements for exact prediction are
\[
 \boxed{\begin{aligned}
 N &\quad\text{for one fixed, possibly stochastic recording rule},\\
 2^{N-1} &\quad\text{for a task-dependent choice from a finite menu}.
 \end{aligned}}
\]
A menu of $N+1$ rules suffices for the second lower bound. For any fixed uniform absolute error tolerance $0\le\epsilon<1/4$, one fixed rule requires at least $\lceil N(1-4\epsilon)\rceil$ measurements in the worst case and at most $N$. With unrestricted finite menus the worst-case count remains exponential in $N$.
\end{theorem}

For a fixed rule put $v_j=\EE[UZ\mid J=j]$. Since $UB$ is fair, the best decoder chooses the better of the two orientations of $Z$. The minimum error $R(h)$ therefore reveals
\[
 M(h)=N\bigl(1-2R(h)\bigr)=|\langle v,h\rangle|.
\]
Recovering $v$ up to an overall sign is a real phase retrieval problem \cite{balan2006phase}. Here the freedom to choose the next task gives a simple solution. Probe the coordinate vectors $e_1,e_2,\ldots$ until the first positive response $A=M(e_a)$. If all responses vanish, every task has error $1/2$. Otherwise orient $v$ so that $v_a=A$. For each $j>a$ use the known coordinate to resolve the sign of the next one. Since $0<A\le1$ and $v_j\ge-1$,
\[
 M(e_a+A e_j)=|A+A v_j|=A(1+v_j).
\]
Each of the remaining $N-a$ measurements thus determines one coordinate. The earlier coordinates are zero.

 \looseness=-1 Appendix~\ref{app:learner-measurement} proves the lower bounds and gives a procedure for measurements of limited precision.

%% file: parts/storage_main_v315.tex
\subsection{The Future Service of a Record}
A forecast can preserve the price of a response without preserving the response itself. A record must also supply the information needed to execute its answers. The linear state above concerns future optimized regions; the following plan model imposes the actual service tests.

\paragraph{Executable plans.} Let a writer receive a word of $n$ preparation types from a finite alphabet, indexed by $t$. At a subsequently requested address, a plan specifies forecasts, legal controls, updates and responses to later evidence. For each type $t$, the geometry specifies which plans the reader can execute. Enforce hard restrictions on each plan. Linear fidelity tests then select a nonempty polytope $\mathcal C_t$ of acceptable lotteries on the fixed finite menu. With unrestricted activation of admitted plans and no shared randomness outside the record, let $m_n$ be the minimum number of retained bits sufficient for every word and one subsequently selected address. Then
\begin{equation}\label{eq:plan-rate308}
 nR\le m_n\le nR+O(\log(n+1)),\qquad R=\min_Q\max_t\min_{P\in\mathcal C_t}D_2(P\Vert Q),
\end{equation}
where $D_2$ is relative entropy in bits and $Q$ is a reference distribution of plans. Theorem~\ref{exec:rate} proves the converse and exact dictionary construction; its finite feasibility test also accommodates specified reader and updater menus. For an ideal writer the same radius determines the minimum work of forming the record (Theorem~\ref{th:plan-work308}). It gives channel capacity for prescribed channel rows and the rate--distortion function for a fixed source type in the long-block limit (Section~\ref{sec:learning-scales}).

\paragraph{The third request.} Now let the learner inspect a plan before choosing which address to request next. Given the record, all the plans could be drawn before the first request. Each request reveals one of them. For each input word, the joint law at any $k$ distinct addresses must be the product of the prescribed plan laws $W_t$. In the addressable interface, with no other correlated state, write $C=\max_P I_P(W)$ in bits, maximizing the input--output mutual information of the channel $W$ over preparation-type laws $P$. Let $m_{n,k}$ be the minimum retained bit length for this service. Theorems~\ref{th:fresh-service} and \ref{exec:general-law} give $m_{n,k}=nC+O(\log n)$ for $k=1,2$. If some capacity-achieving law $P$ assigns positive mass to a type $t$ for which $\log_2(W_t(A)/Q(A))$ has positive variance under $A\sim W_t$, with $Q=PW$, then
\[
 m_{n,k}=nC+\Theta(\sqrt{nk}),\qquad 3\le k\le n.
\]
The third request changes the order of the overhead for exact conditional laws; an average error ceiling alone does not imply this penalty. The limited-address interface also differs from simulating an entire channel-output word with common-randomness assistance, as studied in finite-blocklength channel simulation \cite{cao2024channel308}. Theorem~\ref{th:physical-plans308} includes compilation and installation in a specified medium.

%% file: parts/precision_main_v315.tex
\paragraph{The precision of future service.} Toss two independent fair coins. Let a third bit record whether they agree. Every pair of bits is independent, yet the first two determine the third. A record can likewise pass every test of two answers and fail a test of three. What does it cost to preserve the joint law? Consider a binary word whose replica must return each requested bit through an exact binary symmetric channel of crossover $0<\nu<1/2$, with the joint product law on at most $k$ distinct requested addresses. A reader admits a \emph{consistent potential response word} if its answers have the same joint law as coordinates of a single word drawn from the retained index before any requests arrive. The requests may be adaptive. Write $C=1-h_2(\nu)$, $\sigma_n=\sqrt{n\nu(1-\nu)}$, and $\lambda=\log_2[(1-\nu)/\nu]$. Let $z_r$ be the largest zero of the probabilists' Hermite polynomial of degree $r$ (so $z_1=0$, $z_2=1$, $z_3=\sqrt3$).
\begin{theorem}[A common geometry for memory and fidelity]\label{th:hermite315}
In the addressable service interface just described, with all source-dependent information retained in an $m$-bit index, arbitrary stochastic encoding and a reader admitting a consistent potential response word, the minimum exact-service memory for fixed $k$ satisfies
\begin{equation}\label{eq:hermite315}
 \lim_{n\to\infty}\frac{m_{n,k}-nC}{\lambda\sigma_n}=z_{\lceil k/2\rceil}.
\end{equation}
The converse remains valid if the uniform total-variation tolerance is $o(n^{-(2\lceil k/2\rceil-1)/2})$. A single source-independent dictionary with stochastic writing attains the exact asymptotic threshold from above, including externally adaptive distinct-address requests; its installation and conditional search are not priced by this index bound. For a known independent binary observation error $0\le d<p<1/2$ and prescribed external crossover $p$, the same law holds with $\nu=(p-d)/(1-2d)$.
\end{theorem}
\looseness=-1 The scale of the correction is familiar from communication theory. With $V=\nu(1-\nu)\lambda^2$ the dispersion of the binary symmetric channel~\cite{ppvdispersion}, we have $\lambda\sigma_n=\sqrt{nV}$. What sets the coefficient here is the number of answers that must be faithful together. The square-root term vanishes for one or two requests. It is $\sqrt{nV}$ bits for three or four and $\sqrt{3nV}$ for five or six. The accuracy of each answer stays fixed. The additional memory keeps the errors independent across more requests. Appendix~\ref{app:moment315} derives the coefficient from the moments of the total error count by relating Gaussian quadrature~\cite{golubwelsch315} to the number of realizable response words.

\begin{figure}[!t]
\centering\includegraphics[width=.83\linewidth]{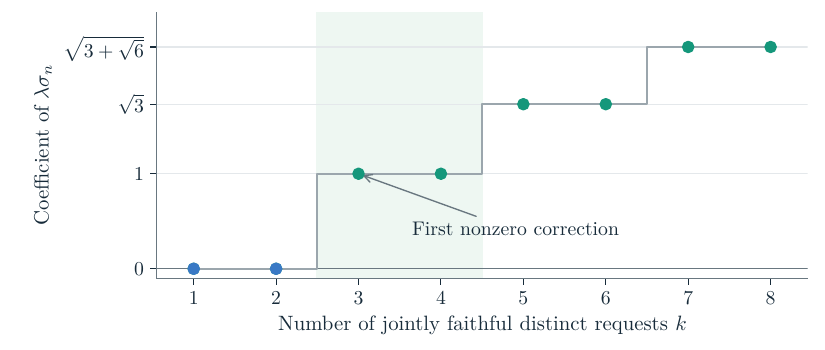}
\caption{The price of joint future use. For a fixed number $k$ of distinct requests, the leading memory rate $nC$ is unchanged, but the normalized square-root correction is the largest Hermite root in (\ref{eq:hermite315}). The third request is the first with a nonzero coefficient. This is an asymptotic exact-service threshold in the consistent-response interface; sufficiently relaxed joint fidelity can remove this correction.}\label{fig:joint-service-v322}
\end{figure}

\phantomsection\label{ins:joint-answers}Why should we care whether the errors are independent? Return to the three bits with which we began. Every pair has precisely the law of two independent fair coins. Yet anyone who knows the first two can predict the third with certainty by comparing them. The precision with which the joint law must be reproduced also enters the answer. For fixed $k$, allowing an error of order $1/n$ in total variation can remove the square-root term, as the fixed-size error sets in Appendix~\ref{app:moment315} illustrate.

%% file: parts/continuation_v308.tex
\subsection{A Geometry That Can Be Measured by What Follows}
A fundamental boundary describes an optimized answer. Does it retain all the information relevant to subsequent acquisition? The subspace example in Section~\ref{sec:state-evolution354} shows how the answer can depend on which parities the learner already knows. The same obstruction occurs for noisy instruments, even if their entire family of standalone reliability limits is known.

For a one-state binary instrument with unit-priced independent active contacts, write $P_i^a(o)$ for the outcome law of contact $a$ in world $i\in\{0,1\}$, and let $t\in[0,1]$ be the affinity weight. Define $c_a(t)=-\ln\sum_o P_0^a(o)^tP_1^a(o)^{1-t}$ and $J(t)=\max_a c_a(t)$. With free idles, a per-step contact allowance $b\ge0$, an active fraction $\rho=\min(b,1)$, and exponential offsets $z_0,z_1$ in the risk weights, the standalone exponent is $\max_{0\le t\le1}\{tz_0+(1-t)z_1+\rho J(t)\}$. It depends only on the upper concave envelope of $J$. Consider an instrument A with Bernoulli contacts $(10^{-6},0.8)$ and their world swap; B adds a symmetric contact $(r,1-r)$, where $r=(1+e^{3.2})^{-1}$. Its affinity exponent is
\[
 s(t)=\ln\cosh(1.6)-\ln\cosh(1.6(2t-1)).
\]
The added contact leaves the concave envelope unchanged, while $J_A(1/2)=0.802721\ldots$ and $J_B(1/2)=0.946806\ldots$. Append to both instruments an identical block of symmetric contacts, of the same length as the first block. Now their optimal exponents per first-stage contact are respectively $1.863029\ldots$ and $1.893612\ldots$. The proof in Appendix~\ref{app:continuation-304} includes arbitrary first-stage feedback in this comparison. Equal limits today do not imply equal consequences of tomorrow's acquisition.

\begin{figure}[!t]
\centering\includegraphics[width=\linewidth]{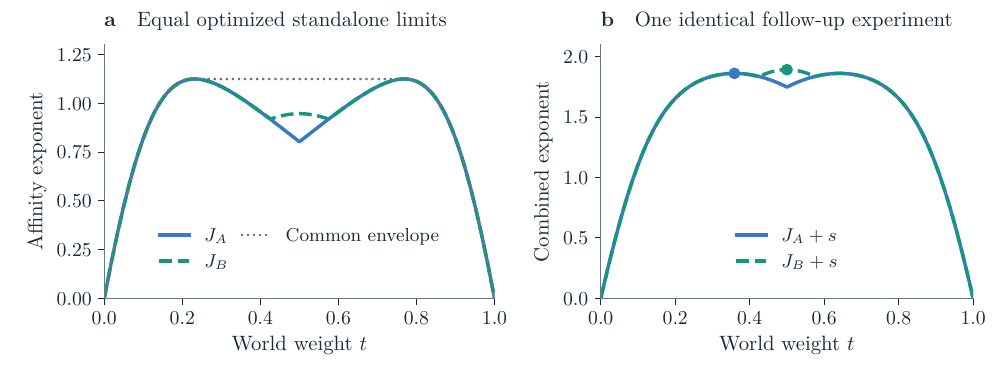}
\caption{Equal current limits can conceal different future possibilities. (a) Adding a symmetric contact changes the affinity function but leaves its upper concave envelope unchanged (shown on a numerical plotting grid). All standalone binary exponents with arbitrary prior offsets and active-contact budgets therefore agree. (b) The same compulsory follow-up contributes $s(t)$ to both functions. Their maxima now differ. The limits apply to observations made with the specified instrument.}\label{fig:continuation-304}
\end{figure}

For more general returning instruments, write $\mathcal T_{p,\lambda}$ for the operator on the right of (\ref{gx:eq:cell}), with $p$ nonnegative world weights and $\lambda$ nonnegative resource prices. Its long-run additive value $H(p,\lambda)$ encodes the cost of discriminating alternatives jointly with the resources and motion. Theorems~\ref{gx:th:hard}--\ref{gx:th:tangent} relate this value to hard reliability and the expected evidence region. There is also a direct operational meaning of \emph{each direction} of $H$.

\begin{theorem}[Measuring acquisition geometry by continuation]\label{th:elicitation-304}
Consider two finite returning instruments satisfying the common-positive-support, observed-debit and forced-navigation assumptions of Theorem~\ref{gx:th:hard}, with the same world and resource coordinates and at least two worlds. The first stage consists of $n$ steps, including return and padding, with $B_j>\max_{x,a,o}c_j(x,a,o)$ in both instruments, so that the caps $nB$ are loose. Append a common positive, finite independent experiment $Q_i$ in world $i$, with $kn+\sum_j\lfloor r_j(nB_j-C_j)\rfloor$ repetitions, where $C_j$ is the observed first-stage debit, $r_j\ge0$, and integer $k\ge1$. The final answer excludes one world, and is wrong exactly when that world is true. Retain the first-stage observations. The optimal worst-world error exponent, normalized by $n$, exists at fixed $k,B,r,Q$. Pointwise order of the functions $H$ is equivalent to order of these exponents for all such common continuations.

In particular, for each interior world-weight vector $p$ with $\sum_i p_i=1$ there is a positive follow-up experiment with affinity exponent $c_Q(u)=-\ln\sum_o\prod_i Q_i(o)^{u_i}$ uniquely maximized at $p$. For $r=\lambda/c_Q(p)$, if $F_{n,k}$ is the optimal exponent per first-stage step, then
\begin{equation}\label{eq:elicitation-304}
 \boxed{\lim_{k\to\infty}\lim_{n\to\infty}
 [F_{n,k}-kc_Q(p)-\lambda\cdot B]=H(p,\lambda).}
\end{equation}
At fixed instrument, $p,\lambda,B,Q$ the error after taking the $n$ limit is $O(1/k)$. The statement prices the first-stage debits through an explicitly supplied conversion of remaining resources into observations; the follow-up, budget meter, retained evidence and extra time must be supplied or charged. Other decision tests, a cap on memory or a change in the cost of physical reconfiguration can alter the comparison.
\end{theorem}
We can thus measure the acquisition geometry of an instrument by what becomes attainable in a subsequent experiment. Varying the follow-up and the terms on which unused resources buy further observations lets us recover $H$ one value at a time, without prior offsets (Appendix~\ref{app:continuation-304}). The comparison relates to large-sample experiment orders \cite{mu2021cgi} and the Hamiltonian for active simple hypothesis testing \cite{vijayan2025cgi}; the present tests couple controlled state motion, actual resource debits and a subsequent common acquisition operation. The follow-up in Fig.~\ref{fig:continuation-304} reveals what separate optimization had concealed.

\paragraph{Reduction and composition.}
If a report preserves the successor, charge, and legal control labels, Theorem~\ref{th:reduction} gives, at every common row, a conditional defect $\ell_p$ that can be added to the reduced row's variational objective. For stage $t$ let $d_t(p)$ bound that defect over the admitted rows and report fibers. Monotonicity and translation equivariance give
\begin{equation}\label{eq:tilt-compose-304}
0\le (\mathcal T_1^{\rm fine}\cdots\mathcal T_n^{\rm fine}v)(x)
 -(\mathcal T_1^{\rm red}\cdots\mathcal T_n^{\rm red}v)(x)
 \le\sum_{t=1}^n d_t(p).
\end{equation}
Indeed the single-operator difference lies in $[0,d_t]$ for every continuation potential $v$, and induction proves the bound. In a time-homogeneous forced-return medium, division by the horizon bounds the difference in $H$ by the maximum row defect. The operational tests in (\ref{eq:elicitation-304}) measure this loss. The full operators retain finite-time information that their average value can lose: finite navigation and installation charges need not appear in $H$. For physical substitution a common lawful lift and its price remain indispensable. The marked operators retain the information needed to compose successive observations and decisions.

\input{parts/substitution_v308.tex}

This limitation matters when evaluating intelligent systems. Even exhaustive measurement of present performance as a function of available resources may not determine how two learners compare after the same new opportunity. A description of their future acquisition possibilities is required. The continuation experiments above provide a way to test such a description before choosing a learning mechanism.

%% file: parts/substitution_v308.tex
\paragraph{When a description can travel between instruments.}
For the continuation tests of Theorem~\ref{th:elicitation-304}, keep the same coordinates and admitted follow-up operations. The directed deficit is $\sup_{p,\lambda}[H_A(p,\lambda)-H_B(p,\lambda)]_+$ over nonnegative directions with $\sum_i p_i+\sum_j\lambda_j=1$. Homogeneity rescales the measured directions and continuity supplies the boundary values. A value function alone, however, need not preserve permission to act.

\paragraph{What disappears in an average.}
An entry charge of one unit disappears from the cost per reading in a long experiment. It can still decide whether the learner ever enters the measuring room. A free alternative succeeds on each attempt with probability $a$. The room supplies readings of binary Chernoff exponent $C$. If even one unit remains for entry, the exponent is $C$. When a mandatory installation consumes the entire allowance, the exponent is $\min\{C,-\ln(1-a)\}$. The original $H$ is identical for all $a$. Knowledge of the possible transitions alone would also miss their effect.

The finite debit counters that affect permissions, and the state at which an operation leaves the apparatus, must therefore survive reduction when they affect a later operation. A description sufficient at positive residual allowance need not suffice on an exhausted-budget face. Likewise, releasing a complete transcript at the end of a stage is weaker than exposing its observations to an intervening controller. These conditions delimit comparisons made using the long-run acquisition value. The conditional row comparison above retains the physical conditions of its lawful lift.

%% file: parts/pool_main_v319.tex
\paragraph{The reliability of a collection of relationships.}
An estimate may be useful only when all its components are correct. A cycle of binary differences contains just one redundant constraint, yet that constraint changes the price of acquiring a whole executable word. A reference bit and the even-parity edge word determine the spins on each cycle. 
\phantomsection\label{ins:wiring}Compare one ring of $n$ sites with two rings of $n/2$ sites each. Suppose each reading is independently reversed with probability $q\in(0,1/2)$. We require the probability of any error in the entire word to be at most $n^{-2}$ in every world. With $D=(1-2q)\ln((1-q)/q)$, both arrangements require $2n\ln n/D$ readings on average to leading order. How many readings must we allow for in advance? The leading requirement is $3n\ln n/D$ for one ring and $2n\ln n/D$ for two. Splitting the ring cuts this allowance by one third. The longest ring determines the reserve needed for rare sequences of readings (Appendix~\ref{app:pool319}).

\begin{theorem}[Pooling parity checks]\label{th:pool319}
Let \(m_1,\ldots,m_g\ge3\) be arbitrary lengths of disjoint cycles, with total \(n\). Every cycle has one reference. Put
\[
  B_0=\frac12\sum_i m_i\ln(nm_i)+g\ln g,\qquad
  L=\ln(1/\delta),\qquad M=\max\{n/2+g,\ \max_i m_i\}.
\]
Assume a fresh independent BSC$(q)$ on each reference or adjacent binary difference, $0<q<1/2$ fixed, and full-word error at most $\delta=n^{-a}$ for a fixed $a>0$ in every world. Set $D=(1-2q)\ln((1-q)/q)$ and $C=-\ln(2\sqrt{q(1-q)})$. Under a common budget the optimal call counts satisfy
\begin{equation}
 \begin{aligned}
 D Q_{\rm mean}^*&= B_0+(n/2+g)L+o(n\ln n),\\
 D Q_{\rm hard}^*&= B_0+M L+o(n\ln n),\\
 C Q_{\rm frozen,hard}^*&= B_0+(n/2+g)L+o(n\ln n).
 \end{aligned}\label{eq:pool319}
\end{equation}
The first two policies are adaptive. The mean criterion uses the worst world. No restriction on how \(g\) grows is required.
\end{theorem}
Success here means recovering the entire word with probability at least $1-\delta$ in every world. A fixed budget must cover every sequence of measurements the policy can request.

%% file: parts/five_ports_main_v328.tex
\subsection{When Acquisition Also Writes Knowledge}\label{sec:fiveports328}
Return to the calibration problem. There are five sensors with independent persistent fair signs. A calibration reads a sign exactly. After the writer has formed a record, two sensors fail; their addresses are announced, and the reader may select one remaining sensor. Its report is the product of a fresh independent fair target and its calibration sign. Only the record survives the formation phase, including any information about the chosen addresses; no transcript or random seed is supplied to the reader. Which calibrations should be made, and what must be stored?

More generally, with $n$ such sensors, any $m<n$ outages chosen independently of the run and at most $a$ calibration contacts, the least worst-outage prediction error, with adequate storage, is
\begin{equation}\label{eq:outage328}
 E^*(a)=\frac{\binom{m}{a}}{2\binom{n}{a}},\qquad 0\le a\le n,
\end{equation}
where the numerator vanishes for $a>m$. A uniformly selected $a$-subset attains it: if one contacted sensor survives, its sign permits exact recovery. Conversely, average over uniformly selected outages. Even with the complete history, the target remains fair if all the contacted sensors fail. An adaptive writer cannot remove this event at a fixed contact cap.

For five sensors and two outages, a uniformly chosen pair coincides with the failed pair with probability $1/10$. Only then must the reader guess. The minimum error is therefore $1/20$. How many records are needed to attain it?
\begin{center}
\small
\begin{tabular}{@{}lrrr@{}}\toprule
Acquisition & Contacts & Minimum states & Error\\\midrule
Predetermined pair (randomized) & 2 & 40 & $1/20$\\
Evidence-dependent pair & 2 & 20 & $1/20$\\
Three fixed sensors & 3 & 8 & $0$\\\bottomrule
\end{tabular}
\end{center}
\phantomsection\label{ins:experiment-writes}Recall the circle arrangement. From a uniformly chosen first address move one place clockwise for a positive sign and two for a negative sign. Each unordered pair identifies exactly one such move. Its direction and length recover the first address and its sign. Each pair occurs with probability $1/10$. Recording the pair and the second sign takes $10\cdot2=20$ states and permits exact prediction whenever a calibrated sensor survives.

Why can no smaller alphabet suffice? To attain the two-contact floor the pair must be uniformly distributed over the ten pairs, and the reader must be correct on every supported history with a surviving calibrated sensor. The surviving record must distinguish all supported signed pairs. An outage can remove the common addresses of different pairs, or isolate a disagreeing sign of the same pair. A pair selected before the readings has four possible sign patterns. An adaptive choice must allow at least two, because its last sign is still fair. The ten pairs occur with the same probabilities in both constructions. In the circle experiment, choosing the second address by the first sign halves the number of possible signed pairs and with it the size of the memory alphabet.

With three fixed contacts there is no need to retain their addresses; at least one survives, so three sign bits suffice for zero error. The eight states are minimal since any one of those three signs may be the only one available for correction. The exact bounds and the more general obstruction below are proved in Appendix~\ref{app:boundary328}. We shall see in Section~\ref{sec:reserve319} that what must be remembered tomorrow can also change what must be observed today.

\paragraph{The cost of knowing where.}
In a growing version with $n=m^2$ sensors and $m$ outages, a uniformly selected address supplied by a shared seed allows one retained calibration bit to achieve error $1/(2m)$. Now remove that free address. Let $E_r$ be the least worst-outage error even when the writer has seen \emph{all} $n$ signs, and at most $r$ symbols survive. Independence and the biased-sign entropy bound give
\begin{equation}\label{eq:address328}
 E_r\ \ge\ \frac12\left(1-\sqrt{\frac{2\ln r}{1+\lfloor m/r\rfloor}}\right).
\end{equation}
For any fixed alphabet the error tends to $1/2$, the error of guessing. For any fixed tolerance strictly between zero and $1/2$, the necessary and sufficient order of the alphabet in this full-history interface is $m/\ln m$; exact zero error instead requires $2^{m+1}$ states. Thus approximate accuracy needs $\log_2 m-\log_2\ln m+O(1)$ bits, whereas perfect accuracy needs $m+1$. The order-matching construction searches blocks of available signs and records the address of a block with a known common sign. Its search and writing costs are separate from the alphabet bound.

What must the learner remember about the signs, and what must it remember about where to use them? A uniform address and its sign reveal at most one bit about the calibration vector. Fixing the first available address for each outage instead gives a perfect plan whose response to each outage has at most one bit of entropy. Each requirement can be small on its own. By Theorem~\ref{th:uniform-reduction328} and~\eqref{eq:address328}, they cannot both remain bounded as the error vanishes.

%% file: parts/acquire.tex
Choosing the second sensor helped the learner remember the first sign. Can memory, in turn, determine which measurement to choose? Suppose one of three numbered doors conceals a hazard. Before seeing any readings, the learner chooses one of two instruments. The cheaper instrument points to a safe door chosen uniformly from the two safe doors. The other tells us whether door~1 is safe. Once the reading has disappeared, the learner must select a safe door from its record alone.

With three memory states the first instrument suffices. With two, even the best randomized rule has worst-case error $(3-\sqrt5)/4$, about $19.1\%$. Yet one bit from the second instrument ensures success. Choose door~1 if it is safe and door~2 otherwise. The cheaper instrument has already supplied a correct answer. The more expensive one supplies an answer the learner can preserve. 

For the three doors, a bit allows just two rules for choosing a door. Every distribution of choices after a reading must lie on the line segment joining those two rules.

What if the choice also determines what the learner will observe next? This question arises in the study of bandits with finite memory~\cite{coverHellman1970} and of finite-state controllers under partial observation~\cite{amato2010}. Call a rule for choosing later experiments, updating the record and eventually acting a \emph{continuation}. Histories that call for the same continuation can share a symbol.

\begin{jointcriterion}[Joint acquisition and retention]\label{th:joint373}
In a finite experiment with private randomization, prescribed performance is attainable precisely when the following choices can be made jointly. At each stage choose one common list of continuations, one per record state. For each history observable to the writer, choose a mixture from this list. One set of weights must give the conditional laws and costs in every hidden context compatible with that history. Each continuation may use only the incoming symbol, the side information supplied to it and its own subsequent observations. All continuations share the later lists. The resulting laws and costs at the start of the experiment must meet the prescribed tests.
\end{jointcriterion}

The mixing probabilities tell the learner how to write the record. Starting from the possible final actions, one can therefore work backwards to find which measurements suffice (Appendix~\ref{app:commit327}).

%% file: parts/detector_field_main_v327.tex
\subsection{When Memory Makes a New Physical Capability Useful}\label{sec:detector327}
When does an extra memory state first make a physical instrument worth using? Consider a detector that can switch between two ports. A fair unknown sign selects the active port. A detector pointed at the correct port registers a Poisson event of rate $\nu$; the other port is silent. During an initial time $T$, a locked detector chooses one port and a switchable detector can divide its exposure between the two. Put $z=e^{-\nu T}$. After writing one of $r$ symbols, a fresh detector is announced: its orientation is $\sigma\in\{-1,1\}$ and its probability of missing a signal is $b\in[0,1]$. The reader uses it once: the selected port clicks with probability $1-b$ if correct and is otherwise silent. Conditional on the sign, this test has fresh noise. Its orientation and miss probability are independent of the world and the first record. Before either instrument is selected, prescribe the accuracy envelope
\[
 \PP(\text{wrong sign}\mid\sigma,b)\le (\delta+\lambda b)/2
 \quad\text{for every }\sigma,b,\qquad 0\le\lambda\le1,\quad\delta\ge0.
\]
The rate, the legal detector switches and the writer's private randomness are supplied. No detector setting or seed survives apart from the written symbol.

\begin{theorem}[Memory, exposure and physical access]\label{th:detector327}
At fixed $z\in(0,1)$ the minimum feasible $\delta$ in this envelope is
\begin{equation}\label{eq:detector327}
\begin{array}{ll}
 r=1: &1-\lambda,\\
 r=2: &\max\{z-\lambda,(1-\lambda)z/(2-z)\},\\
 r\ge3,\ \text{locked}: &\max\{0,z-\lambda,z(1+z-2\lambda)/2\},\\
 r\ge3,\ \text{switchable}: &\max\{0,z-\lambda,\sqrt z(\sqrt z-\lambda)/(2-\sqrt z)\}.
\end{array}
\end{equation}
The converse allows arbitrary acquisition and writing policies within the stated interface. Explicit writers attain all four boundaries.
\end{theorem}
Appendix~\ref{app:detector327} derives the result from the two observation likelihoods and gives the optimal exposure allocation and memory channel. The result determines the least exposure by choosing the largest admissible $z$ and setting $\nu T=-\ln z$. For example, at $\lambda=.4,\delta=.1$ the minima are
\begin{center}
\small\begin{tabular}{@{}lc@{}}\toprule
Surviving memory and available detector & Minimum $\nu T$\\\midrule
Two states, either detector & 1.25276\\
Three states, locked detector & 1.02650\\
Three states, switchable detector & 0.95060\\\bottomrule
\end{tabular}
\end{center}
\phantomsection\label{ins:switching}With two memory states the two detectors require the same exposure. A third state lets the learner benefit from switching. For this family of tasks three states suffice to attain the best possible exposure. Under this Poisson law, moving from two states to three with switching reduces the minimum exposure by $24.1\%$. With memory fixed at three states, switching alone saves $7.4\%$ relative to locking. \hyperref[app:cycles]{Appendix~\ref*{app:commit327}} tests how well a rate estimated from earlier photon records predicts later performance. The physical meaning of a representation includes the facilities it enables the learner to exploit. A capability cannot be valued independently of the knowledge that must cooperate with it. The dimensionless exposure is $\nu T$; assigning work to the detector or its writer requires the corresponding physical laws.

\subsection{What Must Survive of a Physical Field?}\label{sec:fields327}
What should we retain from an image of a physical field if a second image will later become available? In some cases an optimal record of the first image can contribute vanishingly little to immediate prediction. Its value emerges when the two images can be used together. Suppose $X_i$, $i=1,\ldots,n$, are independent standardized real Gaussian modal amplitudes. An initial image is $H_i=X_i+N_i/\sqrt a$, where $a>0$ is its precision. Only a record of $B$ bits survives. After writing, a second image of the field arrives through one of a fixed finite family of propagators, with modal observations $Y_{ji}=\sqrt{b_{ji}}X_i+Z_{ji}$, where $j$ indexes the propagator, $k_i$ is the frequency of mode $i$, $G_j$ is the propagator's transfer function, $F$ is the observation precision scale, and $b_{ji}=F|G_j(k_i)|^2$. The initial and later noises are independent standard Gaussians, also independent of the field. The realized propagator is externally specified after writing, independently of the realized field and record. The reconstruction in each regime must have error second-moment matrix bounded by $D I_n$, with $I_n$ the identity matrix and $D$ the prescribed distortion: every normalized linear query to the reconstructed field has mean squared error at most $D$.

For each regime define its lost spectral region by $b_{ji}\le e_n$, where the positive threshold $e_n\downarrow0$. Assume that between this region and the increasingly precise region $b_{ji}\ge L_n\uparrow\infty$ there are only $o(n)$ modes in each regime. Let $w$ be the limiting fraction in the largest lost region, and $u$ the limiting fraction lost under at least one regime. The largest single lost region determines how much of the field we may have to supply from memory. The union identifies every mode for which we must be prepared to do so.
\Needspace{4\baselineskip}
\begin{theorem}[Two spectral areas determine retained memory]\label{th:fields327}
For $0<D<1$ and $a>1/D-1$, with vanishing rate and distortion slack, the asymptotic minimum hard record size $B^*$ satisfies
\begin{equation}\label{eq:fields327}
 \boxed{\lim_{n\to\infty}\frac{B^*}{n}=
 \underbrace{\frac{w}{2}\log_2\frac1D}_{\text{Information about the field}}
 +\underbrace{\frac{u}{2}\log_2\frac{a}{a+1-1/D}}_{\text{Dependence on initial noise}}.}
\end{equation}
The reconstruction law, calibrated propagators and coding program are supplied; surviving random seeds count toward $B$. The bound counts retained bits. Temporary space, computation and work are separate resources. Every attaining sequence has the indicated two information rates, the second being $I(H;J\mid X)/n$ for the record $J$.
\end{theorem}
The converse separates the information about $X$ that must remain when an image is lost from the conditional dependence on the initial noise needed to form a sufficiently accurate representation. The latter must be present for every mode that could become inaccessible. A joint Gaussian code and a common bin of refinement indices attain the sum (Appendix~\ref{app:fields327}). This is a remote source-coding problem with heterogeneous side information; see \cite{heegardberger327,tianchen346,watanabe346} for its coding antecedents. Here the two geometric areas determine the two charges directly from physical propagation.

For heat diffusion with diffusivity tensor $A_j$, Fourier substitution gives $G_j(k)=\exp(-t k^\top A_j k)$. In two dimensions take a disk of frequencies of radius $K$, $t=1$, $\ln F=5K^2$, and tensors with eigenvalues $(4,1)$ whose axes are exchanged. The two lost sectors in normalized frequency coordinates satisfy $4x^2+y^2>2.5$ and $x^2+4y^2>2.5$, respectively. They are disjoint except possibly on null boundaries; integration in polar coordinates gives $w\simeq .1310$ and $u\simeq .2621$. If instead every orientation is possible, $w$ stays the same and $u=0.375$. The continuum statement uses successive limits: group orientations in a fixed finite mesh and degrade each observation to the minimum precision in its mesh cell. As the mesh is refined the enlarged lost regions approach the original areas; finite subsets also give the converse. At $a=7,D=.25$ the respective rates are about $0.23684$ and $0.28242$ bits per mode. The most demanding single image has not changed, but preparing for every orientation requires about $19\%$ more memory.

In source-free upward potential-field continuation the attenuation is instead $G(k)=e^{-t|k|}$. The same argument applies if the precision scaling and modal sampling satisfy the stated separation of lost and increasingly precise regions. The physical transfer functions determine the two areas directly. Knowledge of the hardest individual future does not determine what must be preserved for their union. \phantomsection\label{ins:field-prediction}For two disjoint maximal lost regions, an attaining record has $I(X_{S^c};J)=o(n)$ for each region $S$, by the conditional-information converse. Independence and the Gaussian entropy bound then give $n^{-1}\sum_i\EE[\EE(X_i\mid J)^2]\to0$. The average gain in predicting individual coordinates thus vanishes before the second image arrives. Like the sign of the sensor, the record derives its value from what the next observation will reveal.

%% file: parts/precision_transition_main_v335.tex
\subsection{When Better Observations Change the Memory Law}
The field example concerned reconstruction after a second physical image. How much must a learner retain from one measurement to reproduce the statistics of an entire future experiment? Consider a fixed finite-rank transfer with singular values $s_i\in(0,1]$, $i=1,\ldots,d$, and an unknown field $x$ in the unit ball of $\RR^d$. Write $z_i=s_ix_i$. The pilot observes $W=z/\rho+G$, where $G$ is standard Gaussian and $\rho>0$ is its noise standard deviation relative to the future instrument. After the pilot is erased, a reader must synthesize a fresh service: any finite adaptive sequence of reports $a_t^\top z+Z_t$ with independent standard Gaussian noise, with the experimenter choosing $a_t$ from preceding replies and private coins, subject to $\sum_t\norm{a_t}^2\le1$ on every path. The writer leaves one of $r$ symbols; no pilot seed or other correlated state survives. Define $B_\rho(\epsilon)=\inf\ln r$ for uniform total variation error at most $\epsilon$ in the complete transcript over fields and admissible clients. The retained symbol and the reader's fixed rule together realize the replica. The least memory required for the symbol, in nats, is $B_\rho(\epsilon)$. Encoding and use have separate costs.
\Needspace{5\baselineskip}
\begin{theorem}[A precision transition in retained memory]\label{th:precision-transition335}
For fixed $d\ge1$ and fixed nonzero singular values, as $\epsilon\downarrow0$,
\begin{equation}\label{eq:precision-transition335}
\boxed{B_\rho(\epsilon)=\begin{cases}
\dfrac d2\ln(1/\epsilon)+O(1),&\rho=1,\\[3pt]
(d+o(1))\ln\ln(1/\epsilon),&0<\rho<1\text{ fixed}.
\end{cases}}
\end{equation}
If $\rho>1$, uniform error is bounded below by $\max_i[\Phi_{\rm N}(s_i)-\Phi_{\rm N}(s_i/\rho)]>0$, even with unlimited memory; $\Phi_{\rm N}$ is the standard normal distribution function. The upper bounds for $\rho\le1$ admit deterministic writers, with unrestricted computation and a prescribed decoding law.
\end{theorem}
The proof in Appendix~\ref{app:precision-transition335} constructs one simulator that serves every permitted future measurement. Matched precision forces the record to retain details of the noisy pilot itself. With surplus precision, a discrete Gaussian mixture can reproduce the required observation law with far fewer states. We have changed just one part of $\Gamma$, the law of the pilot observation. The field and the future experiment are the same. A fixed gain in precision reduces the growth of memory with inverse error from a logarithm to a double logarithm.

%% file: parts/five_main_v304.tex
Return to the five worlds in the ideal partition medium. If we keep $Y$ until $Z$ arrives, we can form $YZ$. But when $Z=0$ the answer is zero whatever the value of $Y$. The answer and the available reading then fail to tell us which value of $Y$ we must restore to reverse the operation. Choosing a different intermediate record can avoid the loss at this step only at the expense of an earlier one. Access to $X$ again in place of the last reading restores attainability of the floor.

For separate readings $X,Y,Z$, the minimum excess work per independent specimen is approximately $0.221\,k_BT\ln 2$, even allowing arbitrary finite joint stochastic records across blocks. A deterministic record for a single specimen requires $0.551\,k_BT\ln 2$ in excess, to the same precision. The block optimum persists as the mean symbol error tends to zero. Appendix~\ref{app:five-304} gives the exact entropy minimization, attaining kernel and converse.

%% file: parts/attainment_main_v307.tex
\subsection{Fundamental Limits and the Construction of Intelligence}\label{sec:construction307}
The work equation prices a physical history. A code specifies two rules. The encoder turns evidence into a record. The decoder turns that record into decisions. How close can a learner come to the work limit when it must also discover and implement these rules? The first difficulty arises even before we choose a code. The least evidence and the least work may call for different observations.

\paragraph{Work and fresh evidence.}\phantomsection\label{wa-access} Consider $n$ independent copies of a source--evidence pair $(S,Y)$ on finite alphabets. The evidence is already available. A resident record must specify a decision $a$ about each source at loss $d(S,a)$, with preserved evidence, a disjoint resident record, and restored or charged auxiliary state. The native physical model is specified in Appendix~\ref{app:compiler-model}. Write $\theta=k_BT$ for the thermal work scale and $w_T=k_BT\ln2$ for its one-bit counterpart. Given $y$, the loss is
\[
 \ell(y,a)=\mathbb E[d(S,a)\mid Y=y].
\]
Two fidelities delimit the problem. Complete evidence permits mean loss $d_-$; without evidence the best fixed decision incurs $d_0$:
\begin{equation}\label{wa-endpoints}
 d_- =\mathbb E\min_a\ell(Y,a),\qquad
 d_0=\min_a\mathbb E\ell(Y,a).
\end{equation}
Assume $d_-<D<d_0$. Write $I_{\mathrm n}$ for mutual information measured with natural logarithms. Let $R(d)$ be the indirect rate--distortion function in nats,
\begin{equation}\label{wa-rate}
 R(d)=\min_{q(a\mid y):\,\mathbb E\ell(Y,A)\le d}I_{\mathrm n}(Y;A).
\end{equation}
Thus $R(d_0)=0$, and $R(d_-)$ is the information required for the best decision supported by the evidence. This statistical quantity is classical; its physical realization, including the code computation, is established in Theorem~\ref{th:general-attainment}.

Suppose a fraction $x$ of the evidence sites may be contacted. For now, the selected sites are fixed before their values are seen. Each contacted site may reveal its entire evidence symbol. Uncontacted sites contribute at least $d_0$, so the selected sites must achieve the stricter loss
\begin{equation}\label{wa-selected-loss}
 d_x=d_0-\frac{d_0-D}{x}.
\end{equation}
Accessing less evidence therefore requires learning more from every site that is accessed.

Let $\mathfrak w(D,x)$ denote the lower boundary of the asymptotic formation-work/access region, with work normalized by $n\theta$. The region permits vanishing fidelity and access slack at its boundary. Allow the physical resources of Theorem~\ref{th:compiler}, including the resident output and program; future execution of that program is a separate service.

\begin{theorem}[Joint formation and evidence access]\label{wa-frontier}
For a fixed finite rational statistical task with bounded rational loss in the native medium of Theorem~\ref{th:compiler}, define
\[
 x_* =\frac{d_0-D}{d_0-d_-}.
\]
No fidelity-$D$ family can access an asymptotic fraction smaller than $x_*$. For $x_*\le x\le1$, the exact closed frontier is
\begin{equation}\label{wa-perspective}
 \boxed{\mathfrak w(D,x)=xR\!\left(d_0-\frac{d_0-D}{x}\right).}
\end{equation}
For each point of this frontier, a fixed-schedule physical family approaches it, with code discovery, installation, encoding, routing and modeled restoration work included.
\end{theorem}

The converse combines the loss of unread sites with the information required by the selected sites. The construction codes a fixed fraction of the evidence at loss $d_x$, then uses the best fixed decision elsewhere. Appendix~\ref{wa-proof} gives the fixed-schedule proof and the adaptive extension with an explicit charged mask/restoration boundary. No adaptive converse for an uncharged hidden mask is asserted here. Sampling and compression tradeoffs are classical \cite{boda2017}; equation~\eqref{wa-perspective} couples that statistical limit to an approaching physical formation process.

For fair independent bits under Hamming loss, $d_-=0$, $d_0=1/2$ and $R(d)=\ln2\,[1-h_2(d)]$, where $h_2(d)=h_{\rm n}(d)/\ln2$ is binary entropy in bits. Equation~\eqref{wa-perspective} becomes
\begin{equation}\label{wa-binary}
 \frac{\mathfrak w(D,x)}{\ln2}
 =x\left[1-h_2\!\left(\frac12-\frac{\frac12-D}{x}\right)\right],
 \qquad 1-2D\le x\le1.
\end{equation}
The work decreases strictly with $x$. Consider an error allowance of $20\%$. Leave $40\%$ of the fair bits unread and guessing them uses the entire allowance. The learner must recover the bits it reads almost perfectly. Reading every bit lets the learner distribute the errors over all sites. The work per original site falls from $0.6w_T$ to about $0.278w_T$.

\begin{figure}[!t]
\centering\includegraphics[width=\linewidth]{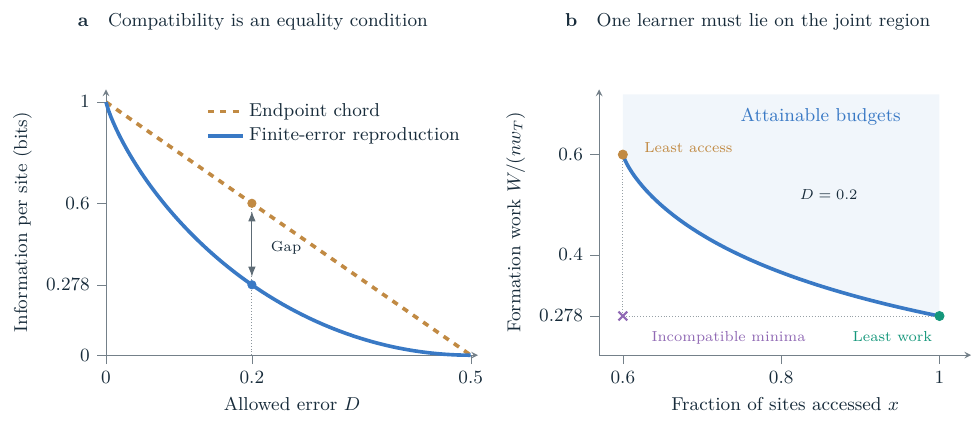}
\caption{Separate minima need not describe one possible learner. For fair binary evidence under Hamming loss, the rate--distortion curve lies strictly below its endpoint chord (left). At error $D=0.2$, the least-access construction examines $60\%$ of the sites almost perfectly and costs $0.6w_T$ per original site. The least-work construction uses all sites and costs about $0.278w_T$ per site. The region above the exact joint frontier is attainable (right); the combination of the two separate minima is not. The work boundary uses fixed schedules or the controller-restoration extension (Appendix~\ref{wa-proof}). The plotted information is $R(D)/\ln2$ in bits.}
\label{fig:joint-work-access}
\end{figure}

The work and access minima are compatible precisely when $R(D)=x_*R(d_-)$, equivalently when $R$ is affine over $[d_-,d_0]$. The fair-bit example is strictly separated. An added access tariff $\lambda k_BT$ per contact selects a point on the joint boundary by minimizing $xR(d_x)+\lambda x$. Thus even for the same independently prescribed decision capability, the minimum of one resource need not attain the minimum of another.

\subsection{Time, Causal Dependence and the Physical Limit}\label{sec:attaining}

A minimum information requirement becomes a physical learning limit when a learner can approach it while finding and executing its code. Time matters in this passage. A slow transformation may dissipate little, yet leave the apparatus drawing background power; a fast one may require stronger fields and greater dissipation. Reversible computation permits unneeded intermediate results to be removed by running their computation backward \cite{bennett1973}, but it does not remove these dynamical costs. Two independent stages can each use the entire time before a deadline. If one must wait for the other, they must divide that time. What does this dependence cost in work?

\paragraph{The work of a causal computation.}
Let $G$ be a finite directed acyclic graph of required physical stages. Stage $i$ runs for time $t_i$ after its predecessors have finished. Its endpoint distributions, including correlations with other registers, are fixed; the attaining protocols compose on compatible physical interfaces. Let $B$ be their total reversible free-energy change and $C\ge0$ a required, jointly attainable additional charge for preparation, handoffs and restoration. The stage deadline is the time remaining after those operations. Let $a_i>0$ have units of work times time, and let $b_i\ge0$ be a minimum stage duration. Suppose the stage's least excess work $f_i(t)$ has independently calibrated bounds
\[
 a_i/t\le f_i(t)\le a_i/(t-b_i),\qquad t>b_i.
\]
No finite-work protocol exists at or below $b_i$. The bounds hold conditionally on every admitted earlier history. Holding completed records is either lossless in the interface or charged. These assumptions are the physical inputs to the following continuous speed-scaling result \cite{konopik2023,pruhs2008cgi,simon2020dag}.

\Needspace{5\baselineskip}
\begin{theorem}[Dependence geometry of physical attainment]\label{th:dependency-attainment}
Let $\mathcal P$ contain all directed paths of $G$, including single stages. For a probability distribution $\mu$ on these paths, write $q_i(\mu)$ for the probability that its path contains stage $i$. Define
\begin{equation}\label{eq:dependency-length}
 \Lambda(G)=\max_\mu\sum_i\sqrt{a_iq_i(\mu)},
 \qquad H(G)=\max_{p\in\mathcal P}\sum_{i\in p}b_i.
\end{equation}
With enough independent actuators, the least work completed by a horizon $\tau>H(G)$, excluding shared background power, satisfies
\begin{equation}\label{eq:dependency-bracket}
 B+C+\frac{\Lambda(G)^2}{\tau}
 \ \le\ W^*(\tau)\ \le\
 B+C+\frac{\Lambda(G)^2}{\tau-H(G)}.
\end{equation}
The bounds coincide when every $b_i=0$.
\end{theorem}

The proof follows from path-wise scheduling and Cauchy--Schwarz (Appendix~\ref{app:dependency-attainment}).

For $n$ equal stages with $a_i=a_0$, a chain has $\Lambda^2=a_0n^2$, independent stages have $\Lambda^2=a_0n$, and $m$ independent chains of equal length have $\Lambda^2=a_0n^2/m$. Their reversible formation work can be identical. Their finite-time excess work differs because the time available to one stage depends on what must precede and follow it.

If the apparatus draws shared background power $P>0$, minimizing over completion time gives excess work between $C+\max\{PH,2\sqrt P\Lambda\}$ and $C+PH+2\sqrt P\Lambda$. For a sequence with $B_n\asymp n$ and a stage deadline proportional to $n$, relative approach to $B_n$ is possible exactly when
\begin{equation}\label{eq:dependency-attain}
 C_n/B_n\to0,\qquad \sqrt P\Lambda_n/B_n\to0,
 \qquad PH_n/B_n\to0.
\end{equation}
The upper bound uses horizon $H+\Lambda/\sqrt P$. This characterizes the supplied stages; a task-level lower bound must also establish which dependencies every admissible learning mechanism needs.

Finite concurrency gives a further constraint. If $N$ stages have $a_i\ge a_0>0$, at most $m$ actuators operate together, and $\Delta W$ is their excess-work budget, total occupied actuator time is at most $m\tau$. If $d_G$ is the largest number of stages on a causal path, the same inequality yields
\begin{equation}\label{eq:compute-ceiling}
 N\le\sqrt{m\tau\Delta W/a_0},\qquad
 d_G\le\sqrt{\tau\Delta W/a_0}.
\end{equation}
These count physical stages with a measured positive coefficient. No positive dissipation per abstract logical operation is assumed. The Margolus--Levitin bound constrains the speed of evolution through mean energy above the ground state \cite{margoluslevitin1998,lloyd2000}. This energy differs from the work consumed.

\paragraph{A sharp recursive learning process.}
Consider $n$ independent unknown fair bits $S=(S_1,\ldots,S_n)$ arranged in $m$ equal chains, with $m$ dividing $n$. Each chain begins with a known zero. A contact reveals the difference $D_i=S_i\oplus S_{i-1}$, where $\oplus$ denotes addition modulo two. Once the learner knows $S_{i-1}$, this reading tells it $S_i$. It therefore biases cell $K_i$ toward $D_i\oplus K_{i-1}$. For a uniformly chosen binary parity of $S$, the mean prediction error is half the block error.

In the thermal apparatus of Appendix~\ref{app:recursive-attainment}, the input contacts and initial equipment are supplied and inactive cells are isolated. We charge memory formation, control motions and shared background power, including the cost of unsuccessful runs.

Let $\delta_n\to0$ bound block error for every source, $L_n=\ln(n/\delta_n)$, and $a>1/2$ be the limiting allowed mean number of memory transitions per coefficient. Let $\gamma>0$, with units of time, be the field-motion coefficient and $k_BT p$ the shared background power. The hard deadline is $nt_n$.

\begin{theorem}[Recursive attainment of physical formation limits]\label{th:recursive-attainment}
In this serial or synchronous-bank medium, the least work and an explicit successive learner have the same leading asymptotics:
\begin{equation}\label{eq:charged-recursive-limit}
\begin{gathered}
 \frac{W_n^*}{nk_BT}
 =\ln2+\frac12\ln\frac{2a+1}{2a-1}+J_n+o(1+J_n),\\
 \frac{W_n^{\rm rec}-W_n^*}{nk_BT}=o(1+J_n),\\
 J_n=\min_{0<u\le t_n}\left\{\frac{4\gamma L_n^2}{mu}+pu\right\}.
\end{gathered}
\end{equation}
This holds for a serial apparatus with $p=0$ and $t_n/L_n\to\infty$, or for fixed $p>0$ and $t_n\equiv t>0$ with $m/L_n\to\infty$. A peak dimensionless field $L_n+O(1)$ suffices. For $a=\infty$, the activity logarithm is zero, with activity increasing sufficiently slowly.
\end{theorem}

Reliability forces a field excursion of order $L_n$; cyclic control prices its square. The field term is precisely the equal-chain dependence law with $a_i=4k_BT\gamma L_n^2$. The construction attains this control cost jointly with the memory and activity terms. In the bank,
\begin{equation}\label{eq:parallel-attainment}
 J_n\to0\quad\Longleftrightarrow\quad m/L_n^2\to\infty.
\end{equation}
Thus the reversible formation scale can be approached at nonvanishing aggregate rate when both the bank width and allowed activity grow as specified. A positive standby power per lane changes this conclusion: if it is $k_BT p_0$, field and standby work per coefficient is at least $(4-o(1))k_BT L_n\sqrt{\gamma p_0}$. The dependence of background power on the apparatus can be measured. Parallel finite-time advantages are classical \cite{konopik2023}. Dechant's fixed-activity minimum entropy production is $2\Delta\operatorname{artanh}(\Delta/a)$ for transport distance $\Delta$ and integrated activity $a$ \cite{dechant2022cgi}; for a two-state cell going from fair to deterministic, $\Delta\to1/2$, giving the activity term above. The construction combines this bound with block reliability, causal contacts, cyclic control and standby costs in one process.

\subsection{The Cost of Discovering and Installing a Code}\label{sec:code374}
To discover a code is to find the two rules. To install it is to implement them in the learner's physical apparatus. What work must the learner expend to do both and leave behind a record it can use? Let $(S,Y)$ be a hidden state and accessible evidence with a fixed rational law on finite alphabets. A finite decision $U$ incurs bounded rational loss $d(S,U)$. Let $R(D)$ be the least $I_{\rm n}(Y;U)$, in nats, over conditional decision laws $Q(u\mid y)$ achieving mean loss $D$; take a rational interior target with $R(D)>0$. This is the classical indirect rate--distortion requirement.

The medium of Appendix~\ref{app:compiler-model} supplies the evidence, universal Boolean gates, initially thermal registers and the means of generating control signals. Inactive registers are perfectly isolated. We charge for local routing and cyclic control motions. Background power is shared, with no separate standby charge per register.

\Needspace{5\baselineskip}
\begin{theorem}[Physical attainment with paid computation and discovery]\label{th:general-attainment}\label{th:compiler}
For $n$ independent episodes in this medium, the least mean work of forming a resident decision record satisfies
\begin{equation}\label{eq:general-limit}
 \lim_{n\to\infty}\frac{W_n^*(D)}{nk_BT}=R(D).
\end{equation}
One attaining sequence charges code search, program installation, encoding, routing, modeled controls and scratch restoration. It uses $n^{5/8+o(1)}$ time, $n^{1/2+o(1)}$ auxiliary bits and $\lceil n^{1/2}\rceil$ parallel heads, with dimensionless field range $8\ln n$ and expected transition activity at most $n^{9/8+o(1)}$. The record and its decoder program remain resident; subsequent physical exercise of the decoder is a separate operation.
\end{theorem}

The converse combines the information requirement with the physical write inequality. The construction solves finite coding problems on slowly growing blocks, installs their codes locally, writes the retained indices, reverses intermediate computation and restores thermal scratch. Indirect source coding supplies the information rate \cite{witsenhausen1980,kostina2016}. Reversible computation removes unneeded intermediate results \cite{bennett1973}. Growing parallel resources make the total modeled overhead sublinear. In place of a doubly exponential search over block codes, Appendix~\ref{app:compiler} gives a deterministic greedy type-covering compiler with $\exp(O(\ell))$ total binary operations and routing on block length $\ell$, including code synthesis. This yields the explicit finite-block rate overhead $O(\ell^{-1/3}\ln\ell)$ at an interior target. Taking $\ell=\lfloor\ln n/\ln\ln n\rfloor$ preserves the resource exponents since $G_\ell\leq\exp(C_0\ell)=n^{o(1)}$ in (\ref{eq:greedy-rate307}). Such slow growth of $\ell$ can leave substantial overhead even at large $n$.

What if the law itself is unknown? For a distinguishable finite family supplied to the learner, diagnostic contacts suffice to identify its member. Theorem~\ref{th:unknown-attainment} charges diagnosis, selection and installation and attains the appropriate law-specific limit uniformly.  Once a relationship has been discovered, its repeated use can distribute that discovery cost over many future acts of learning. If it changes too rapidly, discovery can remain a leading physical requirement.

For the fixed positive-rate finite task, if every native computational contact can access only a bounded number of distinct evidence sites, the necessary positive contact fraction in Theorem~\ref{wa-frontier} implies an $\Omega(n)$ lower bound on total contacts. The finite-gate construction, including local routing and code search, uses $n^{1+o(1)}$ native operations. Give every competitor the same time, scratch space and evidence at the same fidelity and under the same accounting. This learner satisfies
\[
 \frac{W_n^{\rm rec}(D)}{W_n^*(D)}\longrightarrow1,\qquad \frac{\ln C_n^{\rm rec}(D)}{\ln C_n^*(D)}\longrightarrow1.
\]
The leading constants of computation need not agree. The strict bound at finite loss shows why we must ask which resource requirements the same learner can meet together. Leading instruction constants depend on the layout, including transport and communication cuts.

\paragraph{Attainment for nonlinear behavior with locally invertible evidence.}
The previous construction lets the number of learning episodes grow at a fixed source alphabet. The geometry also explains when a growing number of unknown, interacting model parameters can be formed at its behavioral information limit. For a given number of parameters, the decisive question is what circuit can acquire, construct and restore their representation.

Consider an unknown $m\times m$ binary matrix $\Theta$ with independent fair entries, $b=m^2$. The required behavior on binary vectors $x,z\in\{0,1\}^m$ is
\[
 f_\Theta(x,z)=\bigoplus_{i,j}\Theta_{ij}x_i z_j,
\]
where $\oplus$ denotes addition modulo two. Each coefficient changes a possible held-out response. The family has a neural realization: pairwise products followed by a parity readout, implemented with rectified-linear units as shown in the proof. The learner observes the coefficients only through prefix-rectangle responses. All $m^2$ responses are generated on a local square lattice by cumulative binary sums; the four neighboring prefix responses reconstruct each coefficient. The source remains available for the reverse source operations. The same known local circuit generates the evidence and learns the resident model; the work of both is charged.
\begin{theorem}[Physical attainment for nonlinear behavior with locally invertible evidence]\label{th:growing-neural}
In the finite-gate medium of Appendix~\ref{app:compiler-model}, with a supplied growing bounded-degree square fabric, perfect inactive isolation, shared bounded background power and charged prescribed control motions, let $\delta_b=b^{-a}$ for fixed $a>0$. Require the resident program to realize the unknown behavior on all input pairs with probability at least $1-\delta_b$, uniformly in the source, and restore the auxiliary ensemble within total variation $b^{-4}$ of its initial independent thermal law, also conditional on the retained exterior. Its optimal mean work $W_b^*$ and the work $W_b^{\rm rec}$ of a constructive successive learner satisfy
\begin{equation}\label{eq:growing-neural-work}
\boxed{\begin{aligned}
 (1-\delta_b)b\ln2-h_{\rm n}(\delta_b)&\leq\frac{W_b^*}{k_BT}\\
 &\leq\frac{W_b^{\rm rec}}{k_BT}\leq b\ln2+O(b^{3/4}\ln b).
\end{aligned}}
\end{equation}
The construction uses $O(b)$ native operations and working sites, with formation time $O(b^{3/4}\ln b)$. In particular, the ratio of the attained work to the independently derived behavioral information floor tends to one at nonvanishing aggregate acquisition rate with the growing apparatus specified in the construction. The same bound holds for the uniform-prior Bayesian optimum with the stated fidelity and for the worst-world mean optimum under that fidelity.
\end{theorem}
The proof is given in Appendix~\ref{app:causal-calculus}. At this boundary, each contact can reveal only a bounded number of new binary evidence bits, so behavior recovery also requires $\Omega(b)$ operations in mean by Fano's inequality. The construction attains the optimal order of computation. The best leading constant remains open. Behavioral distinguishability supplies the converse, and the native write--reverse pairs and a schedule of local operations supply the attaining construction. More generally, a uniform paid reversible learning computation with $N$ bounded-arity native operations and physical dependency depth $d$ has subleading operational surplus when $\sqrt{Nd}\ln(N/\delta)=o(b)$, the resident program description and thermal scratch restoration are subleading, and the native medium and workspace permit its schedule. This connects the causal depth of a constructive representation to its work. This condition suffices for attainment.

Here intelligence is formed from evidence produced inside the physical process. Preserving the intermediate relationships until their reversal is possible, and then restoring the temporary degrees of freedom, is what permits the information bound to be attained. The fixed interpreter that executes the same physical sequence attains the same cost. The argument leaves the choice of software architecture open. Establishing the required circuit geometry for ordinary transformer training would take a separate argument. The construction shows that the growth and nonlinear interaction of the learned model need not themselves create a leading physical excess. The proof identifies a constructive route: an informative physical observation family, a representation whose causal dependencies admit local recovery, and a schedule that charges and then removes temporary computational records. In this class, attainment follows from the way the learner organizes the acquisition and use of information. Fabrication and autonomous clock generation are not included in the supplied native medium; subsequent exercise of the resident program is a separate service.

%% file: parts/power_main_v319.tex
\paragraph{How much parallelism is physically necessary?}
The optimal work in Theorem~\ref{th:general-attainment} uses shared background power. In the medium below, joint attainment turns on the total time available across all lanes per source symbol, the background power per lane and the range of the applied field. At most \(h_n=\lceil n^\xi\rceil\) bit targets may be active simultaneously, with \(0<\xi\le1/2\). The shared power during formation is \(k_BT P_n\), and the hard deadline is \(t_n\). Count all \(m_n=O(n)\) designated resident cells, including programs. Their identities are fixed before observing the data. Moving an isolated register carries its logical identity. The only changes to these initially fair bits are the single-target Markov contacts of Appendix~\ref{app:compiler-model}. Physical control paths and routing are prescribed independently of the evidence, including all stopping times. No information can be encoded in location, timing or a choice of output cells. Supply parallel local lanes, ideal isolation, a peak dimensionless field \(B_{\max,n}\), the scratch allowance of Theorem~\ref{th:general-attainment}, and no tighter activity cap than \(n^{5/4}\) in expectation. Put \(R=R(D)\) in nats, \(R_2=R/\ln2>0\).

\begin{theorem}[Power, concurrency and attainability]
For\label{th:power319} the independent source and mean-loss test of Theorem~\ref{th:general-attainment} the leading work \(nk_BTR\), the leading capacity \(nR_2\) and the optimal operation exponent one are jointly attainable if and only if
\begin{equation}
 \frac{h_n t_n}{n}\longrightarrow\infty,\qquad
 \frac{P_n}{h_n}\longrightarrow0,\qquad B_{\max,n}\longrightarrow\infty
 \label{eq:power319}
\end{equation}
in fixed native time units. Indeed with mean completion time \(\bar t\), rate bound \(r\) per active target and \(l=m_n h_2^{-1}(nR_2/m_n)\), using the lower inverse branch,
\begin{equation}
 \frac{\mathbb E W}{k_BT}\ \ge\ nR+\frac{2l^2}{r h_n\bar t}+P_n\bar t .
 \label{eq:power-bound319}
\end{equation}
The additional field bound (\ref{eq:field319}) uses the last thermal refresh of each bit. At the minimum leading memory \(l/n\to R_2/2\). Even with a fixed larger linear amount of memory, \(l=\Omega(n)\). Consequently a fixed positive standby power per available lane throughout formation enforces a leading excess. This conclusion does not depend on a chosen gate graph.\end{theorem}
The sufficiency proof in Appendix~\ref{app:power319} exploits mean distortion, which permits increasingly accurate local codes to approach the limit arbitrarily slowly. It gives no corresponding deadline claim for a vanishing whole-record error.

Thus more parallel hardware does not by itself ensure attainment. If keeping the available lanes alive consumes power proportional to their number, the time needed to make their operations gentle incurs leading-order work. A bounded field also leaves uncertainty in the cells that must hold the acquired knowledge. In this medium, the route to the limit requires enough simultaneous physical access and time, low idle expenditure, and adequate control strength. These conditions explain why an information bound alone cannot specify an attaining machine.

%% file: parts/work_memory_main_v315.tex
\subsection{Forming Executable Knowledge at Matched Capability}\label{sec:paid-plan308}
The work law for constructing intelligence should price the representation that actually supports its prescribed capabilities. The information radius in (\ref{eq:plan-rate308}) connects formation to the future plans that the record must make executable. For this connection, distinguish the minimum work of a conditional writer with supplied physical controls from the work of discovering and implementing the writer itself.

\begin{theorem}[Joint work and memory for executable plans]\label{th:plan-work308}
In the plan interface of Theorem~\ref{exec:rate}, suppose the preparation word is available to a conditional writer. Preserve that word, restore auxiliary carriers, and leave all preparation-dependent information needed for service in the retained record. Use the ideal isothermal partition medium with a freely chosen, source-independent initial reference for that record and a supplied conditional writing operation. Let $W^*_{\rm ideal}$ be the least worst-preparation mean net work, with no restriction on the number of record states. Then
\begin{equation}\label{eq:plan-work308}
 \boxed{W^*_{\rm ideal}=nk_BT\ln2\,R,}
\end{equation}
where $R$ is the plan radius of (\ref{eq:plan-rate308}). The converse allows arbitrary stochastic encodings; a direct product of optimal plan lotteries, written with the corresponding product reference, attains the infimum. The same $R$ controls the sharp leading storage rate.

For a uniform $n$-bit source, specialize to a prescribed binary symmetric answer law with crossover $0<\nu<1/2$, at every address for every source word. Take $C=1-h_2(\nu)$ and let $m_{n,k}$ be the minimum memory supporting exact fresh laws for at most $k$ addresses. Now fix the initial reference to $m$ independent thermal fair cells. At any feasible memory cap $m$, define $W^*(n,k,m,\nu)$ for this ideal writer, allowing unused thermal cells. Then
\begin{equation}\label{eq:work-memory308}
 nC\le \frac{W^*(n,k,m,\nu)}{k_BT\ln2}\le m,
 \qquad W^*(n,k,m,\nu)=nk_BT\ln2\,C\quad(m\ge n).
\end{equation}
If $m<n$, the excess above $nC$ in bit units is strictly positive, even for $k=1$. More quantitatively, for $m<n$,
\begin{equation}\label{eq:work-memory-gap308}
 \frac{W^*(n,k,m,\nu)}{k_BT\ln2}-nC\ \ge\
 \frac{(1-2\nu)^{2n}}{\ln2}(1-2^{m-n})^2.
\end{equation}
For $k=o(n)$, the \emph{same} compressed stochastic record at width $m_{n,k}$ approaches the leading work floor and the leading storage minimum. The bounds apply to the ideal conditional writer with supplied controls. The proof is in Appendix~\ref{app:plan-work308}.
\end{theorem}

This distinguishes two fundamental requirements that cannot be identified with one another. For one request the storage optimum is $nC+O(\log n)$; to attain the exact ideal work floor one needs $n$ bits. For three fresh requests the storage overhead grows to order $\sqrt n$, but the work floor itself does not change. Thus an exact work optimum need not attain the memory optimum, even when the capability tests are identical. At an asymptotic level both can be approached simultaneously. The stochastic representation itself forces this tradeoff. We will see a similar conflict between work and instruction count. Equation~(\ref{eq:work-memory-gap308}) certifies a finite positive gap. The common shell geometry of Theorem~\ref{th:hermite315} also gives a computable convex work converse (\ref{eq:histogram315}) and a nonvanishing excess-work lower bound at finite square-root slack. The exact subleading work optimum and its paid implementation require further analysis.

\paragraph{An effective compiler for fresh service.}
The dictionary existence argument by itself does not make the record constructible at a useful computational price. For a fixed finite rational channel $W$ of capacity $C>0$ and a fixed number $k$ of distinct requests, we can construct its small-block dictionaries deterministically. Theorem~\ref{th:effective-plan308} gives an explicit finite search with time $2^{O(\ell^{k+1})}$ for block length $\ell$. It replaces enumeration of entire dictionaries by a greedy covering of halfspace tests. With $\ell=\lfloor(\log_2 n)^{1/(k+2)}\rfloor$ (at least one), the installed public table and its synthesis have subpolynomial size and cost. An encoder obtains exact logical service with $nC+o(n)$ retained bits and $n^{1+o(1)}$ expected bit operations in the stated indexed machine. The lower bound is $\Omega(n)$ contacts with the available preparation sites for a nonconstant channel. Fresh randomized writing uses a rational lottery, with finite expected cost; a logarithmic cap on sampling repetitions gives a uniform vanishing probability of deviation from the exact law. The exact logical channel itself need not be exactly realizable at a finite noisy physical deadline. A matched physical capability test must specify how much deviation from it is admitted.

\begin{theorem}[Paid joint attainment for fresh executable service]\label{th:physical-plans308}
Fix a nonconstant finite rational response channel $W$ of capacity $C>0$ in bits and a fixed number $k$ of fresh address requests. The preparation types $T^n$ are available in preserved local registers. Require, for every preparation word and every externally adaptive strategy requesting at most $k$ distinct addresses, the full plan-report transcript law to be within $\delta_n=n^{-a}$ in total variation of the prescribed fresh channel, for fixed $a>0$. The caller may inspect previously requested plans. The encoder coins stay private. Requests leave other plans intact and no separate signal reveals the writer's randomness. All plans, including a public fallback, must be physically legal on every supported branch in every type; a fidelity error is not permission to violate a hard constraint. The installed decoder is a total map with a valid fallback for corrupted indices or tables and uses no further source access. Use the finite-gate medium of Appendix~\ref{app:compiler-model}, with the shared background power, isolated inactive registers, thermal coin registers and local parallel heads of that construction. Count program discovery, installation, all native formation operations, and conditional restoration of scratch; later execution of a plan has its specified separate service debit. Impose the same initial boundary, resources and fidelity on competitors. Then a single physically formed executable record satisfies
\begin{equation}\label{eq:physical-plans308}
 \boxed{\begin{gathered}
 W_n^*=nk_BT\ln2\,[C+o(1)],\quad W_n^{\rm rec}\le k_BT\ln2\,[nC+o(n)],\\
 m_n^*=nC+o(n),\quad m_n^{\rm rec}=nC+o(n),\\
 C_n^*\ge\Omega(n),\quad C_n^{\rm rec}=n^{1+o(1)} .
 \end{gathered}}
\end{equation}
Here $m$ counts all retained binary capacity, including installed public programs; $C_n$ counts bounded-arity native formation operations and $W_n$ is worst-preparation mean net work. A sufficient supplied apparatus uses $\lceil\sqrt n\rceil$ local heads, $n^{1/2+o(1)}$ auxiliary bits, time $n^{5/8+o(1)}$, field range $O(\ln n)$, expected activity $n^{9/8+o(1)}$, and final conditional scratch restoration within $n^{-4}$ in total variation. The work and storage ratios to their separate minima tend to one, and the computational exponent is optimal for this same learner and behavioral test. The proof includes truncation of sampling and faults on the finite-rate gates. The device has access to the preparation types. Learning an unknown source model would add a discovery cost.
\end{theorem}
In the binary example the exact minima of work and memory can be incompatible at finite size. Yet one learner approaches both as the word grows. How can it afford the computation? For each block the learner computes an index, copies it into the record and runs the intermediate operations in reverse. Even the random bits used to select the index can carry information about it. The learner isolates the record and refreshes those bits before using the apparatus again. With the operations distributed among $\lceil\sqrt n\rceil$ heads, computation, control and return together cost at most $k_BT\,n^{7/8+o(1)}$. Only the writing of the indices contributes to the leading term. The error in the joint law of the transcript is at most $\delta_n$ however the requests are chosen.

We can also state the result directly in terms of the geometry of acceptable plans. If the $\mathcal C_t$ of (\ref{eq:plan-rate308}) are fixed nonempty rational polytopes in a common physically legal plan menu and $R>0$, allow the ideal per-address laws to be any members of the corresponding $\mathcal C_t$. For every word require one such list of laws whose fresh-service transcripts, up to the fixed number $k$, are approximated by the installed record within $\delta_n$ uniformly over external strategies. The leading physical work and storage in (\ref{eq:physical-plans308}) are then $nk_BT\ln2\,R$ and $nR$, respectively, with the same computational exponent (Corollary~\ref{cor:paid-radius308}). Thus the responses we require of the learner determine the leading cost of forming its record. The construction pays for discovering, compiling and installing the code that realizes them.

The radius gives a lower bound before we choose how to represent the knowledge. Theorem~\ref{th:physical-plans308} uses the same radius to reach the boundary of $\mathcal R$ in~\eqref{eq:gamma-governing} to leading order. A single learner approaches the memory and work minima while attaining the optimal exponent of computational growth. So far we have supplied the learner with the response law.

%% file: parts/calibration_main_v315.tex
\subsection{The Evidence Needed to Use an Unknown Law}\label{sec:calibration315}
A calibration tells us how to interpret later readings. Must the learner first estimate the calibration accurately to use the instrument faithfully? Consider an unknown binary word $x\in\{0,1\}^n$, with one reading at each site through an independent binary symmetric channel (BSC) sensor of unknown crossover $d\in[d_-,d_+]\subset(0,p)$, where $p<1/2$ is a prescribed response crossover. Independent labelled calibration readings are available at a charge of one contact each. The learner must return a product BSC$(p)$ law on at most $k$ distinct requested addresses, to uniform transcript total variation $\epsilon$. Given the record, the replies must come from one common random word. The reader has no further access to the source. There are two different fidelity tests: one averages over the calibration process; the other requires a reliably installed policy, conditional on the realized calibration and the selected policy, with probability at least $1-\beta$, where $\beta$ is the tolerated installation-failure probability. Both average over later observation noise and private service coins.

\begin{theorem}[Calibration and the law of future use]\label{th:calibration315}
For a fixed nondegenerate compact interval $[d_-,d_+]\subset(0,p)$, fixed $k$, and sufficiently small $\epsilon>0$, the following are sharp orders in labelled calibration readings under a hard cap $N$:
\begin{equation}\label{eq:calibration315}
\begin{aligned}
 N_{\rm avg}^*(n,1,\epsilon)&=\Theta(\ln(1/\epsilon)),\\
 N_{\rm avg}^*(n,k,\epsilon)&=\Theta(n+\ln(1/\epsilon)),
   &&k\ge2,\ \epsilon=O(1/n),\\
 N_{\rm cond}^*(n,k,\epsilon,\beta)&=\Theta(\epsilon^{-2}\ln(1/\beta)),
   &&0<\beta\le1/4.
\end{aligned}
\end{equation}
The converse permits arbitrary index memory with consistent potential-word service; the averaged constructions use $n$ retained bits, and the conditional construction uses $n$ bits and a calibration counter of $O(\log N)$ bits. Both use source-independent programs and private randomness. Without labelled evidence, even unlimited memory gives the following sharp worst-sensor singleton error at $m\ge n$:
\begin{equation}\label{eq:uncal315}
 \inf\epsilon=\frac{(d_+-d_-)(1-2p)}{2(1-d_--d_+)}.
\end{equation}
\phantomsection\label{ins:implicit-law}No finite hard pilot cap supports exact averaged service on the interval. Exact averaged service with a finite expected count is possible using a Bernoulli factory \cite{nacuperes315}. These bounds count contacts. A work calculation must also price the pilot reference, control and coin synthesis.
\end{theorem}
Expected-count bounds for linear Bernoulli factories are classical \cite{huber2016factory}; they do not price a deterministic pilot cap at critical resident memory. For $\epsilon=n^{-3/2}$, the several-request averaged requirement is linear in $n$, whereas the reliably installed-policy requirement at fixed confidence is cubic. In the averaged case a stochastic construction can exercise the consequence of the unknown sensor law without estimating its parameter. Why should a second request make calibration so much more costly? A single correction bit applied to the entire observed word gives the right law at every address. Two answers can reveal that they share the correction.

Suppose instead that the reader may use a fresh correction bit at each request. With room for the observed word, $k$ independent corrections and a request counter, the averaged test then requires only $O_k(\ln(1/\epsilon))$ calibration readings for fixed $k$. The answer at a given address can now depend on when it is requested (Appendix~\ref{app:calibration315}).

The calibrated memory law also gives a joint obstruction. Write $u_b=(p-d_+)/(1-2d_+)$, $C_b=1-h_2(u_b)$, $\lambda_b=\log_2[(1-u_b)/u_b]$ and $\sigma_b=\sqrt{n u_b(1-u_b)}$. For fixed $k\ge3$, set $r=\lceil k/2\rceil$, $j=2r-1$ and $a_n=(m-nC_b)/(\lambda_b\sigma_b)$, where $m$ is the retained bit cap and $z_r$ is the largest root of the probabilists' Hermite polynomial of order $r$ as in Theorem~\ref{th:hermite315}. For averaged service, define
\[
 \eta_n=[a_n-z_r]_++n^{j/2}\epsilon_n+\frac{\ln n}{\sqrt n}.
\]
If $\eta_n\to0$, any such learner requires
\begin{equation}\label{eq:critical315}
 N=\Omega\!\left(n\ln\frac{1}{\eta_n}\right).
\end{equation}
In particular, approaching the critical memory coefficient at tolerance $o(n^{-j/2})$ precludes a linear hard pilot cap; with $[a_n-z_r]_+=O(\ln n/\sqrt n)$ and $\epsilon_n=O(n^{-(j+1)/2})$, the bound is $\Omega(n\ln n)$. The converse (Appendix~\ref{app:calibration315}) concerns all fixed potential-word readers and stochastic writers with no other correlated retained state. It does not require a synthetic intermediate channel. The sharp joint boundary away from the critical coefficient and a matching paid construction remain open.

The requirements of knowing and using a law can be very different. One can sometimes produce its correct consequences directly from physical interactions, without first forming a precise numerical estimate of the law. Once the consequences must be jointly faithful or the installed policy must be certified, the evidence bill changes. Tight compression can increase that bill still further. The same acquisition interface can therefore display distinct scaling regimes, depending on what is meant by faithful intelligence.

%% file: parts/forest_physical_v307.tex
\paragraph{From discovery to fundamental physical construction.}
An observation costs work on both sides of the instrument. We now include the teacher and the learner in one physical system and charge the operations of both. A supplied teacher interface computes a full forest sweep on every frame; only the selected row can be observed. Its protected sign and parent registers cannot be read directly by the learner. The actual sweep, stimulus generation, copies, local routing and their reversals are charged. The teacher is read-only on the world registers. The equipment is the finite-gate medium of Appendix~\ref{app:compiler-model}, augmented with these protected teacher ports and reverse operations, a growing local rectangular fabric, perfect inactive isolation and bounded shared background power. The explicit layout is given in Appendix~\ref{app:forest-physical307}.

Let $J$ independent forests have fixed width $w=2^d\ge2$ and growing depth $L$. Their unknown relationships require $b=JwL(d+1)$ bits to label all distinct behaviors. The capability test requires the installed program, interpreted by its fixed evaluation rule, to reproduce \emph{all} of their behaviors on fresh inputs on a single formation-success event of probability at least $1-\delta$ in every world, without access to the teacher after formation. The subsequent physical evaluation is separately charged. The endpoint output cells start thermal and degenerate, the world is unchanged, and auxiliary state is returned within conditional total variation $b^{-4}$ of independent thermal state. No other source-dependent degrees of freedom may serve as an uncharged output. Count a full sweep of $wL$ native stages per frame, with no bypass through cheaper ports.

\Needspace{10\baselineskip}
\begin{theorem}[Joint physical attainment after unknown-structure discovery]\label{th:forest-physical307}
For fixed $w$, let $J,L$ grow with $L\ln b=o(\sqrt J)$ and take $\delta=b^{-a}$ for fixed $a>0$. In the above interface, with the same supplied fabric, time and scratch allowances and the same exact behavioral capability and error allowance for all competitors,
\begin{equation}\label{eq:forest-physical307}
\begin{gathered}
(1-\delta)b\ln 2-h_{\rm n}(\delta)\le \frac{W^*}{k_BT}\le \frac{W^{\rm rec}}{k_BT}\le b\ln2+O\bigl(\sqrt J L^2\ln b+\ln b\bigr),\\
C^*=\Theta(JL^2),\qquad C^{\rm rec}=\Theta(JL^2),\\
\tau^{\rm rec}=O(L^2\sqrt J\ln b),\qquad M_{\rm aux}^{\rm rec}=O(JL^2).
\end{gathered}
\end{equation}
Work is the largest mean over worlds. The uniform-prior converse also holds. We count computation in operations of the physical stages. The construction uses $JL(d+1)$ frames and a supplied fabric of $O(JL^2)$ sites, including parallel teacher lanes and charged scratch. Since $h_{\rm n}(\delta)=O(\delta\ln b)$, division of the work bounds gives $W^{\rm rec}/W^*-1=O(L\ln b/\sqrt J+\delta)=o(1)$. The same learner attains the optimal order of native computation. For instance $L=\lfloor J^{1/4}\rfloor$ gives relative work excess $O(J^{-1/4}\ln J+J^{-5a/4})$ and $\tau^{\rm rec}=o(b)$.
\end{theorem}

The teacher has a second use. Each forward sweep supplies one row of observations. Once the learner has copied the signs and connections into its own memory, it runs the temporary operations of teacher and learner in reverse. The same connections that brought the evidence to the learner allow it to restore the apparatus that produced it. Within each forest, one discovery prepares the next. Across forests, the discoveries can proceed in parallel. The learner can therefore give each gate more time to operate, reducing dissipation while sharing the background power over all the forests. What survives the restoration is a program that can answer every subsequent input on its own.

%% file: parts/panel_main_v319.tex
\paragraph{Discovering the useful physical interface.}
The forest theorem learns connections among a supplied set of sockets. A different restriction arises when even the essential coordinates of a detector are hidden. Suppose each of $n$ Boolean detectors depends on at most a fixed $k$ among $d$ possible inputs, with $d$ growing polynomially in $n$. An experiment selects one detector and arms at most $s\ge k$ positions; all others remain at zero. The sole report is the detector value with an independent bit flip of probability $q_i$ for detector $i$, where $0<q_-\le q_i\le q_+<1/2$. Let $R$ denote the compulsory native travel length per exposure. Put $D=\ln(n/\delta)$, $J=(d/s)^k$, $Q=nJD$, and $L=Q(s+R)$, where $\delta=n^{-a}$ for fixed $a>0$. Let $F_d$ be the number of distinct Boolean functions on these inputs with at most $k$ essential variables, $b_0=n\log_2 F_d$, and $m=\lceil\log_2 F_d\rceil$. The behavior test requires a single installed program to answer all future inputs exactly, jointly with probability at least $1-\delta$, in each world. In the supplied local medium, $h$ ports act concurrently, $P$ is shared dimensionless standby power, and $t$ the hard deadline. The physical medium supplies exact mechanical settings, protected evaluation and reversal, and a drive tape with world-independent reservations. A hidden mask implements the noise at a rate from a fixed finite menu of dyadic probabilities. Assume $J\le d$, $\sqrt d\le R\le n^{C_0}$ and the workspace and field conditions of Appendix~\ref{app:panel319}.

\Needspace{12\baselineskip}
\begin{theorem}[Discovery of unknown interactions]\label{th:panel319}
In the panel medium defined in Appendix~\ref{app:panel319}, the least worst-world expected reports and native operations are
$\Theta(Q)$ and $\Theta(L)$, respectively. The attained report and operation counts are hard caps. Every record has at least $b_0+\log_2(1-\delta)$
bits of capacity. One local learner uses $nm$ bits. Measure work in
$k_BT$ and put
\[
 \Xi(t)=\min_{L/h\le u\le t}
      \left\{\frac{L^2}{hu}+Pu\right\}.
\]
A deadline $t<cL/h$ is impossible. At $t\ge CL/h$, the optimal
worst-world mean operating work of formation satisfies
\begin{equation}
 (1-\delta)b_0\ln 2-h_{\rm n}(\delta)+c\Xi(t)
 \ \le\ W^*(t)\ \le\ nm\ln2+C\Xi(t).
 \label{eq:panel-work319}
\end{equation}
Here $h_{\rm n}$ denotes binary entropy in nats. Constants may depend on
the fixed parameters and hardware. In particular, attaining leading
work $b_0\ln2+o(b_0)$ at these resource orders is possible exactly when
\begin{equation}
 \frac{ht b_0}{L^2}\longrightarrow\infty,\qquad
 \frac{P L^2}{h b_0^2}\longrightarrow0 .
 \label{eq:panel-condition319}
\end{equation}
The logical report converse and the lower bounds on testing and travel need no workspace restriction on $J$. The work converse combines them only for reserved physical schedules independent of the world.

\end{theorem}
The measurement lower bound is an all-dark alternative-cover law; the learner attains its order by grouping addresses, measuring the effect of resampling an entire group, and recovering the unknown functions without enumerating the full support list. The physical proof charges the protected report and its return, native movement, writing and cleanup. A clock or plant whose expenditure is changed by the discovered world would require a new common-history converse. Learning a detector's identity can eliminate a search over the rest of the panel, even though its identity has small description length.

%% file: parts/temporal_memory_v335.tex
\paragraph{Why the ability to rewrite knowledge matters.}
Equal memory capacities do not imply equal attainable intelligence. Consider independent fair $a$-bit words, one per slot, revealed only at publicly flagged slots $F_t\in\{0,1\}$; the public flags survive equally for both architectures. The terminal reader must recover all flagged words. The writer has no private state between slots except the specified record. Compare an immutable tape appending $b<a$ bits per slot with a rewritable $c$-bit buffer, and a fully rewritable record of the same growing capacity $bt+c$. Over $n$ slots let $K_t=\sum_{i\le t}F_i$ count flagged words through slot $t$. Define $C_t$ as the number of bits in the buffer after slot $t$, $D_t$ as the overflow in that slot, and $L$ as total lost bits:
\[
 C_0=0,\quad D_t=(C_{t-1}+aF_t-b-c)_+,\quad
 C_t=\min\{c,(C_{t-1}+aF_t-b)_+\},\qquad L=\sum_{t=1}^n D_t.
\]
\begin{proposition}[Equal capacity, different update permissions]\label{prop:temporal-memory335}
In this interface the respective minimum whole-record errors, equivalently the minimum worst-world TV errors for simulating the ideal flagged record, are
\begin{equation}\label{eq:temporal-memory335}
 1-\EE 2^{-L},\qquad
 1-\EE 2^{-\max_{0\le t\le n}(aK_t-bt-c)_+}.
\end{equation}
These expressions allow arbitrary flag laws independent of the words. The two architectures have identical available bit counts at each cut, including the final count $bn+c$.
\end{proposition}
\phantomsection\label{ins:rewriting}For $a=2,b=1$ and independent flags of probability $0<p<1/2$, any fixed tape buffer eventually gives loss tending to one. The rewritable record has horizon-uniform loss at most $\xi^{c+1}/(2-\xi)$, where $\xi=p/(1-p)$. At $p=1/3$, $c=5$, $n=4096$, the exact tape loss is about $.999483$ while the rewritable bound is $.010417$. The proof is in Appendix~\ref{app:temporal-memory335}. Both learners have the same timing information, public flags and capacity at every step. What changes is the freedom to rewrite earlier entries.

%% file: parts/irreversible_main_v308.tex
\subsection{What Must Survive When Access Changes?}\phantomsection\label{ins:irreversible}
Installing a new instrument can destroy the very evidence that would establish whether it should have been installed. A calibration can expire, or an old record may become impossible to recover. A move from $\Gamma_t$ to $\Gamma_{t+1}$ can thus close off an entire family of future experiments. What must the learner discover while those experiments are still possible?

Consider a finite directed acyclic graph of physically admitted irreversible moves, with common legal successors, fixed local observation classes and terminal answer menus (a failed or abandoned continuation counts as failure). If a menu depends on remaining resources or history, the vertex must include that dependence, or the graph must be an optimistic relaxation. The world set is finite. Each world may describe an entire persistent trajectory. Each answer has a set of worlds in which it meets the full service specification. At each interior vertex an ideal observer learns which local observation-law class contains the world. At a terminal vertex both ideal and real observers must answer without further observation. At every supported history the actual conditional report law must be reproducible from the local class, the public history and action, using common world-independent randomization. Each class must therefore preserve the joint conditional law. The ideal observer gains no knowledge of future classes. For instance two individually fair streams may reveal a world through their correlation; treating their marginal classes as sufficient would be invalid. Write $\mathcal V_v$ for the subsets of worlds on which this ideal observer can still guarantee correct continuation. At a terminal vertex these are the subsets contained in an acceptance set. At an interior vertex, a set $S$ belongs to $\mathcal V_v$ exactly when for each local class $g$ meeting $S$ there is a legal successor $w$ with $S\cap g\in\mathcal V_w$. This is a backward viability test, with no statistical or physical cost assigned to the ideal observer; it gives a necessary condition for real learning.

Let $\mathcal B_w$ be the minimal excluded subsets of $\mathcal V_w$. They describe groups of worlds that cannot be served by one future policy. For any common randomized continuation at $w$, the sum of its failure probabilities over $j\in B$ is at least one for $B\in\mathcal B_w$: fixing a common random tape of the class-informed observer gives a strategy that fails in at least one member. With per-world failure requirements $e^{-\lambda_j L}$, $L=\ln(1/\delta)$, a real observer in world $i$ reaching an edge into $w$ must therefore possess enough likelihood evidence to exclude at least one member of every such set. Precisely, write $L_{ij}(h)=\ln(P_i(h)/P_j(h))$ for the stopped observed prefix including controller coins, and assume common support and legal moves in all worlds on supported histories. For any $s>0$,
\begin{equation}\label{eq:irreversible-guard-304}
 \PP_i\{\text{enter }w,\ \max_{j\in B}[L_{ij}(h)-\lambda_jL]\le -s\}
 \le |B|e^{-s}.
\end{equation}
The proof weights each world's total risk by $e^{\lambda_jL}$, changes measure at the entering prefix, and uses the blocking-set failure sum. On the indicated event the weighted sum is at least $e^s$ times its probability under $i$, while the total weighted risk is at most $|B|$. This is a high-probability necessary condition before commitment, including for groups of false worlds with $i\notin B$. It does not certify a hard cap. Even in the ideal class-informed graph the blocking-set inequalities need not determine the joint failure region: with three indistinguishable worlds and answers correct in only one world each, the candidate failure vector $(1/2,1/2,1/2)$ passes every pairwise test, but any attainable vector has sum at least two. The exact region of componentwise success guarantees for the ideal observer is the convex hull of the indicators of viable sets: fixing the random tape yields a viable success set, and randomizing among viable-set strategies gives the reverse inclusion. The hull is downward closed in the unit cube because every subset of a viable set is viable. A physical continuation may require further evidence and resources.

The test identifies which relationships must be learned before the change becomes irreversible. Once the change takes place, observations that are no longer possible cannot repair a deficient record. The following exact example exhibits both the advantage and the saturation of changing access.

\subsection{When Should Intelligence Change Its Means of Learning?}\label{sec:timing-main}
An instrument that readily separates two worlds may make other worlds forever indistinguishable. If installation is irreversible, the time to change instruments is itself a decision about what must be learned first. Consider three possible worlds, with a preliminary ternary instrument reporting the true label with probability $p$, $1/3<p<1$, and each other label with probability $r=(1-p)/2$. A second instrument tests a chosen label with binary error $\epsilon\in(0,1/2)$. The learner may change once, at a time selected from the evidence. Readings are conditionally fresh, the total count is hard capped, the installation charges are identical, and the calibrated rows and controller are supplied.

Theorem~\ref{th:switch-306} gives the optimal leading error exponent. Put
\[
 C(x)=-\ln\!\left[r\{2(p/r)^{x/2}+(p/r)^{1-x}\}\right],\quad C_2=C(1),\quad C_3=C(2/3),\quad B=-\ln(2\sqrt{\epsilon(1-\epsilon)}).
\]
For $B\le C_2$, switching cannot improve the limiting exponent $C_2$. Between $C_2$ and $3C_3/2$, the optimal exponent is $xB=C(x)$ for a tilt parameter $2/3<x<1$. Beyond that point the optimum is $C_3$. The third world explains the saturation: no binary test can distinguish all three worlds after commitment. A learner that waits until the likelihood of the third world falls sufficiently below the leading pair attains the limit. Its limiting exponent strictly exceeds that of the best fixed switching time when $B>C_2$, even when both learners choose the label using the data. At $p=.8,\epsilon=.01$, the exponents are $0.510826$ and $0.479942$ nats per reading, respectively.

\begin{figure}[!t]
\centering\includegraphics[width=.84\linewidth]{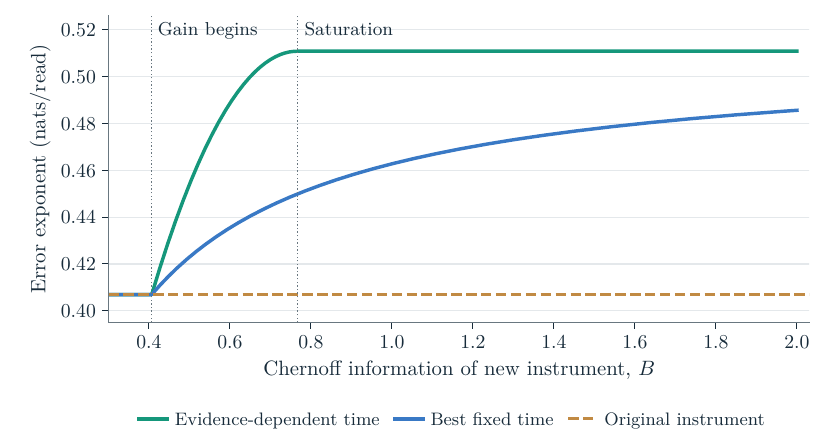}
\caption{The price of deciding when to change access. Limiting error exponents at $p=.8$ versus the binary instrument's Chernoff information $B$. Evidence-dependent switching reaches the plateau $C_3$ at $B=3C_3/2$. Theorem~\ref{th:switch-306} gives both curves.}\label{fig:switch306}
\end{figure}

When to switch depends on the evidence already acquired and the alternatives the next instrument can still distinguish. At short horizons the exact conditional-risk comparison in Appendix~\ref{switch:section} is preferable to the asymptotic stopping rule. For example, at $p=.8,\epsilon=.01$ and eight readings, the exact optimal risk is $.00210082$, the best fixed time gives $.00344448$, and the exponent-attaining rule gives $.00370992$. The asymptotic rule is therefore not a finite-budget optimizer. Adaptive improvements over open-loop sensing were established in controlled multihypothesis testing \cite{nitinawarat2013cgi}; here the irreversible installation constraint determines the particular threshold and saturation.

\paragraph{Knowing when calibration is sufficient.}\phantomsection\label{ins:adaptive-calibration}
Return to the introductory sign problem. If noisy calibration and measurement have binary Chernoff exponents $C_{\rm cal},C_{\rm read}$, a fixed allocation of a common hard reading budget has optimal exponent $(C_{\rm cal}^{-1}+C_{\rm read}^{-1})^{-1}$. With a known sign the exponent is $C_{\rm read}$. For equal exponents $C$, stopping calibration on the evidence gives at least $2C/3$, compared with $C/2$ for a fixed allocation (Appendix~\ref{app:adaptive-cal320}). Recognizing when the ambiguity has been resolved changes the value of the remaining observations. Even a strong new instrument cannot compensate for evidence that has been made inaccessible too soon.

%% file: parts/future_main_v319.tex
\subsection{Knowledge Formed for Subsequent Learning}\label{sec:reserve319}
Return to the five sensors of Section~\ref{sec:fiveports328}. With five bits of memory, two adaptive calibrations suffice to attain the minimum worst-outage error $1/20$. Now an independent fair bit will arrive after calibration. Why should it force us to calibrate a third sensor before it arrives?

Require exact recovery of the new bit from the final record and the same error bound for each of its values. With two contacts each value still requires at least 20 states. Exact recovery makes the two sets disjoint, so we need $40$ states and have only $32$. With three fixed sensors the addresses are known in advance. We need remember only their three signs and the new bit. Sixteen states now suffice and the error is zero. An extra measurement has freed space in memory. We have worked backward from the final record to the experiments that must precede it. How much room must we reserve when several answers to a future question would be acceptable?

Consider the averaged three-address sensor test of Theorem~\ref{th:calibration315} with tolerance $n^{-2}$, a fixed nondegenerate interval $0<d_-<b<p<1/2$, upper sensor error $b=d_+$, internal crossover $u=(p-b)/(1-2b)$, $C=1-h_2(u)$, $\lambda=\log_2((1-u)/u)$ and $\sigma=\sqrt{nu(1-u)}$. The total resident capacity includes the interpreter. After formation an independent task input $v$ from a finite set $\mathcal U$ arrives; an action $a$ is acceptable when $v\in S_a$. After the input is removed, a common final record must enable the reader to select an acceptable action with probability at least $1-n^{-4}$ uniformly. Its old potential response word $Y$ must still pass the old service test. Neither the input, old evidence nor pilots are subsequently accessible; reader coins are independent and all correlated surviving state counts toward $m$. Define the burden $h$ by
\[
 2^{-h}=\max_Q\min_{v\in\mathcal U}Q\{a:v\in S_a\}
 =\min_\pi\max_a\pi(S_a),
\]
where $Q$ and $\pi$ are distributions on actions and inputs, respectively, and each input has an acceptable action. This finite minimax identity is classical. An exact new label with $2^h$ possibilities is the simplest case.
\begin{theorem}[Prospective formation and the allocation of information]\label{th:reserve319}
With total capacity $m$, the old uniform operational word $Z$ and the incoming input drawn independently from a minimizing $\pi$ obey, conditional on any count $T$ in an independently padded hard-cap pilot tape,
\begin{equation}\label{eq:reserve-shell319}
 \PP(d_H(Z,Y)=j,\ \text{new task succeeds}\mid T)
 \le 2^{m-h-n}{n\choose j}.
\end{equation}
In particular the old three-request capacity converse applies to $m-h$: $m-h\ge nC+\lambda\sigma(1-o(1))$. Put $D=m-nC-\lambda\sigma-h$ and assume $m=\lfloor nC+\lambda\sigma(1+n^{-1/4})\rfloor$, $K\ln n\le D\le\lambda\sigma n^{-1/4}$, $K>0$ fixed. The hard pilot cap obeys
\begin{equation}\label{eq:reserve-pilot319}
 N=\Omega\!\left(\frac{n^2(1+\ln D)}{D^2}\right).
\end{equation}
In the initially fair thermal-bank medium with preserved evidence, independent inputs, restored auxiliaries and no uncharged resource depletion, the worst mean formation and update work satisfies
\begin{equation}\label{eq:reserve-work319}
 \frac{W}{k_BT\ln2}\ge nC+h+\frac34\log_2\frac{\sqrt n}{D}-O(1).
\end{equation}
The work formula assumes $h=O(n^{1/4})$. Both converses allow an arbitrary global stochastic writer, including early access to the new input. They do not imply a polynomial-time attaining writer or price the acquisition of the new input.
\end{theorem}
\phantomsection\label{ins:address-discovery}Reserving space for a later task narrows the margin $D$ and raises the earlier calibration requirement~\eqref{eq:reserve-pilot319}. How much space depends on what the learner already knows. If up to $r$ of the $n$ detectors in Theorem~\ref{th:panel319} can change from zero, then $h=\log_2\sum_{i=0}^r{n\choose i}(F_d-1)^i$. If both writer and reader know the $r$ possible locations, $h=r\log_2 F_d$. For a single change, knowing where to look saves $\log_2 n+O(1)$ bits. At the theorem's polynomially small failure tolerance it also reduces the worst-case number of reports by a factor of order $n$. The all-zero panel and single-row AND alternatives give the lower bound. The panel learner need only examine the specified row.

\input{parts/reserve.tex}

What evidence must the writer see to form a record that can be read locally? Set aside the later task and return to the original memory cap $m_*=\lfloor nC+\lambda\sigma(1+n^{-1/4})\rfloor$. Partition its addresses into $A,B$ with $|A|=\alpha n$, both fractions bounded away from zero. Let $T$ now denote a transcript of $a$ distinct resident bit probes (locations determined by preceding replies and independent reader coins $R_0$), sufficient to determine the potential response $Y_A$. Assume at most $2^a$ such transcripts at fixed coins and at most $2^{m_*-a}$ possible remaining response words $Y_B$ given transcript and coins. This includes a fixed readable prefix.
\begin{corollary}[Information across a readable cut]\label{cor:cut319}
Under the uniform true word at sensor error $b$, with the same averaged three-address service guarantee,
\begin{equation}\label{eq:cut319}
 I_2(Z_B;T\mid R_0)\ge\frac{\lambda\sigma}{2}(\sqrt\alpha-\alpha)-o(\sqrt n).
\end{equation}
Thus a prefix irrevocably installed using only $Z_A$ and independent pilots and coins cannot attain this memory boundary. If a message about $Z_B$ is supplied before the cut, its capacity must be at least the displayed information requirement. The bound holds with unlimited computation.
\end{corollary}
A reader can retrieve the answers for $A$ locally. Writing that part of the record can nevertheless require evidence from $B$. Both sets of observations are available at formation. Appendix~\ref{app:reserve319} derives the bound from the conditional counting argument of Theorem~\ref{th:hermite315}.

\input{parts/reader.tex}

In the five-sensor experiment a future demand determined which measurements we had to make today. How far can a measurement made today reduce the cost of those that follow?

%% file: parts/reserve.tex
\paragraph{How much memory can be promised to the future?}
Suppose the later task asks for the exact recovery of an $h$-bit label. Once $D$ exceeds a sufficiently large multiple of $\ln n$, one writer attains the pilot order in~\eqref{eq:reserve-pilot319} and comes within a constant of~\eqref{eq:reserve-work319} in ideal writing and update work. The sensor parameters are fixed rationals and the label length follows a fixed computable rule. The writer preserves its inputs and restores its auxiliary state. Implementing the search and its control calls for a separate accounting of time and physical work.

As more bits are promised to the later task, the margin above $nC+\lambda\sigma$ for the original task shrinks. How small can that margin become? With unrestricted computation the least feasible residual margin for the exact label satisfies
\[
 D_{\min}=
 \begin{cases}
 \tfrac54\log_2 n+O(\log\log n),& b\le u,\\
 \tfrac12\log_2 n+O(1),& b>u .
 \end{cases}
\]
The coefficient changes because the learner must serve every true word. When $b\le u$, a distribution of true words can make the observations look like independent errors of rate $u$ around any chosen response word. The three requests then constrain how often the learner can use that word. Appendix~\ref{app:label372} gives the argument and construction. For general later tasks even a burden $h=1$ can conceal a requirement for more states than the entire record provides.

%% file: parts/reader.tex
How much must the reader itself remember? Suppose a deterministic reader scans each record once from left to right and reconstructs the response word in a fixed order, without consulting earlier output. At least half the output positions require a worst-case internal state of $\Omega(n^{3/8})$ bits to continue the reconstruction. This holds in every fixed order, however much computation the writer uses. Appendix~\ref{app:width372} derives the bound. Whether a polynomial-time writer and reader with unrestricted access can meet the original integer cap remains open.

%% file: parts/limits.tex
In the forest, the signs in one layer tell us how to reveal the next. What if the instrument we need is gone by the time we learn how to use it?

\paragraph{When knowledge arrives in time.}
Consider a world described by $n$ unknown bits. Instrument $j$ draws a fresh random subset of the first $j$ bits and measures their parity, the sum modulo two, with a known error probability strictly between zero and one half. On each use the learner may ask the instrument to send one bit computed from the subset and the noisy reading. The instrument then resets. Each instrument is available for a single batch. The learner must specify all the measurements in a batch before receiving its replies.

The learner may later be asked for the parity of any subset. Given the installed record, all the answers must be consistent with a single random word drawn before the questions are known. For up to three distinct, successively chosen subsets, the replies must reproduce their parities with prescribed independent noise to within $n^{-2}$ in total variation. We count contacts and all bit operations, including the generation of each subset. Both orders in Fig.~\ref{fig:arrival} require exactly $n$ installed bits for all sufficiently large $n$. What changes is the cost of learning them.

\begin{figure}[!t]
\centering\input{parts/arrival_picture.tex}
\caption{When knowledge arrives in time. Each row shows the bits available to one instrument. In increasing order the bits already learned (check marks) leave one new bit to discover. In reverse order all six bits are unknown when the last bit is accessible. The table gives the minimum worst-case costs for $n$ bits. Earlier replies can guide later measurements. All requested answers must come from one common word given the record.}\label{fig:arrival}
\end{figure}

In increasing order, the learner can ask the instrument to subtract the contribution of the bits already learned. An error in an early bit might seem to compromise every reading that follows. The learner can test its tentative answers again through later instruments. When no extension of the current answer fits, it reopens a longer part of the record. Allowing the size of the next batch to depend on this evidence reduces the necessary number of contacts from order $n\log n$ to order $n$, even with a hard limit on the total.

In reverse order, only the first instrument can observe the last bit. By the time the learner knows which contributions to subtract, that instrument is gone. Every admissible learner now needs order $2^n\log n$ contacts, and this order suffices. The comparison includes the discovery of the earlier bits and the computation that uses them.

\paragraph{Which geometries permit efficient discovery?}
In Section~\ref{sec:state-evolution354} one parity could add a direction to the space of known relationships. Suppose now that each batch offers a menu of binary linear spaces of measurements. A contact draws a uniform parity from a chosen space and the same one-bit restriction applies. If the learner already knows the parities in a space $K$, a space $U$ presents $\dim U-\dim(U\cap K)$ new independent directions. Only discoveries from earlier batches enter $K$. For a fixed family of required parities, let $s_*(\Gamma)$ be the smallest possible maximum of this count along a successful schedule. Appendix~\ref{app:order372} computes it directly from the menus and their order.

Suppose the menus allow the required parities to be learned and list polynomially many spaces and batches explicitly. At minimum installed memory the least number of bit operations satisfies
\[
 c\,2^{s_*(\Gamma)}\le C^*\le \operatorname{poly}(n)\,2^{s_*(\Gamma)}.
\]
We can therefore decide from the causal geometry, before designing the learner, whether polynomial computation suffices. It does precisely when $s_*(\Gamma)=O(\log n)$. If every batch offers all prefixes and all $n$ bits are required, $B$ batches give $s_*=\lceil n/B\rceil$. The threshold is $B=\Omega(n/\log n)$. The order of access and the opportunity to act on a discovery together determine how many unknown relationships must be confronted at once.

\paragraph{What must survive until a measurement can be interpreted?}
In Fig.~\ref{fig:arrival} the order of access changes computation at fixed installed memory. What if the subset is revealed?

In the parity problem studied by Raz~\cite{raz2019}, each reading gives a uniform random subset and its exact parity. Suppose the subsets are now drawn from different parts of the word at different times. Their order can determine the peak memory. Consider $n$ bits, of which $h$ describe the calibration of an instrument. For each remaining bit, a signal reading gives its sum modulo two with the parity of a fresh, uniformly chosen subset of the calibration bits. The reading includes the subset. Another $h+4$ readings report only fresh uniform subsets and their parities. Only the record survives between readings. Before calibration the learner must remember how the answer depends on the calibration. Afterwards it need remember only the answer.

If $b$ signals precede the calibration block and the rest follow it, the least peak memory for recovering all $n$ bits from the final record with probability at least $.9$ is
\[
 M^*(b)=\max\{n,\,b(h+1)\}
\]
for $h\ge5$ and $n\ge(h+1)(h+1+\lceil\log_2(h+1)\rceil)$ (Appendix~\ref{app:delay373}). With $h=5$ and $n=54$, nine early readings fit in the final budget. The tenth raises the minimum to $60$ bits. 

\paragraph{When a short law is accessible.}
Return to the noisy array of Theorem~\ref{th:reserve319} without a later task. Suppose the signs of its $n$ bits are a weighted sum of $k$ parity functions of the address, in a known basis. For $n$ a power of two and $k=o(\sqrt n)$, a single noisy observation at each site suffices to form a record of $O(k\log n)$ bits. Now consider a constant sign with at most one exception. The entire pattern takes only $O(\log n)$ bits to describe. Yet the same service guarantee requires at least
\[
 n\,[h_2(p)-h_2(u)]-O(n^{-1})
\]
bits of memory. The learner must respond faithfully at every possible location of the exception, where an isolated departure from the rule may itself be a measurement error. Both bounds follow in Appendix~\ref{app:order372}.

The location of an exception takes few bits to name. The difficulty lies in distinguishing the exception from the noise. A leaner representation can reduce the cost of learning only to the extent that the learner can discover it and put it to use.

%% file: parts/arrival_picture.tex
\begingroup
\definecolor{Ink}{HTML}{172B3A}
\definecolor{Green}{HTML}{0E7866}
\definecolor{Quiet}{HTML}{405565}
\definecolor{Light}{HTML}{B4C5CF}
\tikzset{every picture/.style={x=1bp,y=1bp},every node/.style={inner sep=0pt,outer sep=0pt,text=Ink,align=center,font={\fontsize{10}{11}\selectfont}}}
\definecolor{Soft}{HTML}{E6F4F1}
\definecolor{Fade}{HTML}{F1F4F7}
\definecolor{Tide}{HTML}{96B9B8}
\definecolor{Warm}{HTML}{FCECCF}
\definecolor{Rust}{HTML}{9B4C0B}
\newcommand{\smalltype}{\fontsize{9.25}{11}\selectfont}
\newcommand{\labeltype}{\bfseries\fontsize{9.7}{11}\selectfont}
\resizebox{.97\linewidth}{!}{%
\begin{tikzpicture}
\path[use as bounding box](0,14) rectangle (478,326);
\draw[Light,line width=.45bp](239,320)--(239,101);
\foreach \base/\title/\ink in {0/Forward order/Green,244/Reverse order/Rust}{
\begin{scope}[shift={(\base,0)}]
\node[font=\rmfamily\bfseries\fontsize{12.8}{14.1}\selectfont,text=\ink] at (117,313) {\title};
\foreach \i in {1,...,6}{
\node[font=\rmfamily\fontsize{10.6}{12}\selectfont] at ({33+26*\i},293) {\(x_{\i}\)};}
\draw[Light,line width=.55bp](45,283)--(202,283);
\draw[Quiet,line width=.75bp](29,270)--(29,156);
\fill[Quiet] (29,151)--(26.9,157)--(31.1,157)--cycle;
\node[font=\smalltype,text=Quiet,rotate=90] at (15,211) {Time};
\end{scope}}
\foreach \j in {1,...,6}{
  \pgfmathsetmacro{\yf}{296-22*\j}
  \pgfmathsetmacro{\yr}{142+22*\j}
  \draw[rounded corners=7.8bp,fill=Soft,draw=Soft](46,\yf-8)rectangle({45+26*\j},\yf+8);
  \ifnum\j=6
  \fill[Warm,rounded corners=7.8bp] (290,\yr-8)rectangle({289+26*\j},\yr+8);
  \else
  \fill[Fade,rounded corners=7.8bp](290,\yr-8)rectangle({289+26*\j},\yr+8);
  \fi
  \foreach \i in {1,...,\j}{
    \pgfmathsetmacro{\xx}{33+26*\i}
    \ifnum\i=\j
     \fill[Rust](\xx,\yf) circle(6.2bp);
     \node[text=white,font=\labeltype] at (\xx,\yf) {?};
    \else
     \draw[Green,line width=1bp,line cap=round,line join=round](\xx-3.3,\yf+.2)--(\xx-1,\yf-2.45)--(\xx+3.55,\yf+2.7);
    \fi
    \ifnum\j=6
     \fill[Rust](\xx+244,\yr) circle(6.2bp);
     \node[text=white,font=\labeltype] at (\xx+244,\yr) {?};
    \else
     \fill[Quiet!62](\xx+244,\yr)circle(1.95bp);
    \fi
  }
}
\draw[Rust,thin,dash pattern=on 1.4bp off 2.0bp] (433,263)--(433,159);
\draw[Rust,line width=.8bp] (429,262.9)--(437,262.9) (429,159)--(437,159);
\node[rotate=90,text=Rust,fill=white,inner sep=3bp,font=\smalltype] at (433,211) {No access to \(x_6\)};
\node[font=\smalltype] at (117,130) {Earlier answers can cancel all but one\\unknown contribution to the next reading.};
\node[font=\smalltype] at (361,130) {Only the first instrument sees \(x_6\).\\Its settings precede all the answers.};
\draw[Light,line width=.6bp](.3,104)--(477.7,104);
\node[font=\labeltype,anchor=west] at (2,89) {Order};
\node[font=\labeltype,anchor=west] at (96,89) {Contacts per stage};
\node[font=\labeltype] at (282,89) {Total contacts};
\node[font=\labeltype] at (412,89) {Bit operations};
\draw[Light,line width=.44bp](.3,79)--(477.7,79);
\foreach \y/\dir/\reg/\q/\c/\col in {66/Forward/Chosen after earlier replies/n/n^2/Green,
46/Forward/Fixed in advance/n\log n/n^2\log n/Ink,
26/Reverse/Either rule/2^n\log n/n2^n\log n/Rust}{
\node[font=\labeltype,anchor=west,text=\col] at (2,\y) {\dir};
\node[font=\smalltype,anchor=west] at (96,\y) {\reg};
\node[font=\rmfamily\fontsize{10.8}{12}\selectfont,text=\col] at (282,\y) {\(\Theta(\q)\)};
\node[font=\rmfamily\fontsize{10.8}{12}\selectfont,text=\col] at (412,\y) {\(\Theta(\c)\)};
}
\end{tikzpicture}}
\endgroup

%% file: parts/diffuse_v304.tex
\subsection{When an Architecture Cannot Attain the Limit}\label{sec:arch-converse}
Even when the evidence has been acquired and preserved, the means of reaching it can decide what a learner can do. Recall the array of prefix measurements in Section~\ref{sec:code374}. There, a local computation recovered each coefficient from four entries. Can a learner that reads the same evidence through attention recover the coefficient by generating a sufficiently long answer?

Consider an $m\times m$ unknown binary interaction matrix $\Theta$, with $b=m^2$, and its prefix-rectangle evidence $Y_{ij}=\bigoplus_{a\le i,c\le j}\Theta_{ac}$. The map $\Theta\mapsto Y$ is invertible, by four-term local differences, so its $b$ bits are independent and fair under the uniform source. A subsequent query $(e_i,e_j)$ asks for $\Theta_{ij}$. An addressed implementation can form the coefficient record from four local XOR terms per cell, given the complete evidence and a supplied random-access fabric. Querying a coefficient requires one addressed read, plus its native routing and control; alternatively four addressed reads of the original prefix array suffice. These logical constructions take the evidence and addressing hardware as given. Physical implementation also requires acquisition, control and routing.

\paragraph{Access through autoregressive attention.}
Suppose instead that the evidence remains in its original positions in a decoder-only softmax transformer. We first freeze the weights independently of the newly sampled world. The decoder uses $L$ causal layers, global causal or fixed-width local attention, uniformly bounded score ranges, value norms and Lipschitz gains (including its logit map and inverse sampling temperature). The local look-back width is $w$; the aggregate head-to-layer gains, $L$ and $w$ are bounded independently of $b$ (in particular, a growing number of heads cannot introduce unbounded aggregate gain). Embeddings depend only on their own token and public positional data. The two possible evidence embeddings at any given position are at distance at most $D_0$, uniformly in position and $b$. The controller sees only generated tokens, public data and independent coins; it cannot inspect logits, retrieve raw evidence, reorder the original prefix, or introduce uncounted source-dependent state. The original prefix is followed by public prompts and the generated tokens. We allow arbitrary append-only deliberation, or restarts retaining the same prefix. Exact caching of the causal computation is permitted. The next result applies to decoders satisfying these restrictions on access.

\begin{theorem}[Architectural nonattainment under diffuse autoregressive access]\label{th:diffuse-ar}
For the preceding interface, choose a coefficient query with a contributing prefix position $p\in[b/4,3b/4]$ and $p+Lw<b$. There are constants $K_2,K_\infty$ depending only on $D_0$, $L$, $w$ and the stated uniform bounds such that the laws $P,Q$ of the entire append-only sampled transcript in two worlds differing only at $p$ satisfy
\begin{equation}\label{eq:ar-influence}
 \boxed{\KL(P\Vert Q)\le K_2^2/p,\qquad
 \PP(\text{correct})\le \tfrac12+\frac{K_2}{2\sqrt{2p}}.}
\end{equation}
The success bound averages the two equiprobable worlds; it also holds under the uniform source by pairing worlds at the fixed contributing position. For $K_\infty>0$ and $0<\delta<1/2$, any adaptive restart policy attaining mean error at most $\delta$ uses a number $N$ of sampled tokens satisfying
\begin{equation}\label{eq:ar-restarts}
 \boxed{\EE N\ge \frac{2p^2}{K_\infty^2}
 (1-2\delta)\ln\frac{1-\delta}{\delta}.}
\end{equation}
At zero gain no improvement over chance is possible. As $b$ grows, append-only sampling in this class gives at most a vanishing advantage over chance. A fixed positive advantage with restarts requires $\Omega(b^2)$ sampled tokens. For a fixed query known when the decoder is constructed, this order is achievable by independent repeated sampled reads with bounded gains and external majority computation. The addressed coefficient record attains exact service in the ideal logical interface with one addressed read.
\end{theorem}
Appendix~\ref{app:architectural-converses} builds on the soft-attention influence argument of Hahn \cite{hahn2020arch}, with the limitations illustrated by Chiang and Cholak \cite{chiangcholak2022cgi}. Xiang \cite[Corollary~1]{xiang2026cgi} bounds the effect of changing a prompt over a short window following a common continuation. Here the squared influence of a distant token is summable over the entire sampled trajectory. Intermediate generation can greatly increase transformer expressivity \cite{merrill2024arch}, and hard-attention reasoning has distinct step lower bounds \cite{bavandpour2025cgi}; the conclusion here concerns smooth sampling with uniformly bounded effective gains and a restricted evidence interface. Greedy decoding with a vanishing margin, increasing gains or depth, re-encoding, direct retrieval and independent learned state may evade this particular obstruction.

%% file: parts/late_budget_main.tex
\paragraph{What must be remembered before the budget is known?}
In Section~\ref{sec:joint-decisions324} the learner wrote a record before it knew the question. Here it has already proposed an answer. It has yet to learn how often it may seek a second opinion.

With a known budget, one bit records whether to consult a second model. Suppose the budget is announced later. Some questions merit consultation under either allowance. Others merit it only under the larger one. The first model can answer the rest alone.

\begin{figure}[!t]
\centering
\includegraphics[width=.96\linewidth]{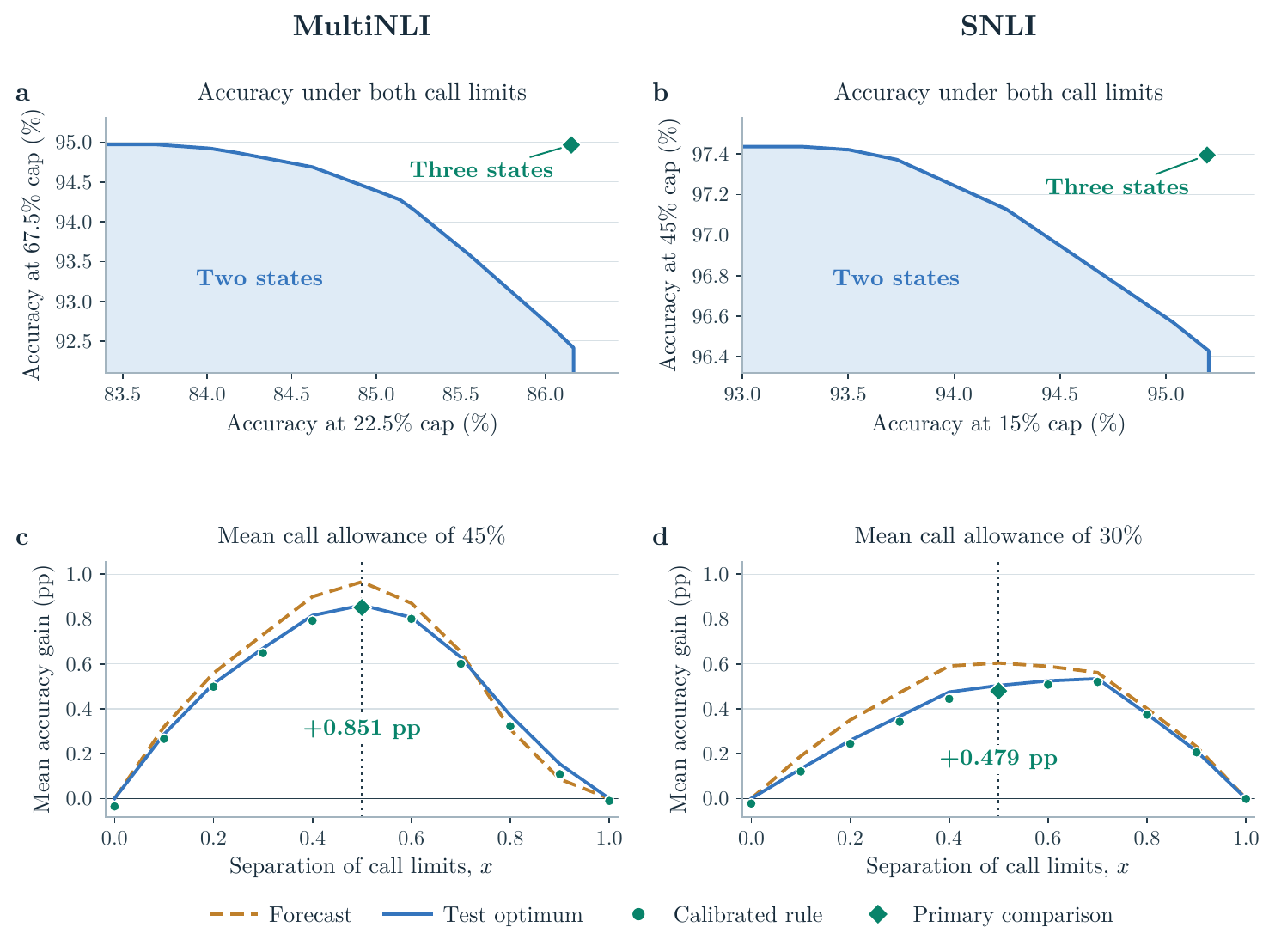}
\caption{The value of a third memory state. \textbf{(a, b)} Each axis gives the accuracy under one call limit. Shading shows the pairs of accuracies a single binary record can meet or exceed using the same 13 score intervals. The binary writer and reader share a random draw independent of the question and budget. The smaller model's answer is kept separately for return. The diamond gives the pair attained by the three-state rule fixed before testing. \textbf{(c, d)} Gain in mean accuracy over the best binary record, in percentage points. The dashed curve gives the forecast and the solid curve the difference between the two optima on the test sample. Green marks show the gains of the calibrated rules. At the endpoints the optimal gain is zero and the small losses measure the cost of transferring the rules to new examples. Diamonds mark the comparisons selected during calibration.}\label{fig:late-budget}
\end{figure}

Let the two equally likely budgets permit calls on fractions $m(1-x)$ and $m(1+x)$ of the questions, on average. Varying $x$ separates the limits while keeping their mean fixed. At $x=0$ the limits coincide. At $x=1$ the smaller budget permits no calls. One bit suffices at both extremes. Figure~\ref{fig:late-budget}(a, b) shows a section of $\mathcal K$ in~\eqref{eq:gamma-governing}. Each attainable pair gives the accuracies a single record can support under the two limits. How far can a third state move the boundary?

We asked the \href{https://huggingface.co/Qwen/Qwen2.5-1.5B-Instruct}{1.5B} and \href{https://huggingface.co/Qwen/Qwen2.5-7B-Instruct}{7B} versions of Qwen2.5 Instruct whether a premise entails or contradicts a proposed statement. The learner wrote one symbol from the smaller model's score. Given the symbol and the announced limit, it could keep the first answer or replace it with the larger model's answer. Both models answered every question so that we could evaluate either decision.

On both \href{https://doi.org/10.18653/v1/N18-1101}{MultiNLI} and \href{https://doi.org/10.18653/v1/D15-1075}{Stanford Natural Language Inference} (SNLI) we used 16,000 premises to forecast the gain and choose a writing rule at each of eleven separations. We tested the rules on 32,000 further premises per corpus, allowing the binary learner to choose its best randomized rule on the test sample itself (\hyperref[app:late-budget]{Appendix~\ref*{app:commit327}}).

Calibration selected call limits of $22.5\%$ and $67.5\%$ on MultiNLI. Learning the limit late reduced the best one-bit accuracy from $90.569\%$ to $89.708\%$. A third state restored it to $90.559\%$, recovering $0.851$ of the $0.861$ percentage points lost, or $98.8\%$. On SNLI, at limits of $15\%$ and $45\%$, the gain was $0.479$ points, recovering $95.2\%$ of the loss. The forecasts for the rules fixed in calibration were $0.965$ and $0.604$ points, respectively. The approximate one-sided lower bounds on the gains, adjusted for the two corpora, were $0.550$ and $0.326$ points.

How does the gain vary? A third state helped on both corpora at all nine interior separations (Fig.~\ref{fig:late-budget}). Across all eleven, the largest errors in forecasting the difference between the two optima were $0.104$ points on MultiNLI and $0.116$ on SNLI. We predicted both peaks at $x=0.5$. MultiNLI peaked there. On SNLI the peak at $x=0.7$ exceeded the gain at $x=0.5$ by $0.030$ points.

One bit could attain either coordinate of the diamond in Fig.~\ref{fig:late-budget}a. Three states attained both. The middle group comprised $44.7\%$ of MultiNLI questions on average. Consultation gained $19.5$ points there, compared with $37.4$ in the first group and $5.3$ in the last.

\Needspace{4\baselineskip}Could more calls make up for the missing state? Even with every distinct score available to the binary writer, matching both accuracies required raising both limits proportionally by $12.1\%$ on MultiNLI and $28.2\%$ on SNLI.

%% file: parts/preparation.tex
\begin{figure}[!t]
\centering
\includegraphics[width=.97\linewidth]{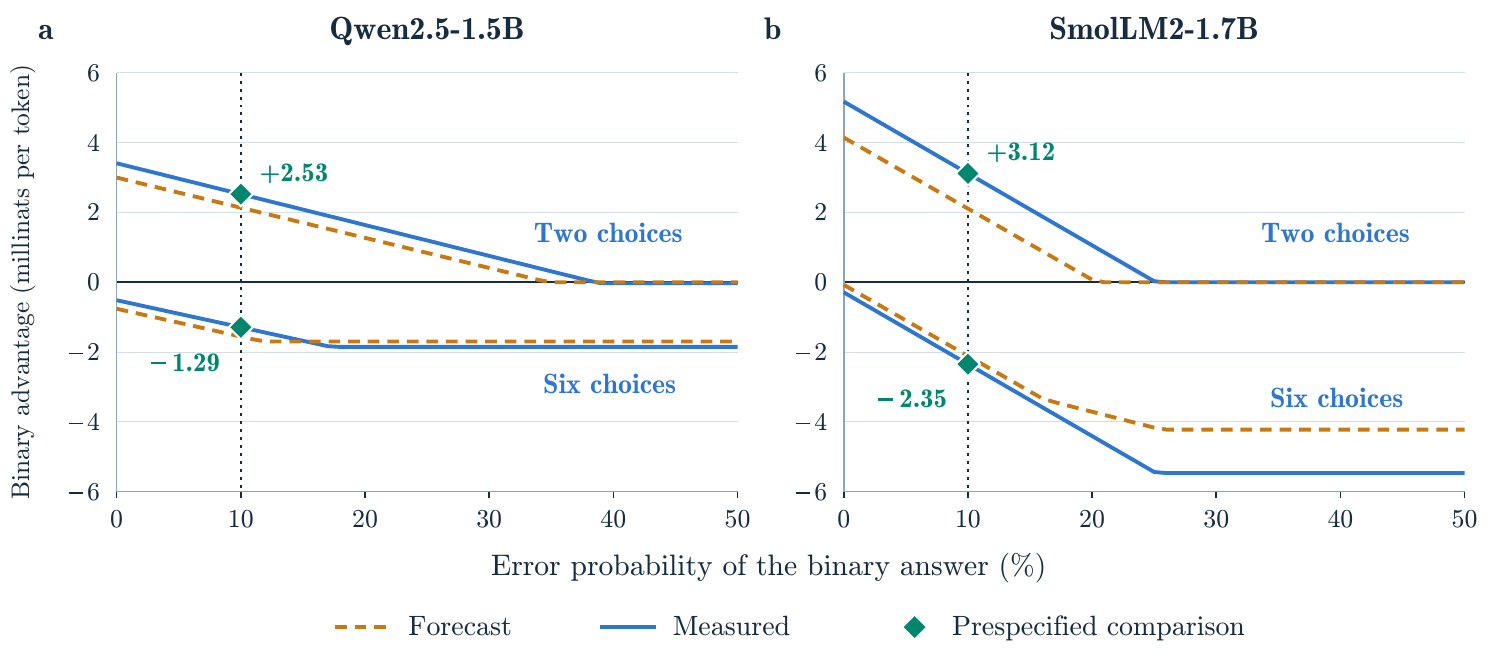}
\caption{How the choice of preparation changes the value of a report. The curves give the mean next-token loss under the three-way report minus that under the binary report, each used optimally. Above zero the binary answer is worth more. The dashed curves give the forecasts. The solid curves use fresh articles and training draws. The diamonds mark the error rate chosen in advance. We varied the error probability analytically on the same training paths.}\label{fig:preparation}
\end{figure}

\paragraph{What should we ask about tomorrow?}\phantomsection\label{ins:preparation}
In Fig.~\ref{fig:late-budget} we knew the question in advance. Suppose instead that we know the budget. What would it help to know about the question?

Tomorrow the learner will read about schools, athletes, animals or albums, each equally likely. One report answers \emph{Will it be animals?} with $90\%$ accuracy for each subject. A second identifies schools and albums without error but gives the same answer for athletes and animals. The two reports convey $0.412$ and $1.5$ bits about the subject, respectively.

The learner uses the report to choose what to read today. After a fixed amount of training on tomorrow's subject, we measure its next-token loss on fresh articles. For each model we estimated from earlier runs how reading about one subject affected performance on another. This gives the utility vectors of Section~\ref{sec:joint-decisions324} (\hyperref[app:preparation]{Appendix~\ref*{app:commit327}}).

We predicted that the binary answer would be worth more given a choice between artists and plants. We predicted the reverse if the learner could also choose companies, films, buildings or transport. We varied only the set $\mathsf A$ of preparations in~\eqref{eq:native-specification}, holding both reports, the task distribution and the reading budget fixed.

Both \href{https://huggingface.co/Qwen/Qwen2.5-1.5B}{Qwen2.5-1.5B} and \href{https://huggingface.co/HuggingFaceTB/SmolLM2-1.7B}{SmolLM2-1.7B} exhibited the predicted reversal (Fig.~\ref{fig:preparation}). In all four comparisons the rule fixed in advance beat the best use of the competing report on the test sample. With two choices we predicted that the binary answer would lose its advantage at error rates of $34.8\%$ and $20.4\%$, respectively. The observed thresholds were $38.6\%$ and $25.1\%$.

Consider SmolLM2. Reading about artists helped more with athletes. Reading about plants helped more with animals. The more informative report grouped precisely these two subjects together. Its best use was to ignore it and always read about artists. With six choices, every answer called for a different preparation. We had predicted buildings for schools, artists for athletes or animals, and films for albums. Each choice proved optimal on the new sample. The additional choices reduced the loss under the three-way report by $5.47$ millinats per token. Under the binary report the loss stayed the same.

%% file: parts/ask.tex
\paragraph{Can a learner discover what to ask?}\phantomsection\label{ins:ask}
So far we have given the learner a report. If it could choose the question, would it ask the same one as it learned more?

We trained two copies of \href{https://huggingface.co/EleutherAI/pythia-70m}{Pythia-70M}, one on articles about artists and the other on articles about plants. Each could take one further lesson on either subject. We would then test its next-token predictions on articles about athletes, animals, officeholders or natural places, each equally likely. Before choosing the lesson it could ask any yes-or-no question about the subject of the test.

For each subject $s$, let $d_t(s)$ denote the expected loss after a lesson on artists minus the corresponding loss after a lesson on plants. Both start from the state at time $t$. If $d_t(s)>0$, the learner should read about plants. Otherwise it can read about artists. To select a lesson as well as if it knew the subject itself, the learner need only ask whether the subject belongs to the set
\[
 Q_t=\{s : d_t(s)>0\}.
\]
These four differences give the part of $\Gamma_t$ that orders the seven binary partitions of the subjects. Each update in~\eqref{eq:gamma-governing} changes the starting point for both lessons. A change of sign moves a subject from one side of the question to the other.

The two lessons came closest for articles about natural places. After twelve updates on plants, we expected the advantage of a further lesson on plants to fall from $5.51$ to $-15.69$ millinats per token. It fell from $20.48$ to $0.16$. We had estimated the change to within one millinat, yet placed the learner on the wrong side of the boundary. We predicted a gain of $1.405$ from adapting the question. The best fixed question did slightly better, by $0.020$.

Would further reading reverse the preference? From the results at twelve updates we predicted the effect of twenty-four. The table gives the differences in millinats per token on fresh articles.
\begin{center}
\small
\renewcommand{\arraystretch}{1.12}
\begin{tabular}{@{}llrrrr@{}}
\toprule
Prior reading & & Athletes & Animals & Officeholders & Natural places\\
\midrule
Artists & Forecast & $-15.32$ & $84.84$ & $-8.74$ & $26.14$\\
        & Measured & $-33.53$ & $86.82$ & $-29.78$ & $28.70$\\
\addlinespace[2pt]
Plants & Forecast & $-140.20$ & $12.24$ & $-120.82$ & $-11.86$\\
       & Measured & $-149.56$ & $18.73$ & $-125.13$ & $-11.10$\\
\bottomrule
\end{tabular}
\end{center}

All eight preferences were as predicted. Knowing the learner's history, we could now say which question it should ask. Could the learner discover this for itself?

We gave a selector two measurements of the learner's progress, the changes in its prediction losses on articles about athletes and animals. After training on artists, a linear extrapolation prescribed plants for every subject. The answer to any question would then be immaterial. The selector lost $6.525$ millinats per token to the best fixed question.

We let the selector retain the two pairs of measurements and the consequences of both lessons. On a fresh run it used the nearer pair to estimate $Q_t$. After reading about artists it asked \emph{Will the articles concern animals or natural places?} After reading about plants it asked \emph{Will they concern animals?} A positive answer called for plants. The two replies carried $1$ and $0.811$ bits, respectively.

The selector chose the predicted question in all 14 cases over seven paired trials. Its competitor could choose one question in hindsight and use the answer differently in each history. With 128 excerpts for the final lesson we predicted a gain of $1.388$ millinats per token. We measured $1.255$, with an approximate one-sided $95\%$ lower bound of $0.371$ (\hyperref[app:ask]{Appendix~\ref*{app:commit327}}).

Athletes and officeholders call for artists, animals for plants. Natural places alone call for different lessons in the two histories. To prescribe every optimal lesson in this comparison, a fixed question needs three possible answers. A learner that knows what to ask needs only two.

%% file: parts/neural_figure.tex
\resizebox{.986\linewidth}{!}{%
\begin{tikzpicture}[x=1pt,y=1pt, every node/.style={text=ink,inner sep=1pt,font=\small}]
\definecolor{verified}{HTML}{087967}
\definecolor{exception}{HTML}{B15521}
\definecolor{gridline}{HTML}{D8E2E7}
\def\point#1#2#3#4#5{%
\ifnum#5=1\def\pcol{verified}\else\def\pcol{exception}\fi
\draw[\pcol,thick] (#1,#3)--(#1,#4) (#1,#3)++(-2.2pt,0pt)--++(4.4pt,0pt) (#1,#4)++(-2.2pt,0pt)--++(4.4pt,0pt);
\ifnum#5=1\filldraw[fill=verified,draw=white,line width=.55pt] (#1,#2)circle(2.55pt);
\else\filldraw[fill=exception,draw=white,line width=.55pt] (#1,#2)++(0pt,3.4pt)--++(3.4pt,-3.4pt)--++(-3.4pt,-3.4pt)--++(-3.4pt,3.4pt)--cycle;\fi}
\begin{scope}[x=4.15pt,y=1.78pt]
\foreach \y in {0,15,30,45,60,75}{
\draw[gridline,line width=.36pt] (0,\y)--(45,\y);
\node[anchor=east] at (-.8,\y){$\y$};}
\foreach \x in {0,10,20,30,40}{
\draw[gridline,line width=.36pt] (\x,0)--(\x,75);
\node[anchor=north] at (\x,-1.5){$\x$};}
\draw[ink!72,line width=.55pt](0,75)--(0,0)--(45,0);
\draw[blue!80!ink,densely dashed, line width=.85pt] (0,0)--(45,45);
\filldraw[fill=pale,fill opacity=.48,draw=ink!65,line width=.52pt] (10,7)rectangle(14,17);
\node[rotate=90] at (-8.2,37.5){Estimate from fresh scores};
\node at (22.5,83){\bfseries All nine comparisons};
\draw[ink!60,line width=.48pt] (19.478,7.8)--(21.7,15.5)--(23.0,15.5);
\node[anchor=west,font=\footnotesize] at (23.1,15.5) {SmolLM2 on SNLI};
\point{11.22905}{11.27541}{9.00680}{14.34247}{1}
\point{13.75586}{11.38603}{7.94550}{15.32641}{1}
\point{12.23136}{14.58941}{12.92907}{16.58969}{1}
\point{42.10386}{36.22578}{19.36171}{71.14896}{1}
\point{19.47838}{2.11420}{0.20200}{7.08378}{0}
\point{17.39975}{21.62654}{15.68871}{31.39872}{1}
\point{11.41463}{11.72284}{9.27568}{14.82359}{1}
\point{12.97023}{13.16469}{11.93276}{14.56137}{1}
\point{10.44058}{11.88250}{10.16951}{13.92129}{1}
\end{scope}
\begin{scope}[shift={(235pt,0pt)},x=46.6875pt,y=13.35pt]
\foreach \y in {7,9,11,13,15,17}{
\draw[gridline,line width=.36pt] (0,\y-7)--(4,\y-7);
\node[anchor=east] at (-.07,\y-7){$\y$};}
\foreach \x in {10,11,12,13,14}{
\draw[gridline,line width=.36pt] (\x-10,0)--(\x-10,10);
\node[anchor=north] at (\x-10,-.20){$\x$};}
\draw[ink!72,line width=.55pt](0,10)--(0,0)--(4,0);
\draw[blue!80!ink,densely dashed, line width=.85pt] (0,3)--(4,7);
\node at (2,11.067){\bfseries Six comparisons in the shaded region};
\point{1.22905}{4.27541}{2.00680}{7.34247}{1}
\point{3.75586}{4.38603}{0.94550}{8.32641}{1}
\point{2.23136}{7.58941}{5.92907}{9.58969}{1}
\point{1.41463}{4.72284}{2.27568}{7.82359}{1}
\point{2.97023}{6.16469}{4.93276}{7.56137}{1}
\point{0.44058}{4.88250}{3.16951}{6.92129}{1}
\end{scope}
\node at (211,-24){Difference in ideal writing work predicted from calibration scores};
\end{tikzpicture}%
}

%% file: parts/scaling_main.tex
\paragraph{When do the effects of model size and data add?}
Empirical scaling laws relate neural prediction loss to parameter count, training data and computation \cite{kaplan2020scale,hoffmann2022scale}. How much knowledge must guide a learner's observations to change the exponent of its learning curve?

Let question $j\ge1$ occur with probability $p_j$ at test and $q_j$ in training. The answers $\theta_j$ are independent fair bits, fixed for the life of the world. A network with $N$ trainable scalar weights receives the one-hot vector $e_j$ for $j\le N$ and zero otherwise. It predicts
\[
  \Pr(Y=1\mid x)=\tfrac12+w^\top x,\qquad
  w_j\in\{-\tfrac12,0,\tfrac12\}.
\]
Each weight starts at zero. For $j\le N$, the first observation of question $j$ sets the sign of $w_j$. Until then both answers are equally likely. Write $L$ for expected log loss in nats on a fresh question. Here $D$ counts training observations, including unsuccessful attempts.

\Needspace{6\baselineskip}For independent draws, the product in~\eqref{eq:native-history} gives $(1-q_j)^D$ as the probability that question $j$ is absent from the sample. The minimum loss is therefore
\[
 L_{\rm pass}=(\ln 2)\left[\sum_{j>N}p_j+\sum_{j\le N}p_j(1-q_j)^D\right].
\]
The first sum counts questions outside the model. The second counts questions the model can represent but has never seen. A question outside the model may also be absent from the sample. Adding the two marginal losses counts that question twice.

Let $L_\infty$ be the irreducible loss. Suppose the two separate excess losses are asymptotic to $AN^{-\alpha}$ and $BD^{-\beta}$. Proposition~\ref{prop:scadd} proves that the familiar additive law holds in this family precisely when the contribution of the overlap is negligible compared with the sum. In that case
\[
 L=L_\infty+AN^{-\alpha}+BD^{-\beta}+o(N^{-\alpha}+D^{-\beta}).
\]
Under a training charge $C=\kappa ND$, the optimal sizes then scale as $N_*\propto C^{\beta/(\alpha+\beta)}$ and $D_*\propto C^{\alpha/(\alpha+\beta)}$.

\begin{figure}[!t]
\centering\includegraphics[width=.99\linewidth]{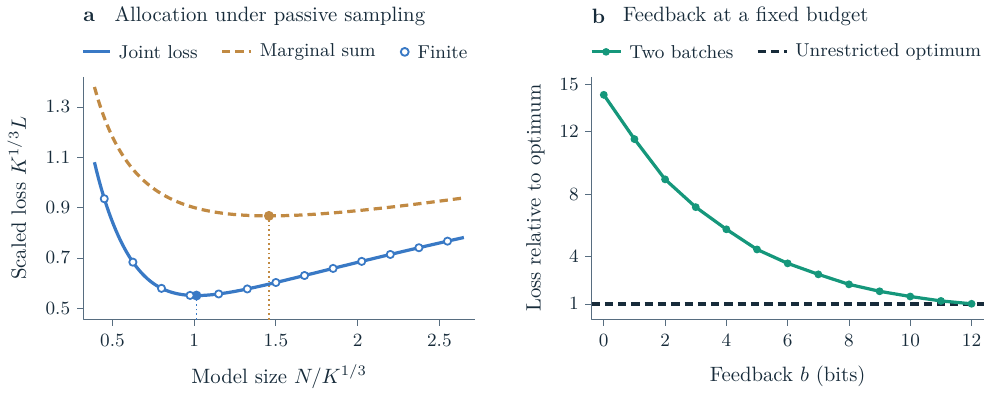}
\caption{Learning at $s=1$. \textbf{a} Under passive sampling, the optimal $N/K^{1/3}$ tends to $1.0141$ for the joint loss and $1.4575$ for the marginal sum. Open circles show exact losses at $K=10^9$, $D=\lfloor K/N\rfloor$. \textbf{b} At $K=2^{24}$ the two-batch method learns 285 rows without feedback and 4,048 with 12 bits. Its loss at 12 bits is within $1.2\%$ of the unrestricted minimum at the same budget.}\label{fig:scfeedback}
\end{figure}

For example, rank the questions by frequency and take $p_j=q_j=cj^{-1-s}$, where $s>0$ and $c=1/\zeta(1+s)$. At rank $j\asymp D^{1/(1+s)}$, the mean waiting time $1/p_j$ is of order $D$. The probability beyond rank $j$ is of order $j^{-s}$. These two facts give
\[
 L_{\rm pass}\asymp N^{-s}+D^{-s/(1+s)}.
\]
Here the overlap contributes at leading order near the optimum. At $s=1$, adding the marginal losses gives the right exponents yet recommends approximately $44\%$ too many parameters at a large fixed budget (Fig.~\ref{fig:scfeedback}a). Appendix~\ref{app:scaling} derives the constants, exhibits cases of additivity and proves the passive powers for ordinary logistic stochastic gradient descent.

\paragraph{How much feedback changes the exponent?}\phantomsection\label{ins:scfeedback}
Keep the same law of questions and answers. Row $j$ of a table contains $2^{k_j}$ independent fair bits, with $k_j=\min\{j-1,\lceil s\log_2 j\rceil\}$. Rows are independent. The answer $\theta_j$ is the bit in row $j$ whose address is the first $k_j$ answers. Since $k_j<j$, this recursion starts with the single bit in row one. Each observation is a passive example or a read from a chosen address in the first $N$ rows. A read supplies a bit without saying whether it answers the question.

\Needspace{4\baselineskip}
Choose one of the two entries in row two before learning the first answer. Half the time we read the right entry. Otherwise, even after learning the first answer, we must guess. Our best chance of success is $3/4$. Learning the first answer before choosing leaves the second answer perfectly uncertain. Yet the update $\Phi$ in~\eqref{eq:gamma-governing} raises the probability of choosing the right entry from $1/2$ to one.

The learner can send $b$ bits to the experimenter choosing the observations. We allow at most $2^b$ schedules for fixed random seeds. Even at $b=0$ the learner can interpret all replies jointly.

For normalized budget $K=C/\kappa$, Theorem~\ref{th:scaling} and its budget calculation give
\[
\boxed{\begin{aligned}
 L^*(N,D,b)&\asymp N^{-s}+D^{-s}+(2^b D)^{-s/(1+s)},\\
 \inf_{ND\le K} L^*(N,D,b)&\asymp K^{-s/2}+(2^bK)^{-s/(2+s)} .
\end{aligned}}
\]
\Needspace{4\baselineskip}
The three terms reflect model size, the number of observations and the ability to direct them. If $b=\lfloor\lambda\log_2K\rfloor$ for fixed $\lambda\ge0$, the optimal loss is of order $K^{-\xi}$, where
\[
 \xi=s\min\left\{\tfrac12,\frac{1+\lambda}{2+s}\right\}.
\]
A fixed number of bits can improve the constant. Changing the exponent requires feedback of order $\log K$, and the gain in the exponent saturates at $\lambda=s/2$.

For $s=1$, a schedule fixed in advance gives loss of order $K^{-1/3}$ with $N\asymp K^{1/3}$ and $D\asymp K^{2/3}$. A single message of $\lceil(\log_2 K)/2\rceil$ bits between two batches achieves order $K^{-1/2}$ with $N,D\asymp\sqrt K$. \phantomsection\label{ins:guidance}When the training budget quadruples, $K^{-1/3}$ falls by a factor of $4^{1/3}$ and $K^{-1/2}$ by a factor of two. The larger budget calls for just one more bit in the message. The first batch learns the answers to a few early questions. Those answers tell the learner where to look in many later rows. Both batches count against the budget.

The passive exponents have close precedents in work on ranked facts, discrete skills and multitask learning \cite{hutter2021scale,nam2024scale,scMichaud,scDebowski}. Here feedback lets the learner use earlier answers to direct later observations. The powers depend on what we charge. A unit per indexed contact and per installed weight gives the budget $N+D$ and different powers (Appendix~\ref{app:scaling}). Applying either law to a language model requires evidence about its question distribution, access to answers and training costs.